\documentclass[11pt,letterpaper]{article}
\usepackage[margin=1in]{geometry}
\usepackage{microtype,graphicx,booktabs,tikz}
\definecolor{chewiblue}{RGB}{0,82,149}
\usetikzlibrary{arrows.meta}
\definecolor{proofblue}{RGB}{65,65,207}
\definecolor{proofgreen}{RGB}{0,114,62}
\definecolor{proofrust}{RGB}{179,69,0}
\definecolor{proofink}{RGB}{49,55,69}
\tikzset{
  proof picture/.style={x=1cm,y=1cm,>=Stealth,font=\small,text=proofink,
    line cap=round,line join=round,every node/.style={inner sep=2pt}},
  guide/.style={draw=proofink!60,line width=.55pt,densely dashed},
  axis line/.style={draw=proofink!78,line width=.55pt},
  main line/.style={draw=proofblue,line width=1.15pt},
  change/.style={draw=proofrust,line width=1pt},
  direction/.style={draw=proofgreen,line width=1pt},
  panel/.style={font=\small\itshape},
  dot/.style={circle,fill=proofink,inner sep=1.65pt},
  pin text/.style={fill=white,inner sep=1.4pt}
}
\newenvironment{proofdiagram}{%
  \begin{figure}[htbp]\centering\small\setlength{\abovecaptionskip}{6pt}%
}{\end{figure}}
\usepackage{amsmath,amsthm,amsfonts,MnSymbol,mathtools}
\usepackage[mathscr]{euscript}
\usepackage{dsfont,enumitem,array,adjustbox}
\usepackage{algorithm,algorithmic,needspace,flafter}
\usepackage[round,authoryear]{natbib}
\usepackage[colorlinks=true,hyperfootnotes=false,linkcolor=chewiblue,citecolor=chewiblue,urlcolor=chewiblue]{hyperref}
\hypersetup{
  pdftitle={High-Accuracy Sampling by Smoothing and Terminal Rejection},
  pdfauthor={Qixuan Sun},
  pdfsubject={Working paper},
  pdfpagemode=UseOutlines,bookmarksopen=true,bookmarksopenlevel=1
}
\newcommand{\readingtable}{%
  \setlength{\tabcolsep}{3.5pt}%
  \setlength{\extrarowheight}{1pt}%
  \setlength{\belowcaptionskip}{5pt}%
  \let\small\footnotesize
}
\AddToHook{env/table*/begin}{\readingtable}
\AddToHook{env/table/begin}{\readingtable\let\footnotesize\scriptsize}
\AddToHook{env/theorem/before}{\Needspace{7\baselineskip}}
\AddToHook{env/proposition/before}{\Needspace{7\baselineskip}}
\AddToHook{env/corollary/before}{\Needspace{8\baselineskip}}

\allowdisplaybreaks
\numberwithin{equation}{section}

\theoremstyle{plain}
\newtheorem{theorem}{Theorem}[section]
\newtheorem{lemma}[theorem]{Lemma}
\newtheorem{proposition}[theorem]{Proposition}

\theoremstyle{definition}

\theoremstyle{remark}
\newtheorem{remark}[theorem]{Remark}

\newcommand{\R}{\mathbb{R}}

\newcommand{\E}{\mathbb{E}}
\newcommand{\Prob}{\mathbb{P}}
\newcommand{\D}{\mathrm{d}}
\newcommand{\dd}{\,\mathrm{d}}
\newcommand{\T}{\mathsf{T}}
\newcommand{\comp}{\mathsf{c}}
\newcommand{\deq}{\coloneqq}
\newcommand{\mmid}{\mathbin{\|}}
\newcommand{\cO}{\mathcal{O}}
\newcommand{\Otilde}{\widetilde{\mathcal{O}}}
\newcommand{\ind}{\mathds{1}}

\newcommand{\KL}{\mathsf{KL}}

\newcommand{\TV}{\mathsf{TV}}
\newcommand{\Renyi}{\mathsf{R}}
\newcommand{\PI}{\mathsf{PI}}

\newcommand{\RGO}{\mathsf{RGO}}
\newcommand{\Law}{\mathsf{Law}}
\newcommand{\Unif}{\mathsf{Unif}}
\newcommand{\Exp}{\mathsf{Exp}}
\newcommand{\Ball}{\mathsf{B}}

\DeclareMathOperator{\Var}{var}
\DeclareMathOperator{\Cov}{cov}

\DeclareMathOperator{\prox}{prox}
\DeclareMathOperator{\dom}{dom}
\DeclareMathOperator{\intr}{int}
\DeclareMathOperator{\dist}{dist}
\DeclareMathOperator{\Per}{Per}

\DeclareMathOperator{\diag}{diag}
\DeclareMathOperator{\tr}{tr}

\DeclareMathOperator{\polylog}{polylog}
\newcommand{\id}{\mathrm{id}}
\newcommand{\op}{\mathrm{op}}

\newcommand{\scrC}{\mathscr{C}}
\newcommand{\scrD}{\mathscr{D}}

\newcommand{\scrH}{\mathscr{H}}

\newcommand{\scrP}{\mathscr{P}}

\newcommand{\Nq}{N_{\mathrm{q}}}
\newcommand{\Ngradtrial}{N_\nabla^{\mathrm{trial}}}

\DeclarePairedDelimiter{\norm}{\lVert}{\rVert}

\DeclarePairedDelimiterX{\inner}[2]{\langle}{\rangle}{#1, #2}

\title{High-Accuracy Sampling\\by Smoothing and Terminal Rejection}
\author{Qixuan Sun\\[2pt]
  \normalsize Independent Researcher\\
  \small\href{mailto:sqxjovi@gmail.com}{\texttt{sqxjovi@gmail.com}}}
\date{}

\newcommand{\appendixmodule}[3]{%
  \phantomsection\pdfbookmark[0]{#1: #2}{#3}%
  \par\vspace{0.8\baselineskip}%
  \noindent\rule{\linewidth}{0.8pt}\par\vspace{0.35\baselineskip}%
  \noindent{\large\bfseries #1:\enspace #2}\par\vspace{0.25\baselineskip}%
  \noindent\rule{\linewidth}{0.4pt}\par\vspace{0.6\baselineskip}%
}
\begin{document}
\maketitle
\begingroup
  \renewcommand{\thefootnote}{}
  \footnotetext{\textbf{Formal verification.}\enspace
    We verified Theorem~\ref{thm:headline} (with $M_\eta = C(1+M_0) - 1$ and the horizon~\eqref{eq:horizon-main}) and Theorem~\ref{thm:orthant-lb} end to end in Lean~4.
    For Propositions~\ref{prop:abps-nogrid} and~\ref{prop:reject}, the verification covers the core analytic reductions.
    The Lean proofs are available at \mbox{\url{https://github.com/AmunSun/bps-lean}}.}
\endgroup

\begin{abstract}
We study sampling from a composite log-concave distribution $\pi \propto \exp(-f\circ K - g)$ on $\R^d$ using only separate evaluations and single-block proximal maps of $f$ and $g$, together with matrix--vector products with $K$ and $K^\T$. Smoothing the two blocks via Moreau envelopes yields a differentiable potential but biases the stationary distribution. Our algorithm, \emph{Terminal-Rejection BPS} (TR-BPS), simulates the Bouncy Particle Sampler on a quadratic-peeled Moreau surrogate, applies a single acceptance test to the trajectory endpoint using the exact blocks $f$ and $g$, and restarts independently upon rejection. A weighted-perimeter bound allows both smoothing scales to be fixed independently of the target accuracy $\varepsilon$ while keeping the expected number of trials per accepted sample bounded by a universal constant. When the proposal potential is $\beta$-smooth and the proposal law satisfies a Poincar\'e inequality with gap $a > 0$, TR-BPS outputs a sample within total variation distance $\varepsilon$ of $\pi$ using $\cO(d\sqrt{\beta/a}\,[1 + \log((1+M_0)/\varepsilon)])$ expected block queries from independent warm starts with chi-squared divergence at most $M_0$ from $\pi$. Complementing this guarantee, we prove that for a Gaussian restricted to the nonnegative orthant, any globally $\beta$-smooth dominating surrogate with bounded mass ratio must satisfy $\beta = \Omega(d^2)$, and we show that incorporating piecewise-linear threshold crossings into the Poisson-thinning upper rate eliminates excess rejected bounce proposals along straight-line flights. On a nonsmooth benchmark, terminal rejection at a fixed smoothing scale used fewer block queries per output than direct smoothing at high accuracy. In logistic regression, tracking threshold crossings reduced the cost of simulating each trajectory.
\end{abstract}

\section{Introduction}\label{sec:intro}

Many problems in imaging, statistics, and machine learning take the composite convex form
\[
  \min_{x \in \R^d} \bigl\{F(x) \deq f(Kx) + g(x)\bigr\}\,,
\]
where $K : \R^d \to \R^{d'}$ is a linear operator and $f : \R^{d'} \to \R \cup \{+\infty\}$ and $g : \R^d \to \R \cup \{+\infty\}$ are proper, closed, convex functions. Applying proximal methods directly to the sum $F$ is typically impractical: because $K$ couples coordinates across the two blocks, evaluating the composite proximal operator of $F$ has no closed-form expression and requires solving an inner optimization subproblem. Instead, one reformulates the problem as a convex--concave saddle-point problem and applies primal--dual splitting methods such as the primal--dual hybrid gradient (PDHG) algorithm \citep{chambolle2011first,he2012convergence}. Their widespread use stems from breaking this coupling into elementary operations: each iteration requires only matrix--vector multiplications with $K$ and $K^\T$ together with separate evaluations of the proximal operators of $f$ (or its Fenchel conjugate $f^*$) and $g$, which for many structured penalties and constraints---such as $\ell_1$ or total-variation regularizers and box or nonnegativity constraints---admit simple closed-form expressions.

The corresponding question for sampling is more delicate. We consider a target distribution $\pi$ on $\R^d$ with density
\begin{align}\label{eq:target}
  \pi(x) = Z^{-1} e^{-F(x)}\,, \qquad F(x) = f(Kx) + g(x)\,,
\end{align}
where $K : \R^d \to \R^{d'}$ is linear, $f$ and $g$ are convex, and $0 < Z = \int_{\R^d} e^{-F(x)} \dd x < \infty$. Throughout, we abuse notation by using the same symbol for a probability measure and its Lebesgue density, and we write $\nu(w) \deq \int w \dd \nu$. This raises the question:
\begin{center}
  \emph{Can we obtain high-accuracy samples from the composite log-concave target~\eqref{eq:target} using only separate block evaluations, products with $K$ and $K^\T$, and single-block proximal maps, without assuming access to a composite proximal map or a restricted Gaussian oracle?}
\end{center}
We give such a guarantee from a warm start. Our algorithm, \emph{Terminal-Rejection BPS} (TR-BPS), uses a smooth surrogate potential to generate a candidate trajectory and evaluates the exact functions $f$ and $g$ once at the endpoint to decide whether to accept it.

\paragraph{Two natural approaches and their shortcomings.}
Consider first the direct adaptation of primal--dual optimization to Langevin dynamics. It does not remove the bias. \citet[Theorem~3.5]{burger2024analysis} show that the unadjusted Langevin primal--dual algorithm (ULPDA) has a persistent structural bias even on the scalar Gaussian problem $K = 1$, $f(x) = g(x) = x^2/2$, whose target $\pi = \mathcal N(0, 1/2)$ has variance $1/2$: if the primal and dual step sizes tend to zero at ratio one, the limiting diffusion has stationary primal marginal of variance $3/4$, and no amount of extra runtime changes this.

A second option is to replace $f$ and $g$ individually by their Moreau envelopes, which introduces no dual variables. This biases the target as well, even under an exact sampler. Here is a one-dimensional example. Take a standard Gaussian restricted to $[0, \infty)$ and replace its hard nonnegativity indicator by the smooth exterior penalty $\min(x, 0)^2 / (2\eta)$ for $\eta > 0$. Integrating $e^{-x^2/2}$ on $[0, \infty)$ against $e^{-(1 + \eta^{-1})x^2/2}$ on $(-\infty, 0)$ gives the ratio of leaked negative mass to true positive mass:
\begin{align}\label{eq:half-line}
  r_\eta = \sqrt{\frac{\eta}{1 + \eta}}\,.
\end{align}
An exact draw from this smoothed density lies at total variation ($\TV$) distance $r_\eta / (1 + r_\eta)$ from the half-normal target. For $0 < \varepsilon < 1/2$, keeping this smoothing bias below $\varepsilon$ requires $\eta \le \varepsilon^2 / (1 - 2\varepsilon)$, so a sampler that simply returns the smoothed position works on a potential whose smoothness $1 + 1/\eta$ grows like $\varepsilon^{-2}$ as $\varepsilon \downarrow 0$.

\subsection{From a Smoothed Proposal to One Sample}\label{sec:contributions}

Our central idea is to decouple the Moreau smoothing scale from the target accuracy $\varepsilon$: instead of shrinking $\eta$ as $\varepsilon \downarrow 0$ to suppress smoothing bias, we fix $\eta$ independently of $\varepsilon$ and eliminate the resulting bias through a single rejection test at the trajectory endpoint. Smoothing bias is thereby converted from an accuracy floor into a bounded $\cO(1)$ factor in the expected number of trajectories per accepted draw. In the one-dimensional half-normal example above, fixing $\eta=1$ and accepting only nonnegative draws from the smoothed density returns an exact half-normal sample in $1+r_1=1+1/\sqrt{2}<2$ draws on average, since the two unnormalized densities agree on $[0,\infty)$.

\Needspace{12\baselineskip}
\paragraph{The sampling rule.}
For a general target, write $V$ for its potential up to an additive constant. We construct a smooth potential $V_\eta \le V$ and use $\pi_\eta \propto e^{-V_\eta}$ as a proposal. To produce one sample, TR-BPS repeats the following two steps:
\begin{enumerate}[label=(\arabic*),leftmargin=2em,itemsep=2pt]
  \item Draw a fresh position $X_0\sim\rho_0$ and an independent standard Gaussian velocity. Run the Bouncy Particle Sampler (BPS) \citep{bouchard2018bouncy} on $V_\eta$ for time $T$ to obtain a candidate $X_T$.
  \item Using the exact block values of $f$ and $g$, accept $X_T$ with probability $\exp(V_\eta(X_T)-V(X_T))$. On acceptance return $X_T$ and stop. On rejection discard it and go back to step~1.
\end{enumerate}
We call these two steps a \emph{trial}: one trajectory and one endpoint test. A trajectory may contain many bounces. If the first two endpoints fail and the third passes, we have run three trials to produce one sample.

If $X_T$ had law $\pi_\eta$, the density of accepted positions would be proportional to
\[
  e^{-V_\eta(x)}\,\exp\bigl(V_\eta(x)-V(x)\bigr) = e^{-V(x)}\,.
\]
Thus the test corrects the smoothing bias exactly at equilibrium. At finite time, we must still control the error in the law of $X_T$ and its amplification by conditioning on acceptance. Under the hypotheses of Theorem~\ref{thm:headline}, increasing $T$ suffices to reach accuracy $\varepsilon$ with $\cO(1+\log(1/\varepsilon))$ expected queries at fixed problem parameters and warm start.

\paragraph{Controlling the restart rate.}
Return to the half-normal example, now with $d$ independent coordinates. A candidate passes the test only if all $d$ coordinates are nonnegative. At $\eta=1$ the equilibrium acceptance probability is $(1+r_1)^{-d}$, about $1.4\times 10^{-15}$ at $d=64$. To keep this probability bounded away from zero we need the excess mass per coordinate to be $\cO(1/d)$. By~\eqref{eq:half-line}, taking $\eta$ of order $d^{-2}$ suffices. The price is that the curvature outside the constraint grows as $d^2$.

For general $g$, we first separate out a known quadratic term, leaving a convex remainder (\emph{quadratic peeling}). We smooth only the remainder. We choose the scale using a weighted perimeter $P$ that accounts for both interior slopes and mass leaking across the boundary. For the product of half-normals, $P=d\sqrt{2/\pi}$ and setting $\eta_g=1/(4P^2)$ gives an equilibrium acceptance probability of $53.6\%$ at $d=64$. The scale depends on the geometry of the target, but it stays fixed as $\varepsilon$ decreases.

\paragraph{Choosing a sampler.}
The terminal test can correct the output of any sufficiently accurate sampler for the smooth proposal (Table~\ref{tab:sampler}). We use BPS because its convergence bound needs only convexity, a Lipschitz gradient, and a Poincar\'e gap. These assumptions allow the affine tails and discontinuous Hessian that arise when smoothing $\norm{x}_1$.

\paragraph{The anchored bounce clock.}
Between events the particle flies in a straight line. To decide when to check for a bounce, we draw a candidate time from an upper bound on the bounce rate, then use the gradient at the candidate point to decide whether to reflect. We call the rule for drawing this time a \emph{bounce clock}. The clock in Algorithm~\ref{alg:abps} is \emph{anchored} at the most recent gradient evaluation: after a refresh, a bounce, or even a rejected bounce proposal, we start a new upper bound that agrees with the true rate at the current point. A rejected proposal thus improves the information available for the next flight without interrupting the trial.

\subsection{The Two Factors in the Query Cost}\label{sec:overview}

We measure query complexity by the expected number of block queries needed for one accepted output, including failed trials and all endpoint tests. This is an average over the algorithm's randomness, not a budget for each run. Independent restarts give the factorization~\eqref{eq:cost-intro}: mean queries per trial times mean trials per output. The horizon $T$ affects both factors through the length of each trajectory and the law of its endpoint.

\paragraph{Trajectories per output.}
Section~\ref{sec:mass} bounds the ratio $C_0$ of the proposal's normalizing integral to that of the target by $2\sqrt e$, so an equilibrium candidate is accepted with probability $1/C_0 \ge 1/(2\sqrt e)$. Section~\ref{sec:position} determines how long to run BPS so that the first accepted endpoint is within $\varepsilon$ of $\pi$ in total variation and the expected number of trajectories is less than $9.2$.

\paragraph{Queries per trajectory.}
Knowing how long to run BPS does not tell us how many events occur before time $T$. Bounding the bounce rate by the initial $L^2$ density norm would introduce a factor of order $\sqrt{1+M_0}$. Section~\ref{sec:counts} instead counts events directly along the trajectory, so the cost depends only logarithmically on $1+M_0$. Each gradient and the endpoint test cost a constant number of block queries. Combining the two factors in~\eqref{eq:cost-intro} gives Theorem~\ref{thm:headline}:
\[
  \E\Nq = \cO\Bigl(d\sqrt{\beta/a}\,\bigl[1+\log((1+M_0)/\varepsilon)\bigr]\Bigr)\,,
\]
where $\Nq$ counts all queries through acceptance, $\beta$ bounds the Lipschitz constant of the gradient of $V_\eta$, $a$ is a Poincar\'e gap of $\pi_\eta$, and $\chi^2(\rho_0\mmid\pi)\le M_0$.

\paragraph{The role of curvature.}
The factor $\sqrt{\beta/a}$ in the bound above reflects two distinct costs: the gap $a$ governs the continuous-time mixing horizon $T$, whereas $\beta$ governs the number of Poisson-thinning proposals needed to simulate BPS up to time $T$. For the product of half-normals, keeping the acceptance probability bounded away from zero required a smoothness constant of order $d^2$, and Theorem~\ref{thm:orthant-lb} shows that changing the shape of the penalty cannot improve this order at bounded mass ratio. Nevertheless, along any straight-line flight this large curvature is encountered only outside the constraint set (or inside narrow smoothing bands). Proposition~\ref{prop:abps-nogrid} shows that tightening the Poisson-thinning upper bound along each straight-line flight when high curvature is spatially localized sharply reduces rejected bounce proposals without changing the simulated BPS trajectory.

\subsection{Related Work}\label{sec:related}

\paragraph{Primal--dual and Moreau-smoothed sampling.}
Split Gibbs samplers \citep{vono2019split} and ULPDA adapt primal--dual splitting to sampling. At a fixed dual-to-primal step-size ratio, the limiting diffusion of ULPDA can retain a stationary bias even for Gaussian targets \citep[Theorem~3.5]{burger2024analysis}. Under additional smoothness and strong convexity assumptions, \citet[Theorem~3.11]{burger2024analysis} show that its stationary primal marginal converges to the target in Wasserstein distance as this ratio tends to infinity.

Moreau-envelope methods differ in how they use the smoothed potential. MYULA \citep{durmus2018efficient} approximates the smoothed law $\pi_\eta$ itself. To bound the error by the sum of the sampling error and $\norm{\pi_\eta-\pi}_\TV$, one must also control the latter term. In the half-normal example~\eqref{eq:half-line} this forces $\eta$ to decrease quadratically with $\varepsilon$. Metropolis-adjusted methods such as P-MALA \citep{pereyra2016proximal} instead use the original target in an acceptance test at every step. See also \citet{bubeck2018sampling} for sampling under convex constraints.

\paragraph{Proximal samplers and oracle models.}
The proximal sampler \citep{lee2021structured,chen2022improved,fan2023improved} alternates Gaussian forward steps with draws from a restricted Gaussian oracle ($\RGO$). For structured log-concave targets this yields high-accuracy guarantees with $\polylog(1/\varepsilon)$ dependence. \citet{liu2026proximal} treat composite potentials $f\circ K+g$. Their guarantees involve either $\RGO_g$, which samples from a density proportional to $\exp(-g(x)-\norm{x-z}^2/(2t))$, or a coupled proximal map $\prox_{f\circ K+g}$.

\paragraph{Smooth samplers, PDMPs, and lower bounds.}
The Bouncy Particle Sampler (BPS) of \citet{bouchard2018bouncy} uses straight flights, reflections and velocity refreshes. Their adaptive thinning algorithm updates the upper rate after a rejected proposal. \citet{lu2026windowed} instead evaluate the anchor gradient at fixed time intervals and use the distance traveled within each window. They combine this simulation with the convergence bound of \citet{lu2022explicit} to obtain query bounds for $C^2$ strongly convex potentials from a Gaussian cold start.

Under additional regularity or curvature assumptions, discretized underdamped Langevin dynamics \citep{chen2026diffusions} and proximal BPS \citep{chen2026proximalbps} give sharper dimension or condition-number dependence; \citet{chen2026picard} study warm-start generation. For scaling limits of BPS and one-dimensional query lower bounds, see \citet{bierkens2022scaling} and \citet{chewi2022query}, respectively.

\section{Sampling with Separate Block Oracles}\label{sec:main}

\paragraph{Setting and notation.}
Let $f : \R^{d'} \to \R$ be closed, convex, and $L_f$-Lipschitz, and let $g : \R^d \to \R \cup \{+\infty\}$ be proper, closed, and convex. Assume that $\scrC \deq \overline{\dom(g)}$ has nonempty interior, that $F = f\circ K + g$ attains its finite minimum $F_\star$, and that $0 < Z < \infty$.

Write $\norm{\cdot}$ for the Euclidean norm, $\norm{K}_\op$ for the induced operator norm, $\Ball(x, r)$ for the closed Euclidean ball of radius $r$ around $x$, $\gamma_d \deq \mathcal N(0, I_d)$, $\Phi$ for the standard normal CDF, and $[z]_+ \deq \max\{z, 0\}$. For a set $A \subseteq \R^d$, $\ind_A$ is its $\{0, 1\}$-indicator whereas $\iota_A$ vanishes on $A$ and equals $+\infty$ outside $A$.

For probability measures $\rho$ and $\nu$, total variation distance is $\norm{\rho - \nu}_\TV \deq \sup_A |\rho(A) - \nu(A)|$, and when $\rho \ll \nu$ with density ratio $w = \D\rho/\D\nu$, the chi-squared and Kullback--Leibler divergences are $\chi^2(\rho \mmid \nu) \deq \int (w - 1)^2 \dd\nu$ and $\KL(\rho \mmid \nu) \deq \int w\log w \dd\nu$ (set to $+\infty$ if $\rho \not\ll \nu$). We say that $\nu$ satisfies a Poincar\'e inequality $\PI(1/a)$ with gap $a > 0$ if $\Var_\nu w \le a^{-1}\,\E_\nu\norm{\nabla w}^2$ for all $w \in H^1(\nu)$.

\paragraph{Counting queries.} In our oracle model, applying $K$ or $K^\T$, evaluating $f$ or $g$, and computing $\prox_{\eta_f f}$ or $\prox_{\tau g}$ each cost one block query.

Throughout, we write $A \lesssim B$ (and $A = \cO(B)$) to mean $A \le cB$ for a universal constant $c > 0$, $A \asymp B$ for both $A \lesssim B$ and $B \lesssim A$, and $\Otilde$ to suppress polylogarithmic factors as specified in each table.

\paragraph{Proposal construction.}
For $\eta > 0$ and a proper closed convex function $\varphi$, the Moreau envelope
\begin{align*}
  \varphi^\eta(x) \deq \min_{z \in \R^d} \Bigl\{\varphi(z) + \frac{1}{2\eta}\,\norm{x - z}^2\Bigr\}
\end{align*}
is convex and differentiable everywhere on $\R^d$, with $(1/\eta)$-Lipschitz gradient $\nabla\varphi^\eta(x) = \eta^{-1}(x - \prox_{\eta\varphi}(x))$, where $\prox_{\eta\varphi}(x)$ denotes the unique minimizer. For the Lipschitz first block $f$, smoothing lowers $f(Kx)$ uniformly by at most $\eta_f L_f^2 / 2$, so setting $\eta_f = L_f^{-2}$ inflates the normalizing integral by at most $\sqrt{e}$.

For $g$, even the interior can be costly. Smoothing a truncated quadratic flattens it throughout $\scrC$ and can inflate the normalizing constant exponentially in $d$ (Experiment~D in Section~\ref{sec:ablations} and Appendix~\ref{app:ablate-peeling}). We therefore retain any known quadratic $Q(x) \deq \frac{\alpha'}{2}\,\norm{x-x_0}^2$ ($x_0 \in \R^d$, $\alpha'\ge 0$) for which $h \deq g-Q$ is convex, and smooth only $h$. We may always take $Q=0$. Completing the square reduces $\prox_{\eta_g h}$ to one rescaled call to $\prox_{\tau g}$ when $\alpha'\eta_g<1$ (Lemma~\ref{lem:peel-prox}).

With $Q$ held intact, smoothing $h$ adds mass in only two ways: by shifting interior level sets down slopes of $h$, and by leaking weight across the boundary $\partial\scrC$. Both effects are captured by the \emph{weighted perimeter} of $h$,
\begin{align}\label{eq:perim-main}
  \scrP_h(\pi) \deq \E_\pi \norm{\nabla h} + \frac{1}{Z} \int_{\partial\scrC} e^{-F(z)} \dd \scrH^{d-1}(z)\,,
\end{align}
where $\scrH^{d-1}$ denotes $(d-1)$-dimensional Hausdorff surface measure and $\nabla h$ is evaluated almost everywhere in $\intr\scrC$. On the real line with $h(x) = |x|$, there is no boundary and the unit interior slope gives $\scrP_h(\pi) = 1$; for the half-normal with $Q(x) = x^2/2$ and $h = \iota_{[0,\infty)}$, the interior slope vanishes and only the boundary point $z = 0$ contributes, giving $\scrP_h(\pi) = \sqrt{2/\pi}$.

Given any certified upper bound $P > 0$ with $P \ge \scrP_h(\pi)$, write $V \deq F - F_\star$ and define the proposal potential $V_\eta$ and smoothing scales $\eta = (\eta_f, \eta_g)$ by
\begin{align}\label{eq:scales-main}
  V_\eta &\deq f^{\eta_f}\circ K + Q + h^{\eta_g} - F_\star\,, \notag \\
  \eta_f &\deq L_f^{-2}\,, \qquad \eta_g \deq \min\bigl\{(4P^2)^{-1},\, (2\alpha')^{-1}\bigr\}\,,
\end{align}
omitting the first envelope if $f$ is constant and reading $1/0 = \infty$. Here $P\sqrt{\eta_g} \le 1/2$ ensures that smoothing $h$ at most doubles the normalizing integral, while $\alpha'\eta_g \le 1/2$ keeps the rescaled proximal parameter for $g$ within $2\eta_g$. Write $\pi_\eta \propto e^{-V_\eta}$. Once the problem (and hence $d$ and $P$) is fixed, both $\eta_f$ and $\eta_g$ stay fixed no matter how small we choose the target error $\varepsilon$.

\begin{figure*}[t]
\centering
\includegraphics[width=\textwidth]{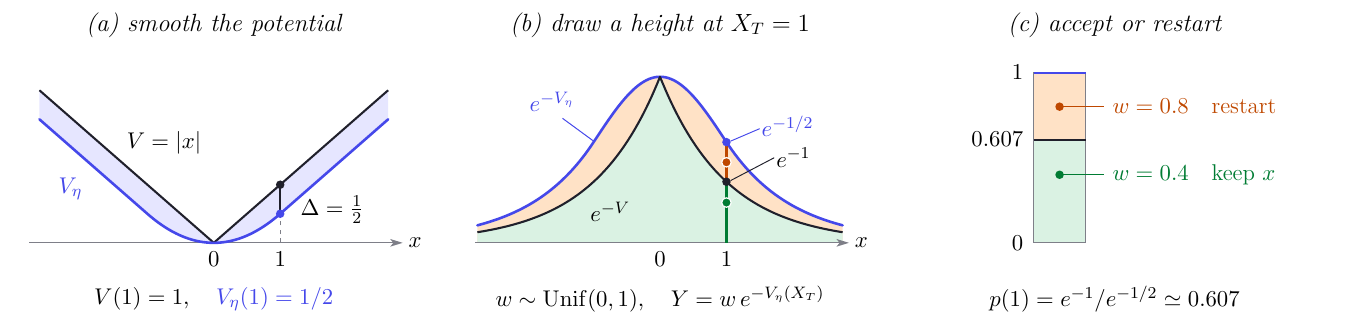}
\caption{\textbf{Terminal rejection on the one-dimensional Laplace target $V(x)=|x|$.} (a)~\emph{Smooth proposal construction:} replacing $V(x)=|x|$ (black) by its Moreau envelope $V_\eta(x)$ at fixed scale $\eta=1$ (blue) rounds the kink at $0$ into a quadratic core on $[-1, 1]$ and lowers the potential outside (for example, at $x=1$, $V(1)=1$ whereas $V_\eta(1)=1/2$, giving gap $\Delta = 1/2$), so $e^{-V_\eta} \ge e^{-V}$ everywhere. (b)~\emph{Vertical slice test at the trajectory endpoint:} after simulating BPS on $V_\eta$ up to time $T$ to obtain a candidate endpoint (shown at $X_T = 1$, where $e^{-V_\eta(1)} = e^{-1/2}$ and $e^{-V(1)} = e^{-1}$), drawing $w \sim \Unif(0, 1)$ selects a uniform height $Y = w e^{-V_\eta(X_T)}$ below the proposal curve; heights in the green region ($Y \le e^{-V(X_T)}$) lie under the target curve, whereas heights in the orange band ($e^{-V(X_T)} < Y \le e^{-V_\eta(X_T)}$) represent excess mass added by smoothing. (c)~\emph{Accept-or-restart decision:} rescaling the vertical slice at $X_T = 1$ to $[0, 1]$ yields acceptance threshold $p(1) = e^{-1}/e^{-1/2} = e^{-1/2} \simeq 0.607$; a draw $w = 0.4 \le p(1)$ (green dot) returns $X_T$ as the output sample, whereas $w = 0.8 > p(1)$ (orange dot) discards $X_T$ and restarts an independent trial from $t = 0$.}
\label{fig:moreau}
\end{figure*}

\paragraph{From a proposal to an output.}
Start each trial with an independent position $X_0 \sim \rho_0$ and velocity $V_0 \sim \gamma_d$. Use event-anchored Poisson thinning (Algorithm~\ref{alg:abps}) to simulate BPS on $V_\eta$ until time $T$ and accept the endpoint $x = X_T$ with probability
\begin{align}\label{eq:rejection-intro}
  p(x) \deq \exp\bigl(V_\eta(x) - V(x)\bigr)\,,
\end{align}
returning $x$ on acceptance and starting a new trial on rejection. Because $V_\eta \le V$ pointwise (with $V(x) = +\infty$ and $p(x) = 0$ outside $\dom(g)$), $p(x)$ always lies in $[0, 1]$, and the unknown minimum $F_\star$ cancels between $V_\eta$ and $V$. Figure~\ref{fig:moreau} illustrates this three-step procedure on the Laplace density.

\begin{table*}[!ht]
\centering
\caption{Upper bounds on expected block queries for $\TV$ error $\varepsilon$, including restarts. All rows use the same terminal test with a convex $\beta$-smooth proposal potential, a bounded mass ratio and independent starts satisfying $\chi^2(\rho_0\mmid\pi)\le M_0$. Rows~1--2 allow any finite $M_0$; rows~3--6 assume $M_0=\cO(1)$.}
\label{tab:sampler}
\small
\begin{minipage}{\linewidth}
\textbf{Notation.} Let $a$ be a Poincar\'e gap of the proposal law and $m$ a strong convexity parameter of its potential. Set
\[
   \kappa_a \deq \frac{\beta}{a}, \qquad
   \kappa_m \deq \frac{\beta}{m}, \qquad
   \ell_\varepsilon \deq 1+\log\!\left(\frac{1+M_0}{\varepsilon}\right).
\]
$\Otilde$ hides logarithmic factors in $d$, the relevant ratio $\kappa_a$ or $\kappa_m$, and $1/\varepsilon$.
\end{minipage}\par\smallskip
\begin{tabular*}{\textwidth}{@{\extracolsep{\fill}}llll@{}}
\toprule
Method & Additional assumption & Expected queries & Source or derivation\\
\midrule
\textbf{TR-BPS (ours)} & Gap $a$ & $\cO(d\sqrt{\kappa_a}\,\ell_\varepsilon)$ & Theorem~\ref{thm:headline} (Alg.~\ref{alg:abps})\\
Windowed BPS & Gap $a$ & $\cO(d\sqrt{\kappa_a}\,\ell_\varepsilon)$ & Appendix~\ref{app:samplers}, using \citet{lu2026windowed}\\
Proximal sampler & Gap $a$ & $\Otilde(d^{1/2}\kappa_a)$ & Appendix~\ref{app:samplers}, using \citet{chen2026fors}\\
\midrule
Underdamped Langevin & $C^2$, gap $a$ & $\Otilde(d^{1/3}\kappa_a^{2/3})$ & \citet[Thm.~3.2(i)]{chen2026diffusions}\\
\midrule
MALA & $C^2$, strong convexity $m$ & $\Otilde(d^{1/2}\kappa_m)$ & \citet[Thm.~7.3.5]{chewi2026book}\\
Proximal BPS & $C^2$, strong convexity $m$ & $\Otilde(d^{1/4}\sqrt{\kappa_m})$ & \citet[Cor.~4.4]{chen2026proximalbps}\\
\bottomrule
\end{tabular*}
\end{table*}

\begin{theorem}[Accuracy and expected query cost]\label{thm:headline}
In the setting above, suppose $\pi_\eta$ satisfies the Poincar\'e inequality
$\Var_{\pi_\eta} w \le a^{-1}\,\E_{\pi_\eta}\norm{\nabla w}^2$ for all $w \in H^1(\pi_\eta)$ and some known $a > 0$, and suppose independent initial positions with law $\rho_0$ are available with known $\chi^2(\rho_0 \mmid \pi) \le M_0 < \infty$. Put
\begin{align*}
  \beta \deq L_f^2 \norm{K}_\op^2 + 4P^2 + 3\alpha'\,, \qquad
  \kappa_a \deq \beta/a\,,\qquad
  \ell_\varepsilon \deq 1+\log((1+M_0)/\varepsilon)\,.
\end{align*}
For every $0 < \varepsilon < 1$, TR-BPS (Algorithm~\ref{alg:abps}) tuned as in Section~\ref{sec:flight} returns a position within $\TV$ distance $\varepsilon$ of $\pi$ using
\begin{align*}
  \cO\bigl(d\sqrt{\kappa_a}\,\ell_\varepsilon\bigr)
    = \cO\Bigl(d\sqrt{\beta/a}\,\bigl[1 + \log\bigl((1 + M_0)/\varepsilon\bigr)\bigr]\Bigr)
\end{align*}
expected block queries, as in the first row of Table~\ref{tab:sampler}. This counts all rejected trials but excludes the cost of generating the supplied starts.
\end{theorem}

\begin{proof}
Imagine generating independent, identically distributed trials in advance. Let $N$ be the index of the first acceptance and $\Nq^{(j)}$ the block queries for trial $j$, including its terminal test. The algorithm pays $\Nq \deq \sum_{j=1}^N \Nq^{(j)}$. A trial's cost may depend on whether it succeeds. What matters is that we reach trial $j$ exactly when the preceding $j-1$ tests have failed. Thus $\E[\Nq^{(j)}\ind_{\{N \ge j\}}] = \E\Nq^{(1)}\,\Prob(N \ge j)$. Summing over $j \ge 1$ by Tonelli's theorem gives Wald's identity:
\begin{align}\label{eq:cost-intro}
  \E\Nq
  = \E\sum_{j=1}^N \Nq^{(j)}
  = \underbrace{\quad \E\Nq^{(1)} \quad}_{\text{queries per trial}}
    \quad\times\quad
    \underbrace{\quad \vphantom{\Nq^{(1)}}\E N \quad}_{\text{trials per output}}\,.
\end{align}
The first factor averages over both successful and unsuccessful trials. To bound the second, we first compute the acceptance probability at equilibrium.

\emph{Mass of the proposal.}
Write $Z_0 \deq \int e^{-V(x)} \dd x = e^{F_\star} Z$ and $Z_{\eta,0} \deq \int e^{-V_\eta(x)} \dd x$. By Lemma~\ref{lem:headline},
\begin{align*}
  C_0 \deq \frac{Z_{\eta,0}}{Z_0} \le C \deq 2\sqrt{e}\,,
\end{align*}
so $C_0 p\,\D\pi_\eta = \D\pi$: an exact draw from $\pi_\eta$ passes the terminal test with equilibrium probability $p_{\rm acc} = \pi_\eta(p) = 1/C_0$ and, conditioned on acceptance, has law $\pi$. Moreover, $\D\pi / \D\pi_\eta = C_0 p \le C_0 \le C$ transfers the warm-start bound from $\pi$ to $\pi_\eta$ as $1 + \chi^2(\rho_0 \mmid \pi_\eta) = \E_{\rho_0}[\D\rho_0/\D\pi_\eta] \le C\,\E_{\rho_0}[\D\rho_0/\D\pi] \le C(1 + M_0)$.

\emph{Number of trials.}
Let $\nu_T \deq \Law(X_T)$ be the pre-test endpoint law and $\hat p \deq \nu_T(p)$ its actual acceptance probability. Writing $T_* \deq \sqrt{d/a}\,\ell_\varepsilon$, Proposition~\ref{prop:position} chooses a deterministic horizon $T \lesssim T_*$ for which the accepted output lies within $\TV$ distance $\varepsilon$ of $\pi$ and
\begin{align*}
  \E N = \frac{1}{\hat p} < 9.2\,.
\end{align*}
Thus $C_0$ is the equilibrium benchmark for $\E N$; the actual mean is determined by the law at time $T$.

\emph{Cost of simulating and testing one trajectory.}
Let $\Ngradtrial$ count gradient evaluations along a fresh trajectory, before the terminal test and without conditioning on acceptance. Evaluating $\nabla V_\eta$ requires at most four block queries (one application each of $K$ and $K^\T$, plus two single-block proximal maps), and evaluating $p(X_T)$ requires at most seven (one application of $K$, two proximal maps, and four block values). Combining Proposition~\ref{prop:count-main} with $a \le \beta$ (proved in Appendix~\ref{app:event-count}) yields
\begin{align*}
  \E\Nq^{(1)} \le 7 + 4\,\E\Ngradtrial
  \lesssim 1 + T_*\sqrt{\beta d}
  \lesssim d\sqrt{\beta/a}\,\ell_\varepsilon\,.
\end{align*}
Substituting this estimate and $\E N < 9.2$ into~\eqref{eq:cost-intro} completes the proof.
\end{proof}

\begin{remark}[Instantiating Theorem~\ref{thm:headline} in composite models]\label{rem:extensions}
Three practical aspects clarify how Theorem~\ref{thm:headline} applies to concrete targets and relates to the alternative inner samplers in Table~\ref{tab:sampler}:
\begin{enumerate}[label=(\arabic*),leftmargin=2em,itemsep=2pt]
  \item \emph{Retaining already-smooth terms without excess mass.} Theorem~\ref{thm:headline} smooths both blocks so as to handle nonsmooth $f$ and $g$, but any block that is already smooth should be kept intact rather than smoothed again. Specifically, if $f$ already has a $\beta_f$-Lipschitz gradient, omitting its Moreau envelope replaces $L_f^2\norm{K}_\op^2$ by $\beta_f\norm{K}_\op^2$ in $\beta$ and avoids the $\sqrt{e}$ mass inflation from $f$. Likewise, when $g = g_{\rm sm} + g_{\rm ns}$ splits into a differentiable convex data-fidelity loss $g_{\rm sm}$ (with $\beta_{\rm sm}$-Lipschitz gradient) and a nonsmooth regularizer $g_{\rm ns}$---as in logistic regression with $\ell_1$ penalties (Experiment~E, Section~\ref{sec:logreg-exp})---absorbing $g_{\rm sm}$ directly into the unsmoothed base potential adds $\beta_{\rm sm}$ to $\beta$ without inflating $C_0$, and restricts the weighted perimeter~\eqref{eq:perim-main} to $g_{\rm ns}$ alone.
  \item \emph{Verifying the proposal Poincar\'e gap $a$ from target properties.} The hypothesis $\PI(1/a)$ on $\pi_\eta$ can be certified directly in two standard regimes. When $F$ is $\alpha$-strongly convex ($\alpha > 0$) through $g$, quadratic peeling with $\alpha' = \alpha$ preserves $\alpha$-strong convexity of $V_\eta$ (Lemma~\ref{lem:peel-prox}), so Bakry--\'Emery \citep{bakry1985diffusions} certifies $a = \alpha$ immediately. When $\alpha = 0$ and the nonsmooth blocks are globally Lipschitz, balancing the uniform Moreau gap bounds keeps $0 \le V - V_\eta \le 1$ everywhere, so Holley--Stroock bounded perturbation \citep{holley1987logarithmic} transfers any target Poincar\'e gap $\alpha_0$ directly to $a = \alpha_0 / e$ with $C_0 \le e$ (see Appendix~\ref{app:logreg} for Experiment~E).
  \item \emph{Why choose BPS?} The terminal test only requires an accurate sample from $\pi_\eta$ (Appendix~\ref{app:samplers}). The choice of sampler depends on what smoothing guarantees. For instance, the Moreau envelope of $|x|$ has a Lipschitz derivative but is affine in the tails, and its second derivative jumps at the two Huber thresholds. The bounds in rows~4--6 of Table~\ref{tab:sampler} require $C^2$ regularity or strong convexity, whereas the first three rows apply as soon as the convex, smooth proposal has a Poincar\'e gap.

  For $M_0=\cO(1)$, compare the first and third rows. Ignoring logarithms, the ratio of their bounds is $d\sqrt{\kappa_a}/(\sqrt d\,\kappa_a)=\sqrt{d/\kappa_a}$. Thus the BPS bound is smaller for $\kappa_a\gg d$, and the proximal sampler bound is smaller for $\kappa_a\ll d$. Both BPS bounds also allow arbitrary finite $M_0$ at logarithmic cost. Straight flights let us exploit local curvature to reduce the number of rejected proposals (Section~\ref{sec:clock-cost}).
\end{enumerate}
\end{remark}

\section{Mass and Smoothness of the Proposal}\label{sec:mass}

The proof of Theorem~\ref{thm:headline} uses the smoothing scales twice. Larger scales lower the smoothness bound used to simulate each trajectory, but can increase the mass ratio $C_0$ and hence the number of trials at equilibrium. The next lemma quantifies both effects for the choice in~\eqref{eq:scales-main}.

\begin{lemma}[Cost of smoothing]\label{lem:headline}
For the proposal~\eqref{eq:scales-main}, the mass ratio $C_0$ is at most $2\sqrt{e}$ and $\nabla V_\eta$ is $\beta$-Lipschitz. Each evaluation of $\nabla V_\eta$ or $p$ takes $\cO(1)$ block queries.
\end{lemma}

\begin{proof}
\emph{The Lipschitz block.}
Since $f$ is $L_f$-Lipschitz, $f(Kx) - f(z) \le L_f \norm{Kx - z}$ for all $z$, and maximizing $L_f r - r^2/(2\eta_f)$ over $r \ge 0$ gives the uniform pointwise bound $0 \le f - f^{\eta_f} \le \eta_f L_f^2 / 2 = 1/2$ at $\eta_f = L_f^{-2}$. Smoothing $f$ therefore inflates the normalizing integral by at most $e^{1/2} = \sqrt{e}$. It remains to show that replacing $h$ by $h^{\eta_g}$ inflates the remaining integral by at most a factor of $2$. No pointwise comparison can work here: when $h = \iota_\scrC$, the difference $h - h^{\eta_g}$ is $+\infty$ everywhere outside $\scrC$.

\emph{Growth under displacement.}
Instead of bounding $h - h^{\eta_g}$ pointwise, we track how much mass appears when $h$ is allowed to shift horizontally by at most distance $r$. Set $F_0 \deq f\circ K + Q - F_\star$, and for $r \ge 0$ define
\begin{align*}
  h_r(x) \deq \inf_{\norm{z - x} \le r} h(z)\,, \qquad
  \phi_h(r) \deq \int_{\R^d} e^{-F_0(x) - h_r(x)} \dd x\,.
\end{align*}
When $h = \iota_\scrC$, $\phi_h(r)$ is simply the $e^{-F_0}$-weighted mass of the $r$-neighborhood of $\scrC$. In general, $\phi_h(r)$ is the $e^{-F_0(x)-t}$-weighted volume of the epigraph of $h$ thickened horizontally by a radius-$r$ disk, and this picture explains the two terms in~\eqref{eq:perim-main}: along the interior graph of $h$, the horizontal normal component times surface area gives $\norm{\nabla h}\dd x$, while along the vertical walls over $\partial\scrC$ it gives the boundary integral. Lemma~\ref{lem:steiner} (proved in Appendix~\ref{app:variation}) makes this precise and gives the initial logarithmic derivative
\begin{align*}
  (\log \phi_h)'(0+) = \scrP_h(\pi)\,.
\end{align*}
Partial minimization preserves joint convexity of $(x, r) \mapsto F_0(x) + h_r(x)$, so Pr\'ekopa's theorem implies that $\log\phi_h$ is concave on $[0, \infty)$. Its tangent line at $r = 0$ therefore bounds $\phi_h$ globally for all $r \ge 0$:
\begin{align*}
  \phi_h(r) \le \phi_h(0)\, e^{Pr}\,.
\end{align*}

\emph{From displacement to smoothing.}
At each $x \in \R^d$, let $r_x \deq \norm{x - \prox_{\eta_g h}(x)}$ be the proximal displacement of $h$. By definition, $h^{\eta_g}(x) = h(\prox_{\eta_g h}(x)) + r_x^2/(2\eta_g) \ge h_{r_x}(x) + r_x^2/(2\eta_g)$. Writing the Gaussian factor $e^{-r_x^2/(2\eta_g)}$ as the tail integral $\int_{r_x}^\infty (r/\eta_g)\,e^{-r^2/(2\eta_g)} \dd r$ and noting that $h_{r_x}(x) \ge h_r(x)$ whenever $r \ge r_x$, we obtain
\begin{align*}
  e^{-h^{\eta_g}(x)}
  \le \int_{r_x}^\infty e^{-h_r(x)}\,\frac{r}{\eta_g}\,e^{-r^2/(2\eta_g)} \dd r\,.
\end{align*}
Extending the lower limit to $0$, multiplying by $e^{-F_0(x)}$, and exchanging the order of integration via Tonelli's theorem (illustrated in Figure~\ref{fig:proof-layers}) pairs the exponential perimeter growth $\phi_h(r) \le \phi_h(0)\,e^{Pr}$ against the Gaussian penalty $e^{-r^2/(2\eta_g)}$. Substituting $u = r/\sqrt{\eta_g}$ with $\omega_h \deq P\sqrt{\eta_g} \le 1/2$ and writing $u = (u - \omega_h) + \omega_h$ gives
\begin{align*}
  \frac{\int e^{-F_0 - h^{\eta_g}}}{\phi_h(0)}
  &\le \int_0^\infty u\,e^{-u^2/2}\,\frac{\phi_h(\sqrt{\eta_g}\,u)}{\phi_h(0)} \dd u \\
  &\le \int_0^\infty u\,e^{-u^2/2 + \omega_h u} \dd u
  = 1 + \sqrt{2\pi}\,\omega_h\,e^{\omega_h^2/2}\Phi(\omega_h)
  < 1.983 < 2\,.
\end{align*}
The rescaling $r = \sqrt{\eta_g}\,u$ shows why $P$ enters $\eta_g$ quadratically as $(4P^2)^{-1}$, and why $\eta_g$ needs no dependence on $\varepsilon$.

\emph{Block queries.}
Finally, set $c \deq 1 - \alpha'\eta_g \ge 1/2$. Completing the square in $h(z) + \frac{1}{2\eta_g}\,\norm{z - x}^2 = (g(z) - Q(z)) + \frac{1}{2\eta_g}\,\norm{z - x}^2$ yields
\begin{align*}
  \prox_{\eta_g h}(x) = \prox_{(\eta_g/c) g}\!\left(x_0 + \frac{x - x_0}{c}\right),
\end{align*}
so $\prox_{\eta_g h}(x)$ requires only one call to the supplied proximal oracle for $g$ (Lemma~\ref{lem:peel-prox}). Restoring $Q$ preserves curvature at least $\alpha'$ while bounding the gradient Lipschitz constant of $V_\eta$ by $L_f^2\norm{K}_\op^2 + \alpha' + 1/\eta_g = L_f^2\norm{K}_\op^2 + \alpha' + \max\{4P^2, 2\alpha'\} \le \beta$. The Moreau gradient formula computes $\nabla V_\eta$ from the two proximal points, and evaluating $f$ and $g$ at the original and proximal points gives $p(x)$ without knowledge of $F_\star$.
\end{proof}

\begin{proofdiagram}
\begin{tikzpicture}[proof picture]
\foreach \s/\head in {0/{Fix $x$ and increase the radius},8/{Fix $r$ and collect the points}}{
  \begin{scope}[xshift=\s cm]
    \node[panel] at (0,3.01) {\head};
    \fill[proofblue!9] (-3,2)--(-1,0)--(1,0)--(3,2)--(3,2.45)--(-3,2.45)--cycle;
    \draw[axis line,->] (-3.24,0)--(3.31,0) node[right] {$x$};
    \draw[axis line,->] (-3.07,0)--(-3.07,2.64) node[left] {$r$};
    \draw[main line] (-3,2)--(-1,0)--(1,0)--(3,2);
    \node[below] at (-1,0) {$-1$};
    \node[below] at (1,0) {$1$};
    \node[above] at (0,0) {$\scrC$};
    \ifnum\s=0
      \draw[guide] (-3.07,1.19) node[left] {$r_x$}--(2.19,1.19)--(2.19,0) node[below] {$x$};
      \fill[proofrust] (2.19,1.19) circle (2pt);
      \draw[change,->] (2.19,1.19)--(2.19,2.45);
      \node[proofrust,left] at (2.13,1.86) {all $r\ge r_x$};
    \else
      \draw[guide] (-3.07,1.19) node[left] {$r$}--(-2.19,1.19);
      \draw[change,|<->|] (-2.19,1.19)--(2.19,1.19) node[midway,above] {$[-1-r,1+r]$};
      \draw[guide] (-2.19,1.19)--(-2.19,0) (2.19,1.19)--(2.19,0);
    \fi
  \end{scope}
}
\end{tikzpicture}
\caption{\textbf{Two ways to slice the same region.} For $h=\iota_{[-1,1]}$, the blue region consists of pairs $(x,r)$ for which the ball of radius $r$ about $x$ reaches the interval. Integrating $(r/\eta_g)e^{-r^2/(2\eta_g)}$ up a vertical slice gives $e^{-r_x^2/(2\eta_g)}$. Integrating $e^{-F_0(x)}$ across a horizontal slice gives $\phi_h(r)$.}\label{fig:proof-layers}
\end{proofdiagram}

\Needspace{13\baselineskip}
\section{Simulating BPS and Testing the Endpoint}\label{sec:flight}

\begin{figure*}[t]
\centering
\includegraphics[width=0.98\textwidth]{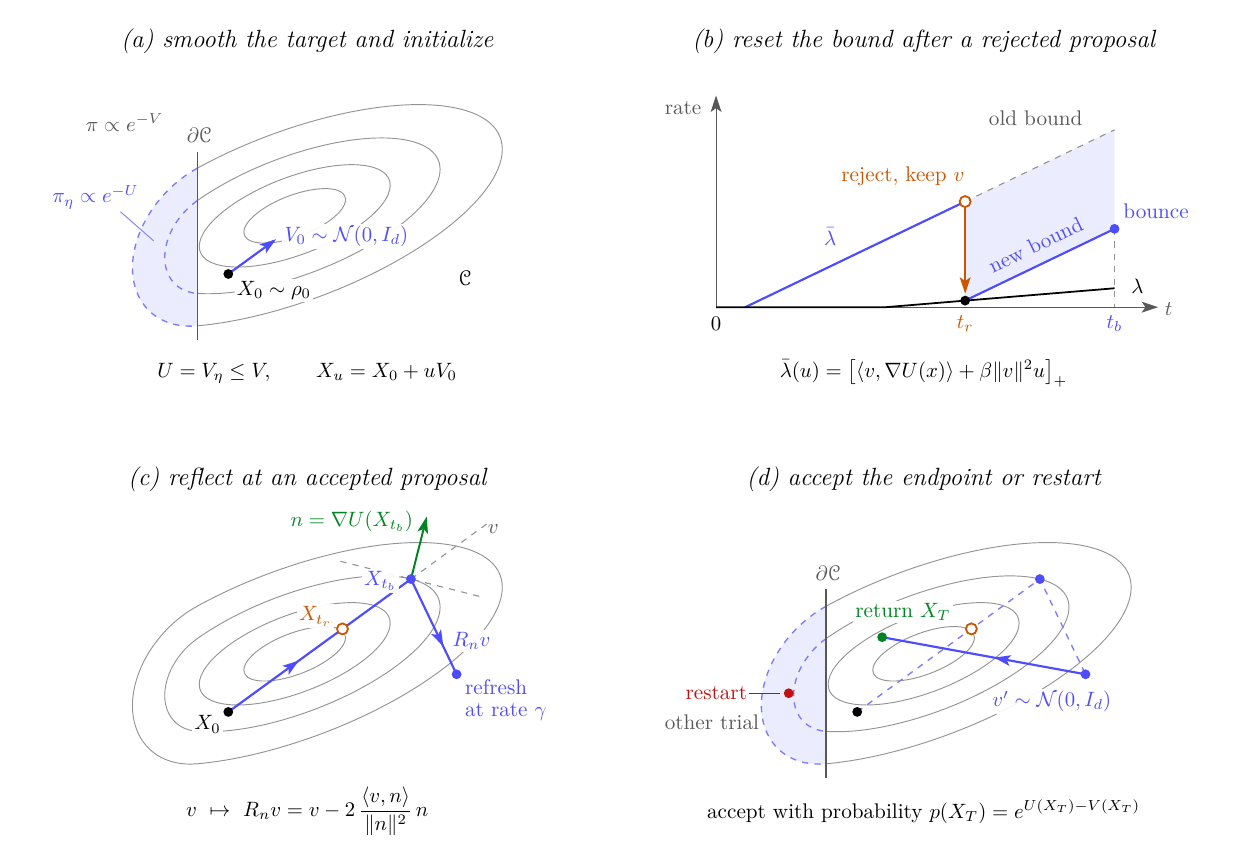}
\caption{\textbf{TR-BPS (Algorithm~\ref{alg:abps}) on a Gaussian restricted to a half-space $\scrC$.} (a)~Smoothing extends the contours beyond the wall. (b)~A rejected bounce proposal at $t_r$ leaves the velocity unchanged; the fresh gradient resets the upper rate to the bounce rate $\lambda_{t_r}$, removing the shaded excess area (here $u$ denotes elapsed time since the last anchor). (c)~At $t_b$ the particle reflects across the tangent to the level set of $U = V_\eta$, and a later refresh draws a new velocity. (d)~The terminal test returns the green endpoint, whereas the red endpoint of a separate trial triggers an independent restart.}
\label{fig:anchored-bps}
\end{figure*}

The proof of Theorem~\ref{thm:headline} factored the expected query cost in~\eqref{eq:cost-intro} into the expected number of trials $\E N$ and the expected queries per trial $\E\Nq^{(1)}$. Lemma~\ref{lem:headline} established that the smooth proposal potential $U \deq V_\eta$ constructed in Section~\ref{sec:mass} has $\beta$-Lipschitz gradient, mass ratio $C_0 \le 2\sqrt{e}$, and $\cO(1)$ block-query cost per gradient or acceptance evaluation. What remains is to generate a candidate endpoint $X_T$ approximately distributed as $\pi_\eta \propto e^{-U}$ in finite continuous time and establish the two per-trial estimates invoked in Theorem~\ref{thm:headline}: choosing $(\gamma, T)$ so that terminal rejection achieves $\TV$ error at most $\varepsilon$ with $\E N < 9.2$ (Proposition~\ref{prop:position}, Section~\ref{sec:position}), and bounding the expected number of gradient evaluations $\E\Ngradtrial$ along one trajectory of duration $T$ (Proposition~\ref{prop:count-main}, Section~\ref{sec:counts}). We begin by specifying the continuous-time BPS dynamics on $U$ and its exact event-anchored simulation in Algorithm~\ref{alg:abps} (Figure~\ref{fig:anchored-bps}), where each outer-loop iteration runs one trajectory up to time $T$ and applies one endpoint test~\eqref{eq:rejection-intro}; rejected bounce proposals inside the inner loop evaluate $\nabla U$ and reset the affine thinning envelope without changing the velocity or restarting the trial.

\paragraph{Dynamics.}
Starting from $(X_0, V_0) \sim \rho_0 \otimes \gamma_d$ with $\gamma_d = \mathcal N(0, I_d)$, the particle moves linearly as $x + uv$ between events. It reflects its velocity off the level set of $U$ at inhomogeneous rate $[\inner{v}{\nabla U(x)}]_+$ via
\begin{align*}
  R_n v \deq v - 2\,\frac{\inner{v}{n}}{\norm{n}^2}\,n\,, \qquad n = \nabla U(x)
\end{align*}
(with $R_0 v \deq v$ when $\nabla U(x) = 0$), and independently refreshes its velocity from $\gamma_d$ at constant rate $\gamma > 0$. The invariant law is $\mu \deq \pi_\eta \otimes \gamma_d$ \citep[Proposition~1]{bouchard2018bouncy}.

\paragraph{Simulating the anchored bounce clock.}
We simulate bounce times without integrating $\nabla U$ numerically along the line. Suppose we stand at an anchor $(x, v)$ where $n = \nabla U(x)$ has just been evaluated, and put $s \deq \inner{v}{\nabla U(x)}$ and $q \deq \norm{v}^2$. If $U$ is $m$-strongly convex (allowing $m = 0$ under convexity alone) and $\beta$-smooth, the directional derivative $u \mapsto \inner{v}{\nabla U(x + uv)}$ after elapsed flight time $u \ge 0$ increases by at least $mqu$ and at most $\beta qu$. Hence the true bounce rate $\lambda(u) \deq [\inner{v}{\nabla U(x + uv)}]_+$ is majorized by the piecewise-linear envelope
\begin{align}
  \bar\lambda(u) &\deq [s + \beta qu]_+\,, \notag \\
  0 &\le \bar\lambda(u) - \lambda(u) \le (\beta - m)qu\,.
  \label{eq:upper-main}
\end{align}
The \emph{anchored bounce clock} is adaptive thinning \citep[Algorithm~2]{bouchard2018bouncy} with the upper rate~\eqref{eq:upper-main}. Lines~7--9 of Algorithm~\ref{alg:abps} draw $E\sim\Exp(1)$ and solve $\int_0^\tau\bar\lambda(z)\dd z=E$ using~\eqref{eq:abps-clock}. If this proposal precedes both the refresh and the horizon, we reflect with probability $\lambda(\tau)/\bar\lambda(\tau)$. Line~12 computes the new gradient \emph{before} this decision. Hence even if line~17 rejects the proposal, the next pass through line~7 uses the new gradient and starts the local clock at zero. The process time $t$ keeps advancing. Thinning preserves the continuous-time BPS law.

For example, let $U(x)=x^2/2$, start at $x=0$ with $v=1$, and use the valid but loose bound $\beta=2$. At a candidate time $u=1$, the true rate is $1$ and the upper rate is $2$. If the proposal is rejected, the particle continues from $x=1$ with $v=1$. After a further time $r$, the new bound is $1+2r$, whereas the old bound would be $2+2r$. Only rejection at the terminal test starts another trial.

\begin{algorithm}[t]
\caption{Terminal-Rejection BPS (TR-BPS)}\label{alg:abps}
\begin{algorithmic}[1]
\REQUIRE $\nabla U, p, \beta$, independent draws from $\rho_0$, and $(\gamma, T)$ from Section~\ref{sec:position}.
\REPEAT
\STATE Draw $x \sim \rho_0$ and $v \sim \gamma_d$ independently. Set $t = 0$.
\IF{$T > 0$}
\STATE $n \gets \nabla U(x)$
\ENDIF
\WHILE{$t < T$}
\STATE $s \gets \inner{v}{n}$, $q \gets \norm{v}^2$
\STATE Draw $E \sim \Exp(1)$ and $\tau_r \sim \Exp(\gamma)$ independently.
\STATE Set $\tau = \inf\{z \ge 0 : \int_0^z [s + \beta q z']_+ \dd z' \ge E\}$. \hfill\textit{Propose a bounce.}
\STATE $u \gets \min\{\tau, \tau_r, T - t\}$, $x \gets x + uv$, $t \gets t + u$
\IF{$t < T$}
\STATE $n \gets \nabla U(x)$ \hfill\textit{Update the anchor, even if the proposal is rejected.}
\IF{$u = \tau_r$}
\STATE Draw $v \sim \gamma_d$.
\ELSE
\STATE Draw $w \sim \Unif(0, 1)$.
\IF{$w[s + \beta qu]_+ < [\inner{v}{n}]_+$}
\STATE $v \gets R_n v$
\ENDIF
\ENDIF
\ENDIF
\ENDWHILE
\STATE Draw $w_{\rm out} \sim \Unif(0, 1)$ independently.
\UNTIL{$w_{\rm out} \le p(x)$}
\STATE \textbf{return} $x$
\end{algorithmic}
\end{algorithm}

\subsection{Endpoint Accuracy and Acceptance Probability}\label{sec:position}

Before specifying $(\gamma, T)$, we first ask how accurate the endpoint must be for the terminal test to work. Let $\nu_t \deq \Law(X_t)$ denote the position marginal prior to testing. Whenever $\nu_T(p) > 0$, independence across trials implies that the first accepted output $X_{\rm out}$ has the reweighted law of a single endpoint:
\begin{align*}
  \Prob(X_{\rm out} \in A) = \frac{\nu_T(p\ind_A)}{\nu_T(p)}\,, \qquad
  \pi(A) = \frac{\pi_\eta(p\ind_A)}{\pi_\eta(p)} \quad \text{for every measurable } A\,.
\end{align*}
Terminal rejection removes the smoothing discrepancy between $\pi_\eta$ and $\pi$, while any finite-time mixing error between $\nu_T$ and $\pi_\eta$ passes into $X_{\rm out}$ (for instance, when $p \equiv 1$, every draw is accepted and $\Law(X_{\rm out}) = \nu_T$). In total variation, conditioning on an event of $\pi_\eta$-probability $1/C_0 \ge 1/C$ can amplify $\TV$ error by a factor of $C$ (Proposition~\ref{prop:reject}). BPS, however, contracts naturally in $L^2$, so we can track the centered position density error
\begin{align*}
  e_t \deq \norm{\D\nu_t/\D\pi_\eta - 1}_{L^2(\pi_\eta)}
\end{align*}
and apply Cauchy--Schwarz directly to the acceptance-weighted test function $p(\ind_A - \pi(A) - \xi)$ under $\pi_\eta$. Since the $\pi_\eta$-variance of $C_0 p(\ind_A - \pi(A) - \xi)$ is $\cO(C)$ rather than $\cO(C^2)$, driving $e_T$ down to $\cO(\xi/\sqrt{C})$ suffices both to keep $\hat p = \nu_T(p)$ close to $1/C_0$ and to guarantee $\varepsilon$-$\TV$ accuracy after conditioning.

\paragraph{Choice of parameters.}
Put $D \deq 1 + \sqrt{d}$ and $K_* \deq 2\sqrt{2} + \sqrt{8/\pi}$, and set
\begin{align}\label{eq:bps-params}
  r \deq \frac{1}{K_* D}\,, \qquad
  \gamma \deq (\sqrt{2}\,D + r)\sqrt{a}\,, \qquad
  A_r \deq \sqrt{\frac{1 + 2r^2}{1 - 2r^2}}\,.
\end{align}
Let $M_\eta \deq C(1 + M_0) - 1$, or substitute any smaller certified upper bound on $\chi^2(\rho_0 \mmid \pi_\eta)$. For $\xi \deq \min\{\varepsilon, 1/2\}$ and any certified upper bound $C \ge C_0 = 1/\pi_\eta(p)$, define the variance factor $\mathcal V_\xi$ and deterministic horizon $T$ by
\begin{align}
  \mathcal V_\xi &\deq C/4 + (C - 1)\xi^2\,, \notag \\
  T &\deq \frac{1}{r\sqrt{a}}
    \left[\log \frac{A_r \sqrt{M_\eta \mathcal V_\xi}}{\xi}\right]_+\,,
  \label{eq:horizon-main}
\end{align}
with the convention $T = 0$ whenever $M_\eta = 0$. Recall that $\hat p = \nu_T(p)$ and that $N$ counts trials through the first acceptance.

\begin{proposition}[Position contraction and number of trials]\label{prop:position}
Let $U = V_\eta$ be convex and globally $\beta$-smooth on $\R^d$ such that $\pi_\eta \propto e^{-U}$ satisfies $\PI(1/a)$ ($a > 0$), and start BPS from $\rho_0 \otimes \gamma_d$ with $\chi^2(\rho_0 \mmid \pi_\eta) < \infty$ using $(\gamma, r, A_r)$ in~\eqref{eq:bps-params}.
\begin{enumerate}[label=(\alph*),leftmargin=2em,itemsep=2pt]
  \item For every $t \ge 0$, the position density error contracts as
  \begin{align}\label{eq:pos-main}
    e_t \le A_r e^{-r\sqrt{a}\,t}\sqrt{\chi^2(\rho_0 \mmid \pi_\eta)}\,.
  \end{align}
  \item Suppose $0 \le p \le 1$ satisfies $C_0 p\,\D\pi_\eta = \D\pi$ with $C_0 \le C$ and $\chi^2(\rho_0 \mmid \pi_\eta) \le M_\eta < \infty$, and take $T$ from~\eqref{eq:horizon-main}. Then $e_T\sqrt{\mathcal V_\xi} \le \xi$, the first accepted endpoint obeys
  \begin{align*}
    \norm{\Law(X_{\rm out}) - \pi}_\TV \le \xi\,,
  \end{align*}
  and the expected number of trials satisfies
  \begin{align*}
    \E N = \frac{1}{\hat p}
    \le \frac{C_0}{1 - \xi\sqrt{(C - 1)/\mathcal V_\xi}}\,.
  \end{align*}
  In particular, under the hypotheses of Theorem~\ref{thm:headline} with $C = 2\sqrt{e}$ and $M_\eta \le C(1+M_0)-1$, we have $T \lesssim T_* \deq \sqrt{d/a}\,\ell_\varepsilon$ and $\E N < 9.2$.
\end{enumerate}
\end{proposition}

\begin{proof}
Appendix~\ref{app:bps-hypo} proves part~(a). To prove~(b), we use only the position error in~\eqref{eq:pos-main}.

By~\eqref{eq:horizon-main} and~\eqref{eq:pos-main}, $e_T\sqrt{\mathcal V_\xi} \le \xi$. For every $w \in L^2(\pi_\eta)$, centering $w$ before applying Cauchy--Schwarz yields
\begin{align*}
  |\nu_T(w) - \pi_\eta(w)| \le e_T\sqrt{\Var_{\pi_\eta} w}\,.
\end{align*}
Apply this first to $w = C_0 p$, which satisfies $\pi_\eta(w) = 1$ and $\Var_{\pi_\eta} w = C_0^2 \pi_\eta(p^2) - 1 \le C_0 - 1 \le C - 1$ since $0 \le p \le 1$. Using $e_T\sqrt{\mathcal V_\xi} \le \xi$, we obtain
\begin{align*}
  |C_0\hat p - 1|
  \le \frac{\xi\sqrt{C - 1}}{\sqrt{C/4 + (C - 1)\xi^2}}
  \le \sqrt{\frac{C - 1}{2C - 1}} < \frac{1}{\sqrt{2}}\,,
\end{align*}
where the middle expression is increasing in $\xi \in (0, 1/2]$. In particular, $\hat p > 0$, so independent restarts satisfy $\Prob(N > n) = (1 - \hat p)^n$ for all integers $n \ge 0$, giving $\E N = 1/\hat p \le C_0 / (1 - \xi\sqrt{(C - 1)/\mathcal V_\xi})$. Under $C_0 \le C = 2\sqrt{e}$, this evaluates to $\E N < 9.2$ (and $\E N \to C_0$ as $\varepsilon \downarrow 0$ for a fixed proposal), while $1/r = \cO(\sqrt{d})$ and $M_\eta \le C(1 + M_0)$ give $T \lesssim \sqrt{d/a}\,[1 + \log((1 + M_0)/\varepsilon)] = T_*$.

Now let $A$ be any measurable event and test $w = C_0 p(\ind_A - \pi(A) - \xi)$. Using $C_0 p\,\D\pi_\eta = \D\pi$, we have $\pi_\eta(w) = -\xi$ and, since $p^2 \le p$ and $\Var_\pi \ind_A \le 1/4$,
\begin{align*}
  \Var_{\pi_\eta} w \le C\bigl(\Var_\pi \ind_A + \xi^2\bigr) - \xi^2 \le \mathcal V_\xi\,.
\end{align*}
Hence $\nu_T(w) \le -\xi + e_T\sqrt{\mathcal V_\xi} \le 0$. Dividing by $C_0\hat p > 0$ and rearranging gives $\nu_T(p\ind_A)/\hat p \le \pi(A) + \xi$, and repeating the estimate on $A^\comp$ yields $|\Prob(X_{\rm out} \in A) - \pi(A)| \le \xi$.
\end{proof}

The rate $r\sqrt a$ in~\eqref{eq:pos-main} depends on the gap and the dimension. The smoothness bound $\beta$ enters when we convert process time into gradient evaluations.

\subsection{Expected Gradient Evaluations per Trial}\label{sec:counts}

Section~\ref{sec:position} chose $T$ to control the endpoint law. Here we fix $T$ and ask how many gradient evaluations it takes to simulate the entire path, including its initial transient. A bound on the endpoint error alone cannot count earlier events. One way to bound the true bounce rate at each time is to combine $L^2(\mu)$ contraction with Cauchy--Schwarz:
\begin{align*}
  \E\lambda_t \le \sqrt{1 + M_\eta}\,\bigl(\E_\mu \lambda_+^2\bigr)^{1/2}\,,
  \qquad \lambda_t \deq \lambda_+(X_t, V_t)\,, \quad \lambda_+(x, v) \deq [\inner{v}{\nabla U(x)}]_+\,.
\end{align*}
For $M_\eta=\cO(1)$ this suffices. For general starts, however, integrating the bound up to $T$ multiplies the cost by $\sqrt{1+M_\eta}=\sqrt{C(1+M_0)}$ for the default choice preceding~\eqref{eq:horizon-main}. This would lose the logarithmic dependence on $1+M_0$ in Theorem~\ref{thm:headline}.

Instead, we count events without assuming the process has mixed. The bounce-count argument of \citet[Section~4.2]{lu2026windowed} tracks $\inner{x-x_\star}{v}$ from a Gaussian cold start. We track $\inner{v}{\nabla U(x)}$, the observable they use for Zigzag in Section~4.3, together with the time since the last anchor. This counts refreshes, bounces and rejected proposals in one step. The initial law enters through the mean excess energy $\E[U(X_0)-\min U]$. By~\eqref{eq:initial-energy} we can control this energy using $\KL(\rho_0\mmid\pi_\eta)\le\log(C(1+M_0))$, which accounts for the logarithmic dependence.

Let $N_{\rm ev}(T)$ count all velocity refreshes and bounce proposals (both accepted and rejected) occurring strictly before time $T$, so that Algorithm~\ref{alg:abps} makes exactly
\begin{align*}
  \Ngradtrial = \ind_{\{T > 0\}} + N_{\rm ev}(T)
\end{align*}
gradient evaluations before the terminal test (the endpoint test itself is charged separately in the proof of Theorem~\ref{thm:headline}). Since $U=V_\eta$ is continuous and convex and $e^{-U}$ is integrable, each sublevel set with nonempty interior is bounded (otherwise it would have infinite volume). Thus $U$ attains a finite minimum $U_\star \deq \min_{\R^d} U$. Define the nonnegative excess potential
\begin{align*}
  U_\circ(x) \deq U(x) - U_\star \ge 0\,,
\end{align*}
which measures potential energy above the mode and satisfies $\norm{\nabla U(x)}^2 \le 2\beta U_\circ(x)$ everywhere on $\R^d$ by convexity and $\beta$-smoothness of $U$. For $\beta, \gamma > 0$, define the per-event, kinetic, and time weights
\begin{align*}
  c_{\rm e} \deq 20\sqrt{\beta d}\,, \qquad
  c_{\rm v} \deq \frac{11\beta}{\gamma}\,, \qquad
  c_{\rm t} \deq \gamma c_{\rm e} + 71\beta d\,.
\end{align*}

\begin{proposition}[Event count up to time $T$]\label{prop:count-main}
Let $U$ be convex and $\beta$-smooth with a finite minimum. Start from $X_0$ with $\E U_\circ(X_0) < \infty$ and an independent $V_0 \sim \gamma_d$. With the upper rate~\eqref{eq:upper-main} and refresh rate $\gamma > 0$, the simulation terminates after finitely many events almost surely for every $T \ge 0$, and
\begin{align}\label{eq:trial-main}
  c_{\rm e}\,\E N_{\rm ev}(T)
  \le \gamma\,\E U_\circ(X_0) + c_{\rm t} T + c_{\rm v} d\,.
\end{align}
Under the hypotheses of Theorem~\ref{thm:headline} and the choice of $\gamma$ in~\eqref{eq:bps-params},
\begin{align}\label{eq:trial-scale}
  \E\Ngradtrial \le \ind_{\{T > 0\}} + 11\sqrt{\beta d}\,\max\{T, T_*\}\,,
  \qquad T_* = \sqrt{d/a}\,\ell_\varepsilon\,.
\end{align}
\end{proposition}

\begin{proof}
At an anchor $(x, v)$ with $\tau \deq T - t \ge 0$ units of process time remaining and $n$ events accumulated so far, define the five-term Lyapunov score
\begin{align}\label{eq:trial-score}
  \mathsf L(x, v, \tau, n)
  \deq \underbrace{\,c_{\rm e} n\,}_{\substack{\text{I}\\\text{events}}}
     \;+\; \underbrace{\gamma U_\circ(x)}_{\substack{\text{II}\\\text{potential}}}
     \;+\; \underbrace{\,c_{\rm t} \tau\,}_{\substack{\text{III}\\\text{time}}}
     \;+\; \underbrace{\inner{v}{\nabla U(x)}}_{\substack{\text{IV}\\\text{slope}}}
     \;+\; \underbrace{c_{\rm v}\norm{v}^2}_{\substack{\text{V}\\\text{kinetic}}}\,.
\end{align}
By $\norm{\nabla U(x)}^2 \le 2\beta U_\circ(x)$ and Young's inequality on term~IV, $|\inner{v}{\nabla U(x)}| \le \gamma U_\circ(x) + (\beta/\gamma)\norm{v}^2$. Since $c_{\rm v} = 11\beta/\gamma \ge \beta/\gamma$, the sum $\text{II} + \text{III} + \text{IV} + \text{V}$ is nonnegative everywhere, giving $\mathsf L(x, v, \tau, n) \ge c_{\rm e} n$.

It suffices to show that the expected score at the next event or the horizon, whichever comes first, is at most the current score. A bounce reverses the slope $y=\inner{v}{\nabla U(x)}$ at rate $\lambda=[y]_+$, contributing $-2\lambda^2$ to the drift. A refresh cancels the drift $\gamma y$ of the potential term. A rejected proposal leaves both $x$ and $v$ unchanged, but resets the age of the flight to zero. Appendix~\ref{app:event-count} uses this reset to pay for rejections and bounds the slope along the flight by its affine upper bound. Integrating over the first event time gives the required conditional expectation bound~\eqref{eq:one-step}.

Freeze the state once the remaining time reaches $\tau = 0$, and write $\mathsf L_j$ for the score after $j$ steps of the stopped chain. Iterating the one-step supermartingale inequality and applying Fatou's lemma to $\mathsf L_j \ge 0$ gives
\begin{align*}
  \E\liminf_{j \to \infty} \mathsf L_j
  \le \E\mathsf L_0
  = \gamma\,\E U_\circ(X_0) + c_{\rm t} T + c_{\rm v} d\,.
\end{align*}
On any sample path that fails to reach $T$ in finitely many events, every step increments $n$ and forces $\mathsf L_j \ge c_{\rm e} j \to \infty$; hence non-terminating paths have probability zero. On every terminating path the frozen terminal score dominates $c_{\rm e} N_{\rm ev}(T)$, which proves~\eqref{eq:trial-main}.

Under the warm start of Theorem~\ref{thm:headline}, convexity and the entropy inequality give $\E U_\circ(X_0) \le 8d\ell_\varepsilon$ (see~\eqref{eq:initial-energy}). Comparing the three right-hand terms of~\eqref{eq:trial-main} algebraically against $T_0 = \max\{T, T_*\}$ (the simulation itself still stops at $T$) and dividing by $c_{\rm e}$ gives~\eqref{eq:trial-scale}; the parameter arithmetic is verified in Appendix~\ref{app:event-count}.
\end{proof}

\section{Proposal Smoothness Lower Bound and Structured Thinning Rates}\label{sec:structure}

In Theorem~\ref{thm:headline}, the global smoothness parameter $\beta$ does not enter the continuous-time mixing horizon $T \lesssim T_* = \sqrt{d/a}\,\ell_\varepsilon$ (Proposition~\ref{prop:position}); it enters only when Proposition~\ref{prop:count-main} converts $T$ units of process time into $\cO(T_*\sqrt{\beta d}) = \cO(d\sqrt{\beta/a}\,\ell_\varepsilon)$ expected gradient evaluations under the uniform affine upper rate~\eqref{eq:upper-main}. In this section we examine the two structural mechanisms governing this simulation cost. Section~\ref{sec:smoother-proposal} proves that when orthant constraints force $\beta$ to grow quadratically with dimension at bounded mass ratio, no smooth dominating surrogate---even nonconvex or nonseparable---can improve upon $\beta/\alpha = \Omega(d^2)$ (Theorem~\ref{thm:orthant-lb}). Section~\ref{sec:clock-cost} then shows that when high curvature is spatially localized, tightening the Poisson-thinning upper rate along straight-line flights decouples rejected bounce proposals from global $\beta$ without altering the BPS trajectory or endpoint test (Proposition~\ref{prop:abps-nogrid}).

\subsection{Smoothness Lower Bound for Orthant Surrogates}\label{sec:smoother-proposal}

Consider again the $d$ independent half-normal coordinates from Section~\ref{sec:contributions}. Their joint law is a Gaussian conditioned on $x_i\ge 0$ for every $i$. We call this region the \emph{nonnegative orthant}, $\scrC=[0,\infty)^d$. Allowing the underlying Gaussian to have precision $\alpha>0$, our proposal replaces the hard constraint by a quadratic penalty:
\[
  U(x)=\frac{\alpha}{2}\norm{x}^2
        +\frac{\beta-\alpha}{2}\sum_{i=1}^d \min(x_i,0)^2\,,
  \qquad \beta=\alpha+1/\eta_g\,.
\]
Inside $\scrC$ the curvature is $\alpha$ in every direction. A negative coordinate has curvature $\beta$. By~\eqref{eq:half-line}, the ratio of negative to positive mass in each coordinate is $\sqrt{\alpha/\beta}$. Hence
\[
  \underbrace{\frac{\int_{\R^d}e^{-U(x)}\dd x}
                    {\int_{\scrC} e^{-\alpha\norm{x}^2/2}\dd x}}_{\substack{\text{expected draws per acceptance}\\\text{at equilibrium}}}
  = \bigl(1+\sqrt{\alpha/\beta}\bigr)^d\,.
\]
This mass ratio is the mean number of trials per output at equilibrium. Keeping it bounded as $d$ grows forces $\beta/\alpha=\Omega(d^2)$. Since $U$ is $\alpha$-strongly convex, we can take $a=\alpha$ in Theorem~\ref{thm:headline}. With this certificate the factor $\sqrt{\beta/a}$ in the upper bound thus grows at least linearly in $d$. The next theorem establishes that smoothing the $d$ coordinate constraints jointly---or choosing any other globally $\beta$-smooth dominating potential, even nonconvex---cannot reduce the $\Omega(d^2)$ order of $\beta/\alpha$ at bounded mass ratio.

\begin{theorem}[Smoothness barrier for general orthant surrogates]\label{thm:orthant-lb}
Let $\alpha, \beta > 0$, $\scrC = [0, \infty)^d$, and let $V_{\mathrm{surr}} : \R^d \to \R$ have $\beta$-Lipschitz gradient on $\R^d$ and satisfy $V_{\mathrm{surr}}(x) \le \frac{\alpha}{2}\,\norm{x}^2$ for all $x \in \scrC$. Write $Z_1 \deq \sqrt{\pi/(2\alpha)}$, $Z \deq Z_1^d$, $M \deq Z^{-1}\int_{\R^d} e^{-V_{\mathrm{surr}}(x)} \dd x < \infty$, and $\kappa \deq \beta/\alpha$. Neither convexity nor coordinate separability of $V_{\mathrm{surr}}$ is assumed.
\begin{enumerate}[label=(\alph*),leftmargin=2em,itemsep=2pt]
  \item If $\partial_i V_{\mathrm{surr}}(x) \ge 0$ whenever $x \in \scrC$ and $x_i = 0$, then
  \begin{align}\label{eq:orthant-lb-a}
    M \ge \bigl(1 + \kappa^{-1/2}\bigr)^d\,, \qquad
    \kappa \ge \bigl(M^{1/d} - 1\bigr)^{-2}\,,
  \end{align}
  with equality for every $\beta \ge \alpha$ at $V_{\mathrm{surr}}(x) = \frac{\alpha}{2}\,\norm{x}^2 + \frac{\beta - \alpha}{2}\,\dist^2(x, \scrC)$.
  \item Without any boundary condition on $\nabla V_{\mathrm{surr}}$, put $b \deq \sqrt{2\log 2}$ and $c \deq \sqrt{2/\pi}\int_0^b (2e^{-s^2/2} - 1) \dd s > 0.582$. Then
  \begin{align}\label{eq:orthant-lb-b}
    M \ge \bigl(1 + c\kappa^{-1/2}\bigr)^d\,, \qquad
    \kappa \ge c^2 \bigl(M^{1/d} - 1\bigr)^{-2}\,.
  \end{align}
  In particular, any fixed upper bound on $M$ forces $\beta/\alpha = \Omega(d^2)$.
\end{enumerate}
\end{theorem}

\begin{proof}
See Appendix~\ref{sec:barrier}.
\end{proof}

Each coordinate face contributes $\sqrt{2\alpha/\pi}$ to $\scrP_h(\pi)$. With $P=d\sqrt{2\alpha/\pi}$ and $\alpha'=\alpha$,~\eqref{eq:scales-main} gives $\eta_g=\pi/(8\alpha d^2)$ and $M\le 2$. Here $\beta=\alpha+1/\eta_g$ is the exact smoothness, so $\beta/\alpha=1+8d^2/\pi$; the general upper bound in Theorem~\ref{thm:headline} gives $3+8d^2/\pi$ instead. At this mass budget the ratio of our smoothness to the lower bound in~\eqref{eq:orthant-lb-a} tends to $8(\log 2)^2/\pi\simeq 1.2235$.

\subsection{Separated Event Counts Under Structured Thinning Upper Rates}\label{sec:clock-cost}

To see where per-trial gradient queries can still be saved at a fixed proposal $U = V_\eta$, decompose the pre-test gradient count $\Ngradtrial = \ind_{\{T > 0\}} + N_{\rm ev}(T)$ of Algorithm~\ref{alg:abps} into its four sources over $[0, T]$: the initial gradient evaluation at $t = 0$, velocity refreshes (mean $\gamma T$), accepted bounces where the particle reflects off a level set of $U$ (mean $\int_0^T \E\lambda_t \dd t$), and \emph{rejected bounce proposals} $N_-(T)$, generated at excess intensity $\bar\lambda(u) - \lambda(u)$ whenever the thinning envelope $\bar\lambda(u)$ overshoots the true bounce rate $\lambda(u) = [\inner{v}{\nabla U(x + uv)}]_+$. Every rejected proposal pays a full gradient evaluation without changing the velocity.

Proposition~\ref{prop:count-main} bounded all events together under the uniform affine envelope $\bar\lambda(u) = [s + \beta q u]_+$ in~\eqref{eq:upper-main}, which assumes worst-case directional curvature $\beta q$ starting immediately at $u = 0$. When large curvature is localized to specific regions---such as outside $\scrC = [0, \infty)^d$ for the orthant penalty, or inside narrow smoothing bands $\{|z| \le \eta\}$ for Huber-smoothed $\ell_1$ norms---charging slope $\beta q$ while the straight-line flight $x + uv$ travels through low-curvature regions generates a large number of rejected proposals. Suppose the directional derivative along the flight is the sum of a piecewise-affine term and the directional derivative of a convex $\rho$-smooth remainder. If the breakpoints and coefficients are computable from $(x,v)$ by scalar arithmetic, we can keep the first term exactly and bound only the second by its initial value plus $\rho q u$. Taking positive parts gives $0\le\bar\lambda(u)-\lambda(u)\le\rho q u$. The next proposition separates the resulting per-trial query cost into refreshes, true bounces (controlled near stationarity by the average weak Laplacian $H = \E_{\pi_\eta}\Delta U$ rather than worst-case $\beta d$), and rejected proposals (controlled by $\rho$ rather than $\beta$).

\begin{proposition}[Separated event count for general upper rates]\label{prop:abps-nogrid}
Let $U = V_\eta$ be convex and globally $\beta$-smooth with $\pi_\eta \propto e^{-U}$, and start BPS from $\rho_0 \otimes \gamma_d$ with $\chi^2(\rho_0 \mmid \pi_\eta) \le M_\eta < \infty$ and any constant refresh rate $\gamma \ge 0$ (set $\tau_r=\infty$ if $\gamma=0$). In Algorithm~\ref{alg:abps}, replace~\eqref{eq:upper-main} by any upper rate $\bar\lambda$ that can be simulated from the anchor without additional gradient calls and satisfies
\begin{align*}
  0 \le \bar\lambda(u) - \lambda(u) \le \rho q u \qquad \text{for all } u \ge 0
\end{align*}
for some $\rho \ge 0$; thin at ratio $\lambda(u)/\bar\lambda(u)$ and re-anchor after every proposal or refresh. Then the simulated trajectory has the exact BPS law. With $\mathbf Z \sim \gamma_d$ and $N_-(T)$ counting rejected proposals before time $T$,
\begin{align}
  \E N_-(T) &\le T\sqrt{2\rho/\pi}\,\E\norm{\mathbf Z}\,, \label{eq:abps-nulls}\\
  \E\Ngradtrial &\le \ind_{\{T > 0\}} + \gamma T + \int_0^T \E\lambda_t \dd t + T\sqrt{2\rho/\pi}\,\E\norm{\mathbf Z}\,. \label{eq:abps-nogrid}
\end{align}
Moreover, writing $H \deq \E_{\pi_\eta}\Delta U$ for the average weak Laplacian, the expected true bounce count satisfies
\begin{align}\label{eq:abps-trace}
  \int_0^T \E\lambda_t \dd t \le T\sqrt{(1 + M_\eta)H/2}\,.
\end{align}
\end{proposition}

\begin{proof}
See Appendix~\ref{app:abps-nogrid}.
\end{proof}

To illustrate Proposition~\ref{prop:abps-nogrid} on the orthant quadratic penalty of Section~\ref{sec:smoother-proposal}, suppose a flight starts at $(x, v)$: if $x_i > 0$ and $v_i < 0$, coordinate $i$ incurs zero exterior penalty until the explicit crossing time $-x_i/v_i$. Along $x + uv$, the true bounce rate
\[
  \lambda(u)=\Bigl[\alpha\inner{v}{x+uv}
    +(\beta-\alpha)\sum_{i=1}^d v_i\min(x_i+uv_i,0)\Bigr]_+
\]
is piecewise affine and its integral can be inverted exactly by sorting the positive crossing times using scalar arithmetic alone. Choosing $\bar\lambda = \lambda$ achieves $\rho = 0$ in~\eqref{eq:abps-nulls}, eliminating rejected bounce proposals altogether ($\E N_-(T) = 0$) while preserving both the continuous-time BPS law and the endpoint test. Meanwhile, writing $\kappa = \beta/\alpha$, each coordinate under $\pi_\eta$ is negative with probability $1/(1+\sqrt{\kappa})$, so the average weak Laplacian in~\eqref{eq:abps-trace} is
\[
  H=d\left(\alpha+\frac{\beta-\alpha}{1+\sqrt{\kappa}}\right)
    =d\sqrt{\alpha\beta}\,.
\]
For $M_\eta=\cO(1)$, the bound on true bounces in~\eqref{eq:abps-trace} thus uses the mean Hessian trace $H=d\sqrt{\alpha\beta}$. Global smoothness alone would give only $H\le d\beta$.

The same mechanism applies to unconstrained kinked penalties. Smoothing $|z|$ at scale $\eta$ produces curvature $1/\eta$ inside $|z|<\eta$ and zero outside $|z|>\eta$. In Experiment~E (Section~\ref{sec:logreg-exp}), sorting the scalar times at which coordinates and adjacent differences enter and leave their Huber bands absorbs all $\Theta(d)$ penalty curvature into $\bar\lambda(u)$, leaving only the smooth logistic loss ($\rho = \beta_{\rm log} = 0.49$) in~\eqref{eq:abps-nulls}.
\newcommand{\exgroup}[1]{\textcolor{chewiblue}{\textbf{#1}}}
\newcommand{\exhead}[2]{\shortstack{#1\\[1pt]#2}}
\newcommand{\exnote}[1]{\par\smallskip\begin{minipage}{\linewidth}\raggedright\small #1\end{minipage}}
\newcommand{\extable}{\small\setlength{\tabcolsep}{3pt}\renewcommand{\arraystretch}{1.10}}

\section{Numerical Experiments}\label{sec:experiments}

\begin{figure*}[t]
\centering
\includegraphics[width=\textwidth]{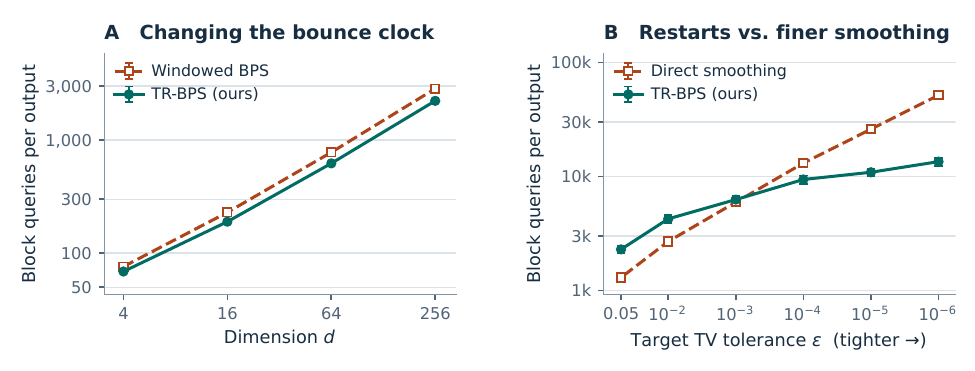}
\caption{\textbf{Cost per independent output, including restarts.} Lower is cheaper. \textbf{A:} Increase dimension at fixed $\TV$ tolerance $0.05$. One Gaussian gradient costs one block query. \textbf{B:} Tighten the tolerance from left to right at $d=64$. TR-BPS fixes $\eta=1$; direct smoothing retunes $\eta$. Points average $256$ outputs; bars are pointwise $95\%$ intervals, often smaller than the markers. Both axes are logarithmic.}
\label{fig:all}
\end{figure*}

Experiments~A and~B examine the two factors in~\eqref{eq:cost-intro}. Figure~\ref{fig:all} shows the total block-query cost per independent output, and Table~\ref{tab:costs} breaks it down by source at the rightmost point of each panel. Experiment~A compares the anchored bounce clock against fixed-window thinning at a common continuous-time horizon. Experiment~B compares paying a constant-factor restart overhead at fixed smoothing scale against shrinking the smoothing scale to meet tightening $\TV$ tolerances. Tolerances in both experiments are certified using the continuous-time bounds.

Experiments~C and~D isolate the effects of the endpoint test and quadratic peeling, respectively. Experiment~E benchmarks TR-BPS against primal--dual and Moreau-envelope Langevin samplers on a non-strongly convex double-$\ell_1$ logistic regression posterior, and compares the uniform and threshold-crossing bounce clocks of Section~\ref{sec:clock-cost}. Appendices~\ref{app:exp-A}--\ref{app:logreg} give the protocols and parameter checks.\footnote{\raggedright Code for Experiments~A--D and E2, plus summaries and plotting scripts for E1 and E3:  \mbox{\url{https://github.com/AmunSun/bps-experiments}}.}

\begin{table*}[t]
\centering
\caption{\textbf{Breakdown of block queries per output in Figure~\ref{fig:all}.} Compare the last column within each experiment (lower is cheaper). Add the four source columns, or multiply the two cost factors, to recover the total up to rounding. Each row averages $256$ outputs.}
\label{tab:costs}
\extable
\begin{tabular*}{\linewidth}{@{\extracolsep{\fill}}lccccccc@{}}
\toprule
& \multicolumn{4}{c}{\exgroup{Block queries per output, by source}} & \multicolumn{2}{c}{\exgroup{Cost factors}} & \exgroup{Total}\\
\cmidrule(lr){2-5}\cmidrule(lr){6-7}\cmidrule(l){8-8}
Method & \exhead{True}{bounces} & \exhead{Rejected}{proposals} & \exhead{Other}{gradients} & \exhead{Endpoint}{tests} & \exhead{Queries}{per trial} & \exhead{Trials per}{output} & \exhead{Queries}{per output}\\
\midrule
\multicolumn{8}{@{}l}{\textit{A. Gaussian, $d=256$, $\varepsilon=0.05$; every trial succeeds}}\\[2pt]
TR-BPS (ours) & 695.0 & 0.0 & 1,527.4 & 0.0 & 2,222.4 & 1.000 & \textbf{2,222.4}\\
Windowed BPS & 691.4 & 924.9 & 1,231.0 & 0.0 & 2,847.3 & 1.000 & 2,847.3\\
\midrule
\multicolumn{8}{@{}l}{\textit{B. Nonsmooth target, $d=64$, $\varepsilon=10^{-6}$; restarts charged to the output}}\\[2pt]
TR-BPS (ours) & 3,050.6 & 2,037.6 & 8,371.0 & 4.7 & 8,574.0 & 1.570 & \textbf{13,463.9}\\
Direct smoothing & 1,991.1 & 42,565.6 & 6,945.4 & 0.0 & 51,502.1 & 1.000 & 51,502.1\\
\bottomrule
\end{tabular*}
\exnote{A bounce or rejected bounce proposal costs one query in A and two in B. Other gradients cover initialization, refreshes or window boundaries. Only TR-BPS in B pays for endpoint tests (three queries per trial). Queries per trial pool all trials, including failures.}
\end{table*}

\subsection{Gaussian Event Simulation (A)}\label{sec:gaussian}

To isolate simulation overhead, we hold the continuous-time BPS law fixed. Take $\pi = \mathcal N(0, I_d)$ with initial law $\rho_0$ equal to $\pi$ conditioned on $\norm{X_0}^2$ lying below the median of $\chi_d^2$ (a radial warm start with $\chi^2(\rho_0 \mmid \pi) = 1$), and set the target tolerance to $\TV$ error $\varepsilon = 0.05$. Here $V_\eta=V$, so TR-BPS (Algorithm~\ref{alg:abps}) accepts every endpoint ($p\equiv1$). We compare its anchored clock with the fixed windows of \citet{lu2026windowed} (Windowed BPS), using the same refresh rate and horizon. The window width $c/\sqrt{d}$ is tuned on $32$ independent pilot outputs per dimension (Appendix~\ref{app:exp-A}).

On this target $m=\beta=1$, so the envelope~\eqref{eq:upper-main} equals the exact bounce rate. In panel~A of Figure~\ref{fig:all}, TR-BPS uses fewer gradients at every dimension, from $68.7$ versus $75.9$ at $d=4$ to $2{,}222$ versus $2{,}847$ at $d=256$. The first two rows of Table~\ref{tab:costs} explain the $21.9\%$ saving at $d=256$. Both clocks generate about $690$ true bounces per output. Recomputing the gradient at refreshes costs TR-BPS about $296$ more calls than updating at window boundaries, but it avoids all $925$ rejected proposals of Windowed BPS. For a non-Gaussian target the envelope need not be exact.

\subsection{Terminal Rejection at Increasing Accuracy (B)}\label{sec:terminal-exp}

In Experiment~A every trajectory produced an output. To see when it pays to discard some trajectories in exchange for a smoother proposal, we vary $\varepsilon$ from $0.05$ to $10^{-6}$ on the nonsmooth potential
\begin{align*}
  F(x) = \frac{1}{2}\,\norm{x}^2 + d^{-1/2}\norm{x}_1\,, \qquad d = 64\,.
\end{align*}
Both samplers start from $\mathcal N(0, I_d)$ and access the nonsmooth residual $h(x) = d^{-1/2}\norm{x}_1$ through its coordinatewise soft-thresholding proximal map. The general perimeter rule~\eqref{eq:scales-main} with $P = 1$ would select $\eta_g = 1/4$, but the exact one-dimensional product integral of Appendix~\ref{app:terminal-exp} shows that the partition-function ratio at $\eta = 1$ is only $C_0 \simeq 1.6190$. We therefore hold $\eta = 1$ fixed across all tolerances. Direct smoothing, by contrast, must fit the $\Theta(\eta^2)$ smoothing bias near the coordinatewise kinks at zero into the error budget $\varepsilon$. For each $\varepsilon$ we certify this bias at finite $\eta$ using the product bound of Appendix~\ref{app:terminal-exp}, then tune $\eta$ by a grid search and local refinement of the estimated query cost over feasible scales.

Panel~B of Figure~\ref{fig:all} shows when the restarts pay for themselves. At $\varepsilon=0.05$, TR-BPS uses $415$ trials for $256$ outputs and costs $2{,}290$ queries per output, against $1{,}297$ for direct smoothing. The ordering reverses between $10^{-3}$ and $10^{-4}$ (Table~\ref{tab:abdetails}). By $\varepsilon=10^{-6}$, the tuned direct sampler uses $\eta=0.00646$ and spends $42{,}566$ queries on rejected bounce proposals alone.

For TR-BPS at this last tolerance, the $8{,}574$ queries per trial in Table~\ref{tab:costs} become $8{,}574\times(402/256)\simeq13{,}464$ per output. Direct smoothing uses $51{,}502$, or $3.83$ times as many. The measured trials per output, $1.621$ and $1.570$ at the two ends of the grid, estimate $1/\nu_T(p)$ at their respective horizons. Both are close to the equilibrium benchmark $C_0\simeq1.619$. The change in relative cost comes mainly from the extra proposals at small $\eta$.

\begin{figure}[t]
\centering
\includegraphics[width=\linewidth]{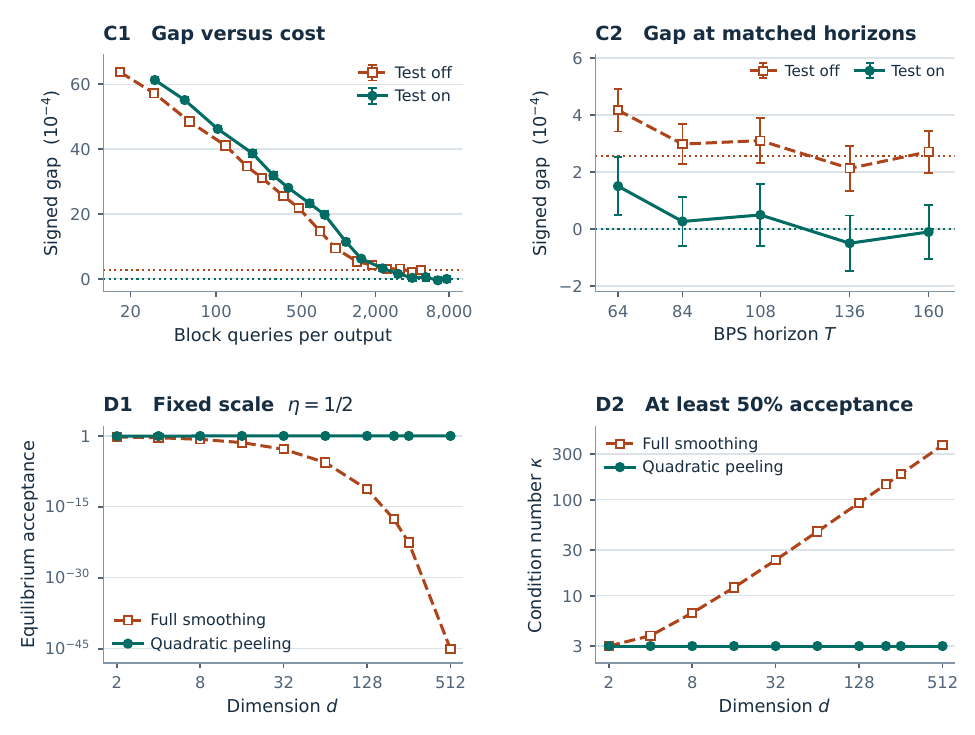}
\caption{\textbf{Effects of terminal rejection and quadratic peeling.}
\textbf{C1--C2:} Target minus observed probability of $[-b,b]$ for a random coordinate, in units of $10^{-4}$. Positive means underestimation; closer to zero is better. C1 compares costs; C2 expands the late horizons at matched $T$. Dotted lines mark equilibrium gaps; bars give pointwise $95\%$ intervals.
\textbf{D1--D2:} Equilibrium calculations for a truncated Gaussian. At fixed scale, higher acceptance is better (D1). At acceptance at least $1/2$, a smaller condition number is better (D2).}
\label{fig:ablations}
\end{figure}

\subsection{Ablations: Terminal Rejection (C) and Quadratic Peeling (D)}\label{sec:ablations}

\paragraph{Effect of the terminal test at a fixed proposal (C).}
In Experiment~B, removing the terminal test also changed the admissible smoothing scale and horizon. To isolate the effect of the test on a fixed proposal law, we freeze $\eta = 1$ and the refresh rate from Experiment~B, and evaluate \emph{both} the raw endpoints and the rejection-filtered endpoints on the same simulated trajectories, over a grid of horizons $T$. As an observable sensitive to smoothing bias near the kink at zero, we record the fraction $H_b(X_T)=d^{-1}\sum_i\ind_{\{|x_i|\le b\}}$ of coordinates lying in $[-b,b]$; its expectation is the probability that a randomly chosen coordinate lies there, and $\pm b$ ($b \simeq 0.10116$) are the crossing points of the target and proposal marginal densities.

Panel~C1 of Figure~\ref{fig:ablations} compares the gaps at a given cost. To isolate the effect of the test, panel~C2 compares the very same trajectories at matched horizons.

At $T=160$, the raw endpoints underrepresent $[-b,b]$ by $2.71\times10^{-4}$, close to the equilibrium smoothing bias $2.57\times10^{-4}$. With the test the gap is $-0.11\times10^{-4}$, with a confidence interval containing zero. The paired reduction is $2.82\times10^{-4}$ ($95\%$ interval $[2.20,3.43]\times10^{-4}$), while mean queries per output rise from $4{,}718$ to $7{,}650$.

At $T=16$, both gaps still exceed $19\times10^{-4}$ (Table~\ref{tab:ablate-terminal}). The test corrects the equilibrium smoothing bias, but it cannot substitute for running the process long enough. This observable checks only one marginal; Appendix~\ref{app:ablate-terminal} also examines a joint event.

\paragraph{Role of quadratic peeling (D).}
The terminal test is useful only if acceptance remains large enough. To see why Lemma~\ref{lem:headline} first removes $Q(x)=\frac12\norm{x}^2$, consider the isotropic Gaussian truncated to $\Ball(0,\sqrt{2d})$ ($\alpha=1$). We compare smoothing the full potential with smoothing only the ball constraint, using radial quadrature at equilibrium (Appendix~\ref{app:ablate-peeling}).

At $\eta=1/2$, both proposals have condition number $\kappa=3$. Yet at $d=64$, full smoothing flattens the interior and reduces acceptance to $2.32\times10^{-6}$, whereas quadratic peeling gives $0.9999965$ (Figure~\ref{fig:ablations}, panel~D1). Panel~D2 reverses the comparison by selecting the largest $\eta \le 1/2$ that keeps acceptance at least $1/2$: at $d=200$, full smoothing requires $\kappa=144.77$, whereas peeling retains $\eta=1/2$ and $\kappa=3$ across all dimensions.

\begin{figure*}[!t]
\centering
\includegraphics[width=\textwidth]{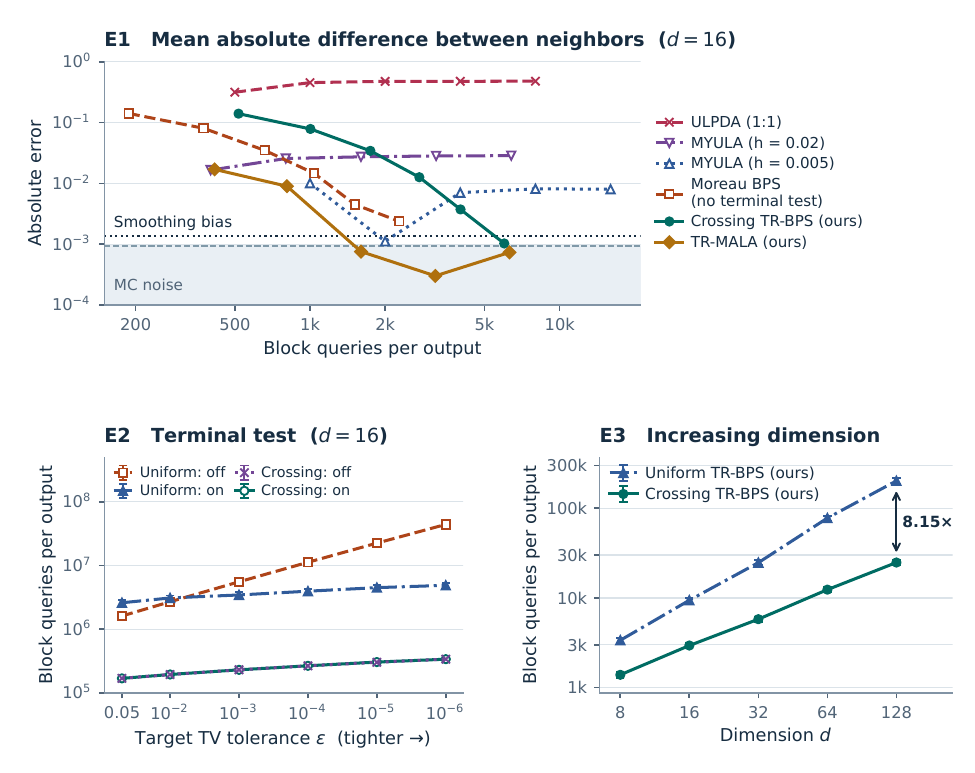}
\caption{\textbf{Three comparisons on double-$\ell_1$ logistic regression.} \textbf{E1:} Lower error is better at a given cost. The dotted line is the equilibrium smoothing bias ($1.38\times10^{-3}$); shading marks the Monte Carlo noise scale ($1.96$ standard errors at the last Crossing TR-BPS point).
\textbf{E2:} Compare the terminal test on (TR-BPS) and off (Moreau BPS) within each clock. The two crossing curves nearly coincide.
\textbf{E3:} Cost at $T=6\sqrt d$ for both clocks. The arrow gives the ratio of Uniform to Crossing queries. Bars in E2--E3 show $\pm1.96$ standard errors for simulations.}
\label{fig:logreg}
\end{figure*}

\subsection{Non-Strongly Convex Double-\texorpdfstring{$\ell_1$}{L1} Logistic Regression (E)}\label{sec:logreg-exp}

We now compare TR-BPS with other samplers using the same block oracles on a fused-LASSO (double-$\ell_1$) logistic regression posterior on $\R^d$,
\begin{align}\label{eq:double-l1-logreg}
  F(x) = \sum_{i=1}^{d-1} \log\bigl(1 + e^{-y_i(0.8 x_i + 0.6 x_{i+1})}\bigr) + \norm{x}_1 + \norm{Dx}_1\,,
\end{align}
where $(Dx)_i \deq x_{i+1} - x_i$ and $y_i=-1$ for $1\le i<d/2$ and $y_i=+1$ for $d/2\le i\le d-1$. The target is neither strongly convex ($\alpha = 0$) nor $C^2$. We absorb the smooth logistic block ($\beta_{\rm log} \le 0.49$) without smoothing it, as in Remark~\ref{rem:extensions}(1), and balance the two uniform Lipschitz Moreau bounds for $f(Dx) = \norm{Dx}_1$ and $g_{\rm ns}(x) = \norm{x}_1$ with no manual tuning (Appendix~\ref{app:logreg}). This guarantees $0 \le V - V_\eta \le 1$ and $C_0 \le e \simeq 2.718$ in every dimension. The proposal potential $V_\eta$ is globally Lipschitz, so it cannot be strongly convex. Each of the $2d-1$ Huber terms has a curvature jump at both edges of its smoothing band, so $V_\eta$ is not $C^2$. One-dimensional transfer-matrix quadrature gives reference coordinate means, moments, and partition-function ratios (Appendix~\ref{app:logreg}).

We use two implementations of TR-BPS. \emph{Uniform TR-BPS} uses the global bound~\eqref{eq:upper-main}, as in A and B. \emph{Crossing TR-BPS} tracks Huber threshold crossings (Section~\ref{sec:clock-cost}). Both use the same endpoint test.

Our control, \emph{Moreau BPS (no terminal test)}, runs BPS on the same family of smoothed potentials but returns $X_T$ directly. Even at equilibrium its output law is $\pi_\eta$. In contrast, testing a draw from $\pi_\eta$ reweights its density by $\exp(V_\eta-V)$ and recovers $\pi$. At finite $T$ both methods still incur mixing error. We also use the same terminal test with MALA in place of BPS (\emph{TR-MALA}).

\begin{table}[!htbp]
\centering
\caption{\textbf{Cost and error for four posterior summaries (E1, $d=16$).} Rows are ordered by mean cost. Compare errors at similar costs, especially the five rows near $6{,}000$ queries. Smaller errors indicate closer agreement with quadrature. Each row uses $100{,}000$ independent outputs.}
\label{tab:logreg-acc}
\extable
\begin{tabular*}{\linewidth}{@{\extracolsep{\fill}}lccccc@{}}
\toprule
& \exgroup{Cost} & \exgroup{RMSE} & \multicolumn{3}{c}{\exgroup{Absolute error in expectation}}\\
\cmidrule(lr){2-2}\cmidrule(lr){3-3}\cmidrule(l){4-6}
\exhead{Sampler}{and setting} & \exhead{Block queries}{per output} & \exhead{Coordinate}{means} & \exhead{Mean magnitude}{$\norm{x}_1/d$} & \exhead{Adjacent difference}{$\norm{Dx}_1/(d-1)$} & \exhead{Second moment}{$\norm{x}^2/d$}\\
\midrule
\shortstack[l]{Moreau BPS\\(no terminal test)} & 2,279 & 0.0023 & 0.0020 & 0.0024 & 0.0037\\
\midrule
P-MALA                 & 5,957 & 0.0017 & 0.0005 & 0.0002 & 0.0011\\
ULPDA ($10{:}1$)       & 6,000 & 0.0399 & 0.0779 & 0.1559 & 0.1467\\
Crossing TR-BPS (ours) & 6,001 & 0.0022 & 0.0008 & 0.0010 & 0.0017\\
TR-MALA (ours) & 6,298 & 0.0014 & 0.0002 & 0.0007 & 0.0004\\
MYULA ($h=0.02$)       & 6,400 & 0.0106 & 0.0202 & 0.0286 & 0.0306\\
\midrule
ULPDA ($1{:}1$)        & 8,000 & 0.1191 & 0.2451 & 0.4801 & 0.5791\\
MYULA ($h=0.005$)      & 8,000 & 0.0029 & 0.0054 & 0.0082 & 0.0073\\
Uniform TR-BPS (ours) & 12,464 & 0.0035 & 0.0041 & 0.0048 & 0.0094\\
\bottomrule
\end{tabular*}
\exnote{RMSE is the root mean square of the errors in the $d$ coordinate means. The next three columns give the absolute difference between the sample and reference averages of the displayed functions. Here $(Dx)_i=x_{i+1}-x_i$. ULPDA reports the dual-to-primal step ratio and MYULA the step size $h$.}
\end{table}

\Needspace{5\baselineskip}
\paragraph{Estimating posterior averages (E1).}
Panel~E1 of Figure~\ref{fig:logreg} tracks the mean absolute difference between neighbors, $\E_\pi[\norm{Dx}_1/(d-1)]$, using $100{,}000$ independent outputs per point. With more queries, the error of ULPDA \citep{burger2024analysis} at a $1{:}1$ step ratio levels off near $0.48$. At the largest query budget tested for each step size, MYULA \citep{durmus2018efficient} attains errors of $0.0286$ at $6{,}400$ queries ($h=0.02$) and $0.0080$ at $16{,}000$ queries ($h=0.005$). In E1, Moreau BPS and Crossing TR-BPS use the same smoothing scales, crossing clock and horizons. Without the terminal test, the equilibrium bias in this statistic is $0.00138$. Crossing TR-BPS reaches $0.00103$, just above the Monte Carlo noise scale of $0.00093$.

Table~\ref{tab:logreg-acc} compares four summaries. Near $6{,}000$ queries per output, the error in the adjacent difference is $0.1559$ for ULPDA ($10{:}1$), $0.0286$ for MYULA ($h=0.02$), and $0.0010$ for Crossing TR-BPS. TR-MALA gives $0.0007$, and P-MALA \citep{pereyra2016proximal} gives $0.0002$. Differences this small are hard to resolve at the reported Monte Carlo precision. The two TR-BPS rows use different horizons ($T=32$ for Uniform and $48$ for Crossing); E3 compares the clocks at matched horizons.

\paragraph{Cost at a common TV tolerance (E2).}
E1 measures errors in individual averages. In E2 we tune both samplers for a common upper bound $\varepsilon$ on the $\TV$ error of the full $16$-dimensional law. For each clock, we choose the smoothing scale and refresh rate separately with and without the test, before drawing $128$ independent outputs per setting. Appendix~\ref{app:logreg} verifies the bounds for the ideal dynamics. The plotted costs include every restart.

With the uniform clock, Moreau BPS costs less at $\varepsilon=0.05$ and $0.01$. The ordering reverses at $10^{-3}$ and persists through $10^{-6}$ (Table~\ref{tab:logreg-hiacc}). At $10^{-6}$, TR-BPS spends $4.89$ million queries per output against $44.18$ million for Moreau BPS. The latter uses a much smaller smoothing scale and incurs $8.77$ million rejected bounce proposals per output. With the crossing clock, both samplers can afford the finest scale in the grid. Their mean costs differ by less than $1\%$ at every tolerance. Thus the advantage of the terminal test here depends on how the bounce clock handles sharp curvature.
\par\Needspace{16\baselineskip}
\paragraph{Changing only the clock (E3).}
In panel~E3 of Figure~\ref{fig:logreg}, both clocks use the same scales, horizon $T=6\sqrt d$, and refresh rate $\gamma=1.5\sqrt d$ at each dimension $d\in\{8,16,32,64,128\}$. The fitted log--log slopes of cost against dimension are $1.49$ for Uniform TR-BPS and $1.04$ for Crossing TR-BPS. The five data points per clock do not establish asymptotic rates.

At $d=128$, tracking the Huber crossings reduces rejected bounce proposals from $35{,}737$ to $134$ per output (Table~\ref{tab:logreg-scaling}). Only the logistic term contributes to the excess rate bound ($\rho=0.49$ in Proposition~\ref{prop:abps-nogrid}). Both clocks still need about $2.7$ trials per output. Thus the savings come from cheaper trajectories: the mean cost falls from $202{,}134$ to $24{,}799$ queries, a factor of $8.15$.

\section{Conclusion}\label{sec:discussion}

TR-BPS samples from composite log-concave targets $\pi \propto \exp(-f\circ K - g)$ using only block evaluations, products with $K$ and $K^\T$, and single-block proximal maps. With one endpoint test per trial, quadratic peeling and weighted-perimeter scaling yield $\cO(1)$ expected trials per output at smoothing scales independent of $\varepsilon$. Under the assumptions of Theorem~\ref{thm:headline}, TR-BPS achieves $\TV$ error at most $\varepsilon$ in $\cO(d\sqrt{\beta/a}\,[1 + \log((1+M_0)/\varepsilon)])$ expected block queries. We proved the sharp lower bound $\beta/\alpha = \Omega(d^2)$ for dominating orthant surrogates with bounded mass ratio and derived separate bounds for true bounces and rejected proposals.

In Experiment~B, direct smoothing used fewer queries at loose tolerances. As the tolerance tightened, reducing the smoothing scale increased the curvature of the proposal potential. The extra cost of simulating the resulting trajectories eventually outweighed the cost of restarting at a fixed scale. In E2 the same transition occurred with the uniform clock, but the two costs nearly coincided with the crossing clock. Experiments~A and~E3 isolate a second source of savings: at a common simulation horizon, tighter bounds on the bounce rate reduced both the number of rejected proposals and the number of gradient evaluations.

\clearpage
\appendix
\appendixmodule{Module I}{Proofs of the Main Results}{appmod:1}

\section{Smoothing, Quadratic Peeling, and First Variation}\label{app:smoothing}

This appendix supplies the two technical ingredients used in the proof of Lemma~\ref{lem:headline} (Section~\ref{sec:mass}): the single-proximal identity for quadratic peeling and the first-variation formula for horizontal epigraph expansion.

\subsection{Quadratic Decomposition of the Second Block}\label{app:peeling}

Applying a Moreau envelope directly to a strongly convex function $g$ flattens its quadratic growth across all of $\R^d$, multiplying its partition function by $(1+\alpha\eta)^{d/2}$ even before any boundary effect comes into play (see Experiment~D and Appendix~\ref{app:ablate-peeling}). By completing the square, we instead leave $Q(x) = \frac{\alpha'}{2}\,\norm{x - x_0}^2$ untouched and smooth only $h = g - Q$, while still accessing $g$ purely through $\prox_{\tau g}$.

\begin{lemma}[One proximal evaluation]\label{lem:peel-prox}
Let $g : \R^d \to \R \cup \{+\infty\}$ be proper, closed, and $\alpha_g$-convex ($\alpha_g \ge 0$), fix $x_0 \in \R^d$ and $0 \le \alpha' \le \alpha_g$, and set $Q(x) \deq \frac{\alpha'}{2}\,\norm{x - x_0}^2$ and $h \deq g - Q$. For $\eta_g > 0$ with $c \deq 1 - \alpha'\eta_g > 0$, put $\tau \deq \eta_g/c$, $y \deq x_0 + (x - x_0)/c$, and $g_{\eta_g}^{\rm peel} \deq Q + h^{\eta_g}$. Then for every $x, z \in \R^d$,
\begin{equation}\label{eq:peel-id}
  h(z) + \frac{\norm{z - x}^2}{2\eta_g}
  = g(z) + \frac{\norm{z - y}^2}{2\tau} - \frac{Q(x)}{c}\,.
\end{equation}
In particular, the common minimizer $z^+ \deq \prox_{\tau g}(y) = \prox_{\eta_g h}(x)$ satisfies
\begin{equation}\label{eq:peel-val-grad}
  g_{\eta_g}^{\rm peel}(x) = Q(x) + h(z^+) + \frac{\norm{x - z^+}^2}{2\eta_g} \le g(x)\,, \qquad
  \nabla g_{\eta_g}^{\rm peel}(x) = \nabla Q(x) + \frac{x - z^+}{\eta_g}\,.
\end{equation}
Moreover, $g_{\eta_g}^{\rm peel}$ is $(\alpha' + 1/\eta_g)$-smooth and $\alpha_{g,\eta}$-strongly convex with
\begin{equation}\label{eq:peel-sc}
  \alpha_{g,\eta} = \alpha' + \frac{\alpha_g - \alpha'}{1 + (\alpha_g - \alpha')\eta_g}\,.
\end{equation}
\end{lemma}

\begin{proof}
Setting $p = z - x_0$ and $q = x - x_0$, direct expansion verifies the square completion
\[
  \norm{p - q}^2 - \alpha'\eta_g\norm{p}^2
  = c\norm{p - q/c}^2 - \frac{1 - c}{c}\norm{q}^2\,.
\]
Dividing by $2\eta_g$ and adding $g(z)$ gives~\eqref{eq:peel-id}, because $g(z) - \alpha'\norm{p}^2/2 = h(z)$ and $(1 - c)\norm{q}^2/(2\eta_g c) = Q(x)/c$. Since $-Q(x)/c$ does not depend on $z$, minimizing either side of~\eqref{eq:peel-id} over $z$ selects $z^+ = \prox_{\eta_g h}(x) = \prox_{\tau g}(y)$, and comparing the minimum of $h^{\eta_g}$ with $z = x$ alongside the Moreau gradient identity $\nabla h^{\eta_g}(x) = (x - z^+)/\eta_g$ yields~\eqref{eq:peel-val-grad}. Finally, $h$ is $(\alpha_g - \alpha')$-convex, so its Moreau envelope $h^{\eta_g}$ is $(1/\eta_g)$-smooth and $(\alpha_g - \alpha')/[1 + (\alpha_g - \alpha')\eta_g]$-convex; adding back $Q$ gives~\eqref{eq:peel-sc}.
\end{proof}

Setting $\alpha' = 0$ recovers ordinary Moreau smoothing $g^{\eta_g}$, whereas setting $\alpha' = \alpha_g$ preserves the full supplied curvature ($\alpha_{g,\eta} = \alpha_g$) and leaves a pure quadratic $g = Q + \mathrm{const}$ completely unchanged.

\subsection{Horizontal First Variation on an Unbounded Epigraph}\label{app:variation}

In the setting of Section~\ref{sec:main} (or with an additional convex smooth component absorbed into $F_0$ per Remark~\ref{rem:extensions}), write $V = F_0 + h$ with $F_0 = f\circ K + Q - F_\star$, and recall for $r \ge 0$
\[
  W_h(x, r) \deq F_0(x) + h_r(x)\,, \qquad
  h_r(x) \deq \inf_{\norm{z - x} \le r} h(z)\,, \qquad
  \phi_h(r) \deq \int_{\R^d} e^{-W_h(x, r)} \dd x\,.
\]
Write $\Per_\pi(\scrC) \deq Z^{-1}\int_{\partial\scrC} e^{-F(z)}\dd\scrH^{d-1}(z)$ so that $\scrP_h(\pi) = \E_\pi\norm{\nabla h} + \Per_\pi(\scrC)$.

\begin{lemma}[First variation]\label{lem:steiner}
In the setting of Section~\ref{sec:main}, $W_h$ is jointly convex on $\R^d \times [0, \infty)$ and nonincreasing in $r$, while $\phi_h$ is finite, nondecreasing, and log-concave on $[0, \infty)$. In particular,
\begin{align}
  \phi_h(r) &\le Z_0\exp\bigl(r\,\scrP_h(\pi)\bigr)\,, \qquad r \ge 0\,, \label{eq:pl-tangent}\\
  (\log\phi_h)'(0+) &= \scrP_h(\pi) = \E_\pi\norm{\nabla h} + \Per_\pi(\scrC) < \infty\,. \label{eq:steiner-id}
\end{align}
\end{lemma}

\begin{proof}
Infimal convolution with the indicator of $\{(u, r) : \norm{u} \le r\}$ preserves joint convexity of $W_h$, and enlarging $r$ can only lower $W_h(x, r)$. To compute $\phi_h'(0+)$ geometrically, lift the problem to the epigraph $E = \{(x, t) \in \R^d \times \R : t \ge h(x)\}$ equipped with the weighted measure $\D\nu(x, t) = w(x, t)\dd x\dd t$, where $w(x, t) = e^{-F_0(x) - t}$. Because $\int_{h_r(x)}^\infty e^{-t}\dd t = e^{-h_r(x)}$ at every $x$ where $h_r(x)$ is finite, writing $\mathcal B_0 = \Ball(0, 1) \times \{0\} \subseteq \R^d \times \R$ gives
\[
  \phi_h(r) = \nu(E + r\mathcal B_0)\,, \qquad \phi_h(0) = Z_0\,.
\]
Viewed slice by slice at fixed height $t$, adding $r\mathcal B_0$ expands $E$ purely sideways (Figure~\ref{fig:proof-expansion}).

\begin{proofdiagram}
\begin{tikzpicture}[proof picture]
\foreach \x/\head in {0/An interior slope,8/A hard boundary}{
  \begin{scope}[shift={(\x,0)}]
    \node[panel] at (0,3.04) {\head};
    \draw[axis line,->] (-3.24,0)--(3.29,0) node[right] {$x$};
    \draw[axis line,->] (0,-.1)--(0,2.56) node[left] {$t$};
  \end{scope}
}
\fill[proofblue!10] (-2.25,2.25)--(0,0)--(2.25,2.25)--cycle;
\foreach \s in {-1,1}{
  \begin{scope}[xscale=\s]
    \fill[proofrust!19] (0,0)--(.76,0)--(3.01,2.25)--(2.25,2.25)--cycle;
    \draw[main line] (0,0)--(2.25,2.25);
    \draw[change] (0,0)--(.76,0)--(3.01,2.25);
    \draw[change,->] (1.4,1.4)--(2.16,1.4) node[midway,above] {$r$};
  \end{scope}
}
\node at (0,1.49) {$E$};
\node[below] at (-.76,0) {$-r$};
\node[below] at (.76,0) {$r$};
\begin{scope}[xshift=8cm]
  \fill[proofblue!10] (0,0) rectangle (3,2.25);
  \fill[proofrust!19] (-.76,0) rectangle (0,2.25);
  \draw[main line] (0,2.25)--(0,0)--(3,0);
  \draw[change] (-.76,2.25)--(-.76,0)--(0,0);
  \draw[change,->] (0,1.4)--(-.76,1.4) node[midway,above] {$r$};
  \node at (1.43,1.49) {$E$};
  \node[below] at (-.76,0) {$-r$};
  \node[below] at (0,0) {$0$};
  \node[align=center] at (-2.06,1.1) {new strip};
  \draw[axis line,->] (-1.35,.92)--(-.44,.66);
\end{scope}
\end{tikzpicture}
\caption{\textbf{Two ways to gain mass.} At each height $t$, expand the original slice of $E$ (blue) horizontally by $r$. For $h(x)=|x|$ the two sloping sides move apart. For $h=\iota_{[0,\infty)}$ only the wall moves. Weighting the added strips by $e^{-F_0(x)-t}$ gives the slope and boundary contributions in~\eqref{eq:steiner-id}.}\label{fig:proof-expansion}
\end{proofdiagram}

Let $n = (n_x, n_t)$ denote the outward unit normal to $\partial E$ (defined $\scrH^d$-almost everywhere on the boundary of the closed convex set $E$). We first verify in six steps that
\begin{equation}\label{eq:horizontal}
  \phi_h'(0+) = \int_{\partial E} w\,\norm{n_x}\dd\scrH^d < \infty\,,
\end{equation}
without assuming any smoothness of $\partial\scrC$. The two technical obstacles are that $E \subseteq \R^{d+1}$ is unbounded and that the structuring disk $\mathcal B_0$ has empty interior in $\R^{d+1}$. We fatten $\mathcal B_0$ slightly into an invertible ellipsoid $\mathcal B_\delta$, reduce to the classical local Steiner formula on compactly supported weights, and send the cutoff to infinity and $\delta \downarrow 0$ via a uniform exponential tail estimate.

\paragraph{Step 1: Thicken the disk.}
Set $A_\delta \deq \diag(I_d, \delta)$ and $\mathcal B_\delta \deq A_\delta \Ball_{d+1}(0, 1)$ for $0 < \delta \le 1$, where $\Ball_{d+1}(0, 1)$ is the unit Euclidean ball in $\R^{d+1}$. Note that $\mathcal B_0 \subseteq \mathcal B_\delta \subseteq \mathcal B_0 + [-\delta, \delta] e_{d+1}$. Because $E$ is upward closed in the $t$-coordinate ($E + s e_{d+1} \subseteq E$ for all $s \ge 0$), shifting $E + r\mathcal B_0$ upward adds nothing while shifting it downward by $\delta r$ covers $E + r\mathcal B_\delta$; that is, $E + r\mathcal B_\delta \subseteq (E + r\mathcal B_0) - \delta r e_{d+1}$. Since $w(x, t - \delta r) = e^{\delta r} w(x, t)$, we obtain the two-sided sandwich
\begin{equation}\label{eq:epi-sandwich}
  \phi_h(r) \le \nu(E + r\mathcal B_\delta) \le e^{\delta r}\phi_h(r)\,.
\end{equation}

\paragraph{Step 2: Control the weight near the epigraph.}
Write $\Psi(x, t) = F_0(x) + t$ so that $w = e^{-\Psi}$. Because $V$ is closed and convex with $\int e^{-V} < \infty$, its sublevel sets above $\min V$ are bounded, so convexity along rays out of a minimizer yields a linear growth bound $V(x) \ge b\norm{x} - A$ with $b > 0$. On $E$ we have $t \ge h(x)$ and hence $\Psi(x, t) \ge V(x)$; combining this with affine supporting lower bounds on the convex functions $h$ and $F_0$ gives $-t \le c_1(1 + \norm{x})$ and $t = \Psi(x, t) - F_0(x) \le \Psi(x, t) + c_1(1 + \norm{x})$, whence $\Psi(x, t) \ge b'(\norm{x} + |t|) - A'$ on $E$ for some $b' > 0$. Moreover, because $f$ is Lipschitz and $Q$ is quadratic (and any absorbed smooth component per Remark~\ref{rem:extensions} has a Lipschitz gradient), $F_0$ has at most quadratic growth and therefore satisfies $|F_0(x + u) - F_0(x)| \le c_2\rho(1 + \norm{x})$ whenever $\norm{u} \le \rho \le 1$. Choosing $\rho \in (0, 1]$ small enough preserves a positive linear lower bound $\Psi(z) \ge b''\norm{z} - A''$ throughout the Euclidean neighborhood $E + \rho\Ball_{d+1}(0, 1)$, ensuring that $w(z)$ decays exponentially as $\norm{z} \to \infty$ there.

\paragraph{Step 3: Change coordinates at fixed thickness.}
Fix $\delta \in (0, 1]$; we claim that
\begin{equation}\label{eq:steiner-disint}
  \lim_{r\downarrow 0}\frac{\nu(E + r\mathcal B_\delta) - \nu(E)}{r}
  = J_\delta \deq \int_{\partial E} w\sqrt{\norm{n_x}^2 + \delta^2 n_t^2}\dd\scrH^d\,.
\end{equation}
Rescaling by $A_\delta^{-1}$ turns the ellipsoidal neighborhood into an ordinary Euclidean $r$-collar: setting $K_\delta = A_\delta^{-1} E$, $B = \Ball_{d+1}(0, 1)$, and $\widetilde w(z) = |\det A_\delta|\,w(A_\delta z)$, we have
\[
  \nu(E + r\mathcal B_\delta) - \nu(E)
  = \int_{(K_\delta + rB)\setminus K_\delta} \widetilde w(z)\dd z\,.
\]
We first verify~\eqref{eq:steiner-disint} when $w$ (and hence $\widetilde w$) is replaced by a continuous weight of compact support.

\paragraph{Step 4: Localize and project onto the boundary.}
Pick $R > 2$ large enough that $\mathrm{supp}(\widetilde w) \subseteq (R - 2)B$ and the bounded convex body $K_R = K_\delta \cap RB$ has nonempty interior. For $0 < r < 1$, any point $z \in (K_\delta + rB)\setminus K_\delta$ inside $\mathrm{supp}(\widetilde w)$ has its nearest point in $K_\delta$ within $(R - 1)B \subseteq RB$, so over $\mathrm{supp}(\widetilde w)$ the collar of $K_\delta$ coincides with the collar $C_r = (K_R + rB)\setminus K_R$. Let $P_R : C_r \to \partial K_R$ be nearest-point projection onto $K_R$ and $\omega_{\widetilde w}$ the modulus of continuity of $\widetilde w$. Because $\norm{z - P_R z} \le r$ on $C_r$ and $\mathrm{vol}(C_r) = \cO(r)$ by the classical Steiner polynomial of $K_R$, freezing $\widetilde w$ at its boundary footpoint costs only $o(r)$:
\[
  \left|\int_{C_r}\bigl\{\widetilde w(z) - \widetilde w(P_R z)\bigr\}\dd z\right|
  \le \omega_{\widetilde w}(r)\,\mathrm{vol}(C_r)
  \le C(K_R)\,r\,\omega_{\widetilde w}(r) = o(r)\,.
\]
Disintegrating the collar volume by footpoint $P_R z \in \partial K_R$ is Federer's local Steiner formula, whose first-order coefficient in $r$ is Hausdorff surface measure $\scrH^d \llcorner \partial K_R$ (\citealp[Section~4.2]{schneider2014convex}; \citealp{federer1959curvature}). Integrating against the continuous boundary function $\widetilde w$ gives
\[
  \frac{1}{r}\int_{C_r} \widetilde w(P_R z)\dd z
  = \int_{\partial K_R} \widetilde w\dd\scrH^d + \cO_{K_R, \widetilde w}(r)
  = \int_{\partial K_\delta} \widetilde w\dd\scrH^d + \cO_{K_R, \widetilde w}(r)\,,
\]
since $\widetilde w$ vanishes identically on the artificial spherical cap $\partial K_R \cap \partial(RB)$. Mapping the surface integral back to $\partial E$ via $z = A_\delta^{-1} y$ introduces the tangential Jacobian $|\det A_\delta|^{-1}\norm{A_\delta^\T n(y)}$, canceling $|\det A_\delta|$ in $\widetilde w$ and leaving $\norm{A_\delta^\T n} = \sqrt{\norm{n_x}^2 + \delta^2 n_t^2}$.

\paragraph{Step 5: Remove the cutoff uniformly in $r$.}
To pass from compactly supported weights back to $w = e^{-\Psi}$, partition $\R^{d+1}$ into unit annuli $A_k = \{z : k \le \norm{z} < k + 1\}$ and set $E_k = E \cap (k + 2)B$. Whenever $0 < r \le \min\{1, \rho\}$ and $\delta \le 1$, we have $\mathcal B_\delta \subseteq B$, so any point of $((E + r\mathcal B_\delta)\setminus E) \cap A_k$ lies within distance $r \le 1$ of $E \cap (k + 2)B = E_k$ and therefore belongs to $(E_k + rB)\setminus E_k$. By monotonicity of intrinsic volumes on convex bodies contained in $(k + 2)B$, both the boundary area of $E$ in $A_k$ and the normalized collar volume obey polynomial growth bounds independent of $r$ and $\delta$:
\begin{align*}
  \scrH^d(\partial E \cap A_k) &\le \scrH^d(\partial E_k) \lesssim_d (k + 3)^d\,,\\
  \frac{\mathrm{vol}((E_k + rB)\setminus E_k)}{r}
  &\le \mathrm{vol}(B)\frac{(k + 2 + r)^{d+1} - (k + 2)^{d+1}}{r} \lesssim_d (k + 3)^d\,.
\end{align*}
Combined with the exponential decay $w(z) \lesssim e^{-ck}$ on $E + \rho B$ from Step~2, the outer tails ($k \ge N$) of both $[\nu(E + r\mathcal B_\delta) - \nu(E)]/r$ and $J_\delta$ are dominated uniformly in $r \in (0, \min\{1, \rho\}]$ and $\delta \in (0, 1]$ by $\sum_{k \ge N} e^{-ck}(k + 3)^d \to 0$ as $N \to \infty$. Applying Step~4 to a smooth radial cutoff equal to $1$ on $NB$ and letting $N \to \infty$ proves~\eqref{eq:steiner-disint} as well as $J_1 < \infty$.

\paragraph{Step 6: Return to horizontal expansion.}
Dividing~\eqref{eq:epi-sandwich} minus $Z_0 = \phi_h(0) = \nu(E)$ by $r > 0$ and sending $r \downarrow 0$ traps the lower and upper right derivatives of $\phi_h$ at zero between $J_\delta$ and $J_\delta - \delta Z_0$:
\[
  J_\delta - \delta Z_0
  \le \liminf_{r\downarrow 0}\frac{\phi_h(r) - Z_0}{r}
  \le \limsup_{r\downarrow 0}\frac{\phi_h(r) - Z_0}{r}
  \le J_\delta\,.
\]
As $\delta \downarrow 0$, the integrand of $J_\delta$ decreases pointwise to $w\norm{n_x}$ and is dominated by the integrable integrand of $J_1 < \infty$; dominated convergence establishes~\eqref{eq:horizontal}.

\medskip
Decomposing $\partial E$ into its interior graph and its vertical boundary walls now turns~\eqref{eq:horizontal} directly into~\eqref{eq:steiner-id}. Over $\intr\scrC$, where $h$ is locally Lipschitz, the area formula gives $\norm{n_x}\dd\scrH^d = \norm{\nabla h(x)}\dd x$ along $t = h(x)$, so $\int_{t = h(x)} e^{-F_0(x) - h(x)}\norm{n_x}\dd\scrH^d = \int_{\intr\scrC} e^{-V(x)}\norm{\nabla h(x)}\dd x$. Over $\partial\scrC$, at heights $t > h(z)$ the outward normal is purely horizontal ($\norm{n_x} = 1$) wherever unique, while the corner set $\{t = h(z) < \infty,\, z \in \partial\scrC\}$ has $\scrH^d$-measure zero by Fubini's theorem in local Lipschitz boundary charts; integrating $e^{-t}$ vertically from $h(z)$ to $\infty$ over $z \in \partial\scrC$ contributes $\int_{\partial\scrC} e^{-V(z)}\dd\scrH^{d-1}(z)$. Dividing the sum by $\phi_h(0) = Z_0$ establishes~\eqref{eq:steiner-id}.

Finally, joint convexity of $W_h$ implies log-concavity of $\phi_h$ by the Pr\'ekopa--Leindler inequality. Because $\phi_h(0) = Z_0 > 0$ and $\phi_h'(0+) < \infty$, $\phi_h$ is finite on a neighborhood of $0$, and log-concave interpolation between $0$ and any larger radius (truncating the domain first if needed and passing to the monotone limit) shows $\phi_h(r) < \infty$ for all $r \ge 0$. Concavity of $\log\phi_h$ bounds the curve by its tangent at $r = 0$, yielding~\eqref{eq:pl-tangent}.
\end{proof}

\section{BPS Dynamics and Hypocoercive Contraction}\label{app:bps-hypo}

We prove Proposition~\ref{prop:position}(a) for $U=V_\eta$. Write $\mu=\pi_\eta\otimes\gamma_d$ and use the subscript $\mu$ for the $L^2(\mu)$ norm and inner product.

\subsection{The Anchored Clock and the Density Generator}\label{app:bps-dyn}

At an anchor $(x,v)$ put $s=\inner{v}{\nabla U(x)}$ and $q=\norm{v}^2$. For the adaptive thinning algorithm of \citet[Algorithm~2]{bouchard2018bouncy}, inverting the integrated rate in~\eqref{eq:upper-main} at $E\sim\Exp(1)$ gives
\begin{equation}\label{eq:abps-clock}
  \tau(s, q, E) =
  \begin{cases}
    +\infty\,, & q = 0\,,\\
    2E / (s + \sqrt{s^2 + 2\beta q E})\,, & q > 0,\ s \ge 0\,,\\
    -s/(\beta q) + \sqrt{2E/(\beta q)}\,, & q > 0,\ s < 0\,.
  \end{cases}
\end{equation}
Write $\Pi$ for averaging over $v\sim\gamma_d$, $\lambda_\pm=(\pm s)_+$ and $B\psi(x,v)=\psi(x,R_{\nabla U(x)}v)$, with $R_0=\id$. On $\mathcal D_c=C_c^\infty(\R^{2d})$ the BPS generator \citep[Proposition~1]{bouchard2018bouncy} is
\begin{equation}\label{eq:abps-gen}
  \mathcal L \psi = v\cdot\nabla_x \psi + \lambda_+(B - \id)\psi + \gamma(\Pi - \id)\psi\,.
\end{equation}

\begin{proposition}[Exact simulation and a core for the density generator]\label{prop:abps-inv}
Suppose $U$ is convex with $\beta$-Lipschitz gradient and $\int e^{-U}<\infty$.
\begin{enumerate}[label=(\alph*),leftmargin=2em]
  \item The inner loop of Algorithm~\ref{alg:abps} simulates BPS exactly without explosion. At stationarity, $\E_\mu\lambda_+=\E_{\pi_\eta}\norm{\nabla U}/\sqrt{2\pi}\le\sqrt{\beta d/(2\pi)}$.
  \item The BPS semigroup $P_t$ and its adjoint $P_t^*$ are strongly continuous contractions on $L^2(\mu)$. The density generator $G=\mathcal L^*$ has core $\mathcal D_c$ (and $\mathcal D_c\cap L^2_0(\mu)$ on the mean-zero subspace). On this core $\mathcal L=\mathcal S+\mathcal T$ and $G=\mathcal S-\mathcal T$, where
  \begin{equation}\label{eq:abps-st}
    \mathcal S = \gamma(\Pi - \id) + \tfrac{1}{2}|s|(B - \id)\,, \qquad
    \mathcal T = v\cdot\nabla_x + \tfrac{1}{2}s(B - \id)
  \end{equation}
  are respectively symmetric and skew-symmetric in $L^2(\mu)$, with Dirichlet dissipation
  \begin{equation}\label{eq:abps-dirichlet}
    -\inner{\mathcal S \psi}{\psi}_\mu
    = \gamma\norm{(\id - \Pi)\psi}_\mu^2 + \tfrac{1}{4}\int |s|(B\psi - \psi)^2\dd\mu\,,
    \qquad \psi \in \mathcal D_c\,.
  \end{equation}
\end{enumerate}
\end{proposition}

\begin{proof}
\textbf{(a)} Speed is constant between Poisson refreshes, so speed and position are almost surely bounded on $[0,T]$ \citep[Lemma~6]{lu2026windowed}. The bound $\bar\lambda(u)\le\norm v\norm{\nabla U(x)}+\beta T\norm v^2$ rules out explosion, and~\eqref{eq:upper-main} gives exactness by thinning. The stationary identity follows by Gaussian averaging. For the bound, apply Cauchy--Schwarz and integrate by parts:
$\E_{\pi_\eta}\norm{\nabla U}^2=\E_{\pi_\eta}\Delta U\le\beta d$.
The weak Hessian is bounded by $\beta I_d$ almost everywhere, and exponential tails and linear growth of $\nabla U$ justify removing the cutoffs.

\medskip\noindent\textbf{(b)}
Invariance \citep[Proposition~1]{bouchard2018bouncy} and Jensen's inequality give contraction. Right continuity of paths gives strong continuity on bounded continuous functions, hence by density on $L^2(\mu)$ and by Hilbert space duality for $P_t^*$. Dynkin's formula gives~\eqref{eq:abps-gen} on $\mathcal D_c$.

Put $F=v\cdot\nabla_x$. On $\mathcal D_c$, integration by parts gives the formal adjoint $-F+s$ of $F$, and reflection interchanges $\lambda_+$ and $\lambda_-$ \citep[Lemma~2.3]{lu2022explicit}. Thus the formal adjoint of $\mathcal L$ is
\[
  K=-F+\lambda_-(B-\id)+\gamma(\Pi-\id)=\mathcal S-\mathcal T .
\]
This gives~\eqref{eq:abps-st} and~\eqref{eq:abps-dirichlet}. In particular $K$ is dissipative and closable, since its adjoint contains $\mathcal L|_{\mathcal D_c}$.

For $\psi\in\scrD(G)$, testing against $\mathcal D_c$ (and using local $C^1$ approximation to remove the weight) gives $G\psi=K\psi$ in distributions and hence $F\psi\in L^2_{\rm loc}$, since the bounce rate is locally bounded and $\Pi$ is bounded on $L^2(\mu)$. We approximate $(\psi,G\psi)$ by the graph of $K$ on $\mathcal D_c$. Take a smooth radial cutoff $\chi_R(x,v)=\chi((x,v)/R)$ equal to one on the ball of radius $R$ and zero outside the ball of radius $2R$. Then $B$ commutes with $\chi_R$, $F\chi_R$ is uniformly bounded and tends pointwise to zero, and $[\Pi,\chi_R]\psi\to0$ in $L^2(\mu)$. Thus $K(\chi_R\psi)\to G\psi$ in $L^2(\mu)$.

On a fixed ball the weighted and unweighted $L^2$ norms are equivalent. Mollify $\chi_R\psi$ first in $x$, which commutes with $F$, then in $v$. For the $x$-smoothed function $f$ and a mollifier $\rho_k$ supported in the ball of radius $k$,
$\norm{[F,\rho_k*_v]f}_{L^2}\le k\norm{\nabla_x f}_{L^2}$.
Let the velocity scale tend to zero first. The bounce term converges by local boundedness and reflection invariance, and the refresh term by boundedness of $\Pi$. A diagonal sequence gives $G\subseteq\overline K$. Since $G$ generates a contraction semigroup, it is maximally dissipative, so $G=\overline K$. For centered $\psi$, subtract $\mu(\psi_n)\varphi_0$ from each approximant $\psi_n$, with fixed $\varphi_0\in\mathcal D_c$ of mean one.
\end{proof}

\subsection{Position Contraction by Velocity Parity}\label{app:abps-parity}

Write $\psi_t=\D\Law(X_t,V_t)/\D\mu-1=P_t^*\psi_0$, so $e_t=\norm{\Pi\psi_t}_\mu$. We use the modified energy method of \citet{dolbeault2015hypocoercivity} and \citet{andrieu2021hypocoercivity}. Theorem~1 of \citet{lu2022explicit} assumes $C^2$ regularity and a compact Sobolev embedding. Here we solve a spatial Poisson equation at each time and separate the even and odd velocity components in the energy derivative.

Put $Jw=v\cdot\nabla w$ on $H^1(\pi_\eta)$, $L=J^*J=-\Delta+\nabla U\cdot\nabla$, $D=1+\sqrt d$ and $m_3=\E|Z|^3=\sqrt{8/\pi}$ for $Z\sim\mathcal N(0,1)$.

\begin{proof}[Proof of Proposition~\ref{prop:position}(a)]
\textbf{Step 1: Separate the velocity modes.}
Write $\psi\in L^2_0(\mu)$ as $\Pi\psi+\psi_{\rm e}+\psi_{\rm o}$, where $\psi_{\rm e}$ and $\psi_{\rm o}$ are the even and odd parts of $\psi-\Pi\psi$ in $v$. Denote the three $L^2(\mu)$ norms by $D_0,D_{\rm e},D_{\rm o}$, respectively. By $\PI(1/a)$ the mean-zero solution $u=L^{-1}\Pi\psi$ satisfies $W:=\sqrt a\,\norm{Ju}_\mu\le D_0$. We use the spatial Bochner identity \citep[proof of Proposition~B.1]{cao2023explicit}; see \citet[Remark~2.7]{lu2022explicit} for separable potentials:
\begin{equation}\label{eq:position-curvature}
  \norm{\nabla^2u}_{\mathrm F,\pi_\eta}^2+
  \int\inner{\nabla u}{\nabla^2U\,\nabla u}\dd\pi_\eta
  =\norm{Lu}_{\pi_\eta}^2=D_0^2.
\end{equation}
Here $\mathrm F$ denotes the Frobenius norm. For $U\in C^{1,1}$ the identity on compact smooth tests uses only the weak product rule, since $\nabla^2 U$ is essentially bounded. To pass to $u$, note that $\Delta u=\nabla U\cdot\nabla u-Lu\in L^2_{\rm loc}$, so $u\in H^2_{\rm loc}$ by interior regularity. Cutoffs $\chi(x/R)$ followed by local mollification approximate $u$ in the graph norm: $L(\chi(\cdot/R))$ is uniformly bounded on the escaping annulus by linear growth of $\nabla U$. The identity on differences and convexity make the Hessians Cauchy, and the form identity gives convergence of the gradients. In particular, $\norm{\nabla^2u}_{\mathrm F,\pi_\eta}\le D_0$.

\medskip\noindent\textbf{Step 2: Bound transport and reflection.}
Write $n=\nabla U$, $e=n/\norm n$ when $n\ne0$ and $e=0$ otherwise, and $H_u=\nabla^2u$. The trace bound and~\eqref{eq:position-curvature} give $\norm{n\cdot\nabla u}_{\pi_\eta}=\norm{Lu+\tr H_u}_{\pi_\eta}\le D D_0$. By~\eqref{eq:abps-st},
\[
  \mathcal T Ju=v^\T Mv,\qquad M=H_u-(\tr H_u+Lu)ee^\T,\qquad
  \Pi\mathcal T Ju=\tr M=-Lu.
\]
When $e\ne0$, take it as the first basis vector. Subtracting $(\tr H_u)ee^\T$ replaces the first diagonal entry by $-\sum_{j>1}(H_u)_{jj}$. Cauchy--Schwarz therefore gives $\norm{H_u-(\tr H_u)ee^\T}_{\mathrm F}\le\sqrt d\,\norm{H_u}_{\mathrm F}$, also valid for $e=0$. The Gaussian variance formula $\Var_{\gamma_d}(v^\T Mv)=2\norm M_{\mathrm F}^2$ \citep[proof of Proposition~B.1]{cao2023explicit} now yields
\[
  \norm{(\id-\Pi)\mathcal T Ju}_\mu
  \le\sqrt2\bigl(\sqrt d\,\norm{H_u}_{\mathrm F,\pi_\eta}+\norm{Lu}_{\pi_\eta}\bigr)
  \le\sqrt2\,D D_0 .
\]
For the bounce form $\mathcal E_b(f,g)=\tfrac14\int |s|(Bf-f)(Bg-g)\dd\mu$, $(B-\id)Ju=-2(v\cdot e)(e\cdot\nabla u)$. Integrating in $v$ gives
\[
  \mathcal E_b(Ju,Ju)
  =m_3\int_{\{n\ne0\}}\frac{(n\cdot\nabla u)^2}{\norm n}\dd\pi_\eta
  \le m_3\norm{n\cdot\nabla u}_{\pi_\eta}\norm{\nabla u}_{\pi_\eta}
  \le \frac{m_3D}{\sqrt a}D_0^2 .
\]
These bounds justify the pairings below: on compact tests we may move $\mathcal T$ across $Ju$ with a minus sign by weak integration by parts and the reflection identity of \citet[Lemma~2.3]{lu2022explicit}.

\medskip\noindent\textbf{Step 3: Differentiate the modified energy.}
For $r>0$ and $y=\gamma/\sqrt a-r\ge 2r$, set
\[
  \mathsf H_0(\psi)=\tfrac12\norm{\psi}_\mu^2+2r\sqrt a\,\inner{Ju}{\psi}_\mu+r^2W^2,
  \qquad \widetilde D_b^2=\mathcal E_b(\psi,\psi)/\sqrt a .
\]
For $\psi\in\mathcal D_c\cap L^2_0(\mu)$ let a dot denote differentiation along $G\psi$. Integrating~\eqref{eq:abps-st} against a position test function $z$ gives
\[
  \inner{J\dot u}{Jz}_\mu=\inner{\Pi G\psi}{z}_{\pi_\eta}
  =\inner{\psi_{\rm o}}{Jz}_\mu,\qquad z\in H^1(\pi_\eta),
\]
first for smooth compactly supported $z$ and then by density. Thus $J\dot u$ is the orthogonal projection of $\psi_{\rm o}$ onto $\mathrm{ran}(J)$, and $\tfrac12\partial_{G\psi}(W^2)=a\inner{Ju}{\psi_{\rm o}}_\mu$. Since $\mathcal T Ju$ is even with mean $-Lu$ in $v$,
\[
  -\inner{Ju}{G\psi}_\mu
  =D_0^2-\inner{\mathcal T Ju}{\psi_{\rm e}}_\mu
   +\gamma\inner{Ju}{\psi_{\rm o}}_\mu+\mathcal E_b(\psi,Ju).
\]
Put $\mathcal Q_0=-\dot{\mathsf H}_0$. Using~\eqref{eq:abps-dirichlet} and $\inner{J\dot u}{\psi}_\mu\le D_{\rm o}^2$, we obtain
\begin{align*}
  \frac{\mathcal Q_0}{\sqrt a}-2r\mathsf H_0
  &\ge rD_0^2-2r^3W^2+yD_{\rm e}^2+(y-2r)D_{\rm o}^2+\widetilde D_b^2\\
  &\quad+2r\bigl((y-2r)\sqrt a\,\inner{Ju}{\psi_{\rm o}}_\mu
       -\inner{\mathcal T Ju}{\psi_{\rm e}}_\mu+\mathcal E_b(\psi,Ju)\bigr).
\end{align*}
By Step~2 and Cauchy--Schwarz the parenthesis is bounded below by
$-(y-2r)WD_{\rm o}-\sqrt2 D D_0D_{\rm e}-\sqrt{m_3D}\,D_0\widetilde D_b$.
Completing three squares gives
\begin{equation}\label{eq:abps-form}
\begin{aligned}
  \frac{\mathcal Q_0}{\sqrt a}-2r\mathsf H_0
  &\ge y\bigl(D_{\rm e}-\sqrt2 rD D_0/y\bigr)^2
        +(y-2r)(D_{\rm o}-rW)^2\\
  &\quad+\bigl(\widetilde D_b-r\sqrt{m_3D}\,D_0\bigr)^2
       +r^2y(D_0^2-W^2)\\
  &\quad+r\bigl[1-r(y+m_3D+2D^2/y)\bigr]D_0^2 .
\end{aligned}
\end{equation}
For~\eqref{eq:bps-params}, $y=\sqrt2 D>2r$ and $y+m_3D+2D^2/y=K_*D=1/r$. The last term vanishes and $W\le D_0$, so $\mathcal Q_0\ge 2r\sqrt a\,\mathsf H_0$.

\medskip\noindent\textbf{Step 4: Pass to the semigroup.}
The quadratic form $\mathsf H_0$ is bounded on $L^2_0(\mu)$, so $\mathcal Q_0$ is continuous in the graph norm of $G$. Proposition~\ref{prop:abps-inv}(b) therefore extends the inequality to $\scrD(G)\cap L^2_0(\mu)$. Integrating along $P_t^*\psi_0$ and then using density gives
$\mathsf H_0(\psi_t)\le e^{-2r\sqrt a\,t}\mathsf H_0(\psi_0)$ for every $\psi_0\in L^2_0(\mu)$.
By Cauchy--Schwarz,
\[
  2\mathsf H_0(\psi)\ge D_0^2+D_{\rm e}^2+(D_{\rm o}-2rW)^2-2r^2W^2
  \ge (1-2r^2)D_0^2 .
\]
Initially $\psi_0=\Pi\psi_0$ by the independent Gaussian velocity, so the cross term vanishes and $2\mathsf H_0(\psi_0)\le(1+2r^2)\norm{\psi_0}_\mu^2$. Thus
\[
  e_t\le\sqrt{\frac{1+2r^2}{1-2r^2}}\,e^{-r\sqrt a\,t}\norm{\psi_0}_\mu
      =A_r e^{-r\sqrt a\,t}\sqrt{\chi^2(\rho_0\mmid\pi_\eta)}\,.
  \qedhere
\]
\end{proof}

\section{Event-Count Bounds for Anchored and General Clocks}\label{app:counts}

This appendix proves both event-count bounds used in the main text: the mixing-free Lyapunov bound for the affine upper rate (Proposition~\ref{prop:count-main} in Section~\ref{sec:counts}) and the separated rejection and average-curvature bounds for general anchor-reset upper rates (Proposition~\ref{prop:abps-nogrid} in Section~\ref{sec:structure}). Both rely on the same age-of-flight reset corrector $\mathcal R_\sigma$ introduced below.

\subsection{Event Count for the Affine Upper Rate}\label{app:event-count}

The awkward events in the count are the rejected proposals: each one costs a gradient, yet the particle carries on with the same velocity, so nothing in the state records that work was done. The way around this is to notice that rejections can only pile up when the affine upper rate has drifted far above the true rate, which takes time since the last reset. We therefore charge each rejection to the age of the current flight. The first four steps prove the one-flight supermartingale inequality of Proposition~\ref{prop:count-main}; the remaining paragraphs bound the initial energy, verify $a \le \beta$, and substitute the parameters. Throughout, $\gamma > 0$.

\paragraph{Step 1: A correction for the age of the flight.}
Fix an anchor $(x, v)$, a remaining time $\tau \ge 0$, and an event count $n$. Write
\begin{align*}
  x_u \deq x + uv\,, \quad y(u) \deq \inner{v}{\nabla U(x_u)}\,, \quad
  s \deq y(0)\,, \quad q \deq \norm{v}^2\,, \quad \sigma \deq \beta q\,.
\end{align*}
Convexity and smoothness give $s \le y(u) \le s + \sigma u$ for $u \ge 0$. Thus the bounce rate $\lambda = [y]_+$ and the proposal rate $\bar\lambda = [s + \sigma u]_+$ satisfy $0 \le \delta_\lambda \le \sigma u$, where $\delta_\lambda = \bar\lambda - \lambda$.

A rejection adds one to the count and sets the age back to zero. Suppose we add to the Lyapunov function a bounded correction $\mathcal R_\sigma$ of the age with $\mathcal R_\sigma(0) = 0$. A rejection at age $u$ then changes the function by $1 - \mathcal R_\sigma(u)$ rather than by $1$, and we choose $\mathcal R_\sigma$ so that, at the worst excess rate $\sigma u$, the drift of the correction plus the expected rejection charge is constant in time:
\[
  \mathcal R_\sigma' + \sigma u(1 - \mathcal R_\sigma) = c_\sigma\,,
  \qquad \mathcal R_\sigma(0) = 0\,.
\]
For $\sigma > 0$, multiplying the equation for $1 - \mathcal R_\sigma$ by $e^{-\sigma u^2/2}$ and integrating to infinity yields, by boundedness and the initial condition (substituting $t = u + z$),
\begin{equation}\label{eq:reset-corrector}
  \mathcal R_\sigma(u) = 1 - c_\sigma \int_0^\infty e^{-\sigma(uz + z^2/2)}\dd z\,,
  \qquad c_\sigma = \sqrt{2\sigma/\pi}\,.
\end{equation}
For $\sigma = 0$ we set $\mathcal R_0 = c_0 = 0$. Since the integral decreases in $u$, we have $0 \le \mathcal R_\sigma \le 1$. All three kinds of event reset the age, so the correction is lost at every event, and because $\delta_\lambda \le \bar\lambda$ and $\delta_\lambda \le \sigma u$ we obtain
\begin{equation}\label{eq:reset-ineq}
  \delta_\lambda + \mathcal R_\sigma' - (\gamma + \bar\lambda)\mathcal R_\sigma
  \le \mathcal R_\sigma' + \sigma u(1 - \mathcal R_\sigma) = c_\sigma\,.
\end{equation}

\paragraph{Step 2: Replace the directional derivative along the flight.}
Differentiating $\mathsf L$ along the flight would bring in the derivative of $y(u) = \inner{v}{\nabla U(x_u)}$, that is, a second derivative of $U$. We avoid it by adding the nonnegative slack $s + \sigma u - y(u)$; the $y$ terms then cancel and only the affine upper bound gets differentiated. With the age correction included, set, for $0 \le u \le \tau$,
\[
  \overline{\mathsf L}(u) = \mathsf L(x_u, v, \tau - u, n)
      + s + \sigma u - y(u) + c_{\rm e}\mathcal R_\sigma(u)\,.
\]
This majorant coincides with $\mathsf L$ at age zero, and its derivative along the flight is $\overline{\mathsf L}' = \gamma y - c_{\rm t} + \sigma + c_{\rm e}\mathcal R_\sigma'$.

\paragraph{Step 3: Account for each reset.}
Write $\mathsf L_u^+(w) = \mathsf L(x_u, w, \tau - u, n + 1)$ and $\Delta_u = s + \sigma u - y(u) + c_{\rm e}\mathcal R_\sigma(u)$. Every event starts a new flight and forfeits $\Delta_u$. Beyond that, a fresh velocity has mean zero and mean squared speed $d$, a reflection reverses the sign of $y$ and leaves $q$ alone, and a rejection changes nothing. Suppressing the argument $u$ on the right,
\begin{align*}
  \text{Refresh:}\quad \E_{Z\sim\gamma_d}\mathsf L_u^+(Z) - \overline{\mathsf L}
    &= c_{\rm e} - y + c_{\rm v}(d - q) - \Delta_u\,,\\
  \text{Bounce:}\quad \mathsf L_u^+(R_{\nabla U(x_u)}v) - \overline{\mathsf L}
    &= c_{\rm e} - 2y - \Delta_u\,,\\
  \text{Rejection:}\quad \mathsf L_u^+(v) - \overline{\mathsf L}
    &= c_{\rm e} - \Delta_u\,.
\end{align*}
Denote the sum of the post-event values weighted by their rates by
\[
  \mathsf L_{\rm jump}(u) = \gamma\,\E_{Z\sim\gamma_d}\mathsf L_u^+(Z)
        + \lambda(u)\mathsf L_u^+(R_{\nabla U(x_u)}v)
        + \delta_\lambda(u)\mathsf L_u^+(v)\,.
\]
The rates sum to $\gamma + \bar\lambda$, so the common slack contributes $-(\gamma + \bar\lambda)(s + \sigma u - y) \le 0$. Dropping it, canceling $-\gamma y$ against the flight derivative, and using $\lambda y = \lambda^2$ gives
\begin{align*}
  \overline{\mathsf L}' + \mathsf L_{\rm jump} - (\gamma + \bar\lambda)\overline{\mathsf L}
  &\le -c_{\rm t} + \sigma + \gamma c_{\rm e} + \gamma c_{\rm v}(d - q)
       + c_{\rm e}\lambda - 2\lambda^2\\
  &\quad + c_{\rm e}\bigl[\delta_\lambda + \mathcal R_\sigma'
                  - (\gamma + \bar\lambda)\mathcal R_\sigma\bigr]\,.
\end{align*}
Completing the square gives $c_{\rm e}\lambda - 2\lambda^2 \le c_{\rm e}^2/8 = 50\beta d$. By~\eqref{eq:reset-ineq} the second line is at most $c_{\rm e} c_\sigma \le 10\beta(q + d)$. Since $\gamma c_{\rm v} = 11\beta$, the terms in $q$ cancel, leaving $-c_{\rm t} + \gamma c_{\rm e} + 71\beta d = 0$.

\paragraph{Step 4: Include the possibility of no event.}
The probability of no event up to age $u$ is $S(u) = \exp(-\gamma u - \int_0^u \bar\lambda(z)\dd z)$. Multiplication by $S$ gives $(S\overline{\mathsf L})' + S\mathsf L_{\rm jump} \le 0$. Integrating from $0$ to $\tau$ and using $\overline{\mathsf L}(\tau) \ge \mathsf L(x_\tau, v, 0, n)$ yields
\begin{equation}\label{eq:one-step}
  S(\tau)\mathsf L(x_\tau, v, 0, n)
  + \int_0^\tau S(u)\mathsf L_{\rm jump}(u)\dd u
  \le \mathsf L(x, v, \tau, n)\,.
\end{equation}
The first term accounts for reaching the horizon with no event ($n$ unchanged); the integral collects a refresh, a bounce, or a rejection occurring before the horizon. The left-hand side is therefore precisely the conditional expectation used in Section~\ref{sec:counts}, and this remains true when $\tau = 0$.

\paragraph{Initial energy.}
Let $x_{\eta,*}$ minimize $U$. Convexity gives $U_\circ((x + x_{\eta,*})/2) \le U_\circ(x)/2$. Integrating the resulting bound on $e^{-U_\circ(x)/2}$ and changing variables gives $\E_{\pi_\eta} e^{U_\circ/2} \le 2^d$. By the entropy inequality and $1 + \chi^2(\rho_0 \mmid \pi_\eta) \le C(1 + M_0)$,
\begin{equation}\label{eq:initial-energy}
  \tfrac{1}{2}\E U_\circ(X_0)
  \le \KL(\rho_0 \mmid \pi_\eta) + d\log 2
  \le \log\bigl(C(1 + M_0)\bigr) + d\log 2\,,
\end{equation}
using $\KL \le \log(1 + \chi^2)$. For $C = 2\sqrt{e}$ this gives $\E U_\circ(X_0) \le 8d\ell_\varepsilon$.

\paragraph{Comparison of the gap and smoothness.}
Let $X \sim \pi_\eta$ and let $e$ be a unit vector. For $t > 0$, the density ratio $\ell_{t,e}(x) = \exp(U(x) - U(x - te))$ translates $X$ by $te$. Smoothness gives
\[
  U(x) + U(x - 2te) - 2U(x - te) \le \beta t^2\,, \qquad
  \ell_{t,e}(x)^2 \le e^{\beta t^2}\ell_{2t,e}(x)\,.
\]
Thus $\E\ell_{t,e}(X) = 1$ and $\E\ell_{t,e}(X)^2 \le e^{\beta t^2}$. The linear function $\inner{e}{X}$ is square integrable by the exponential tails of an integrable log-concave density. Applying Cauchy--Schwarz and $\PI(1/a)$ gives
\[
  t^2 = \Cov\bigl(\inner{e}{X}, \ell_{t,e}(X)\bigr)^2
  \le \Var(\inner{e}{X})\Var(\ell_{t,e}(X)) \le (e^{\beta t^2} - 1)/a\,.
\]
Dividing by $t^2$ and letting $t \downarrow 0$ yields $a \le \beta$.

\paragraph{Substitution of the parameters.}
Set $T_0 = \max\{T, T_*\}$. The parameters in~\eqref{eq:bps-params} give $2\sqrt{a} \le \gamma \le 5\sqrt{ad} \le 5\sqrt{\beta d}$ and $\gamma T_0 \ge 2$. Using $\sqrt{ad}\,\ell_\varepsilon = a T_*$ and $a \le \beta$ gives
\begin{align*}
  \gamma\,\E U_\circ(X_0)
  &\le 5\sqrt{ad}\,(8d\ell_\varepsilon) = 40 a d T_* \le 40\beta d T_0\,,\\
  c_{\rm t} T
  &= (20\gamma\sqrt{\beta d} + 71\beta d)T
   \le (20\cdot 5 + 71)\beta d T_0 = 171\beta d T_0\,,\\
  c_{\rm v} d
  &= 11\beta d / \gamma \le (11/2)\beta d T_0 \le 6\beta d T_0\,.
\end{align*}
Since $40 + 171 + 6 < 220$, dividing~\eqref{eq:trial-main} by $c_{\rm e} = 20\sqrt{\beta d}$ proves~\eqref{eq:trial-scale}. More generally, for any $C = \cO(1)$, $\gamma \asymp \sqrt{ad}$, and $0 \le T \lesssim T_*$, the same substitution using~\eqref{eq:initial-energy} yields
\begin{equation}\label{eq:trial-general-scale}
  \E N_{\rm ev}(T) \lesssim T_*\sqrt{\beta d} = d\sqrt{\beta/a}\,\ell_\varepsilon\,.
\end{equation}

\subsection{Separated Event Count for General Upper Rates}\label{app:abps-nogrid}

Proposition~\ref{prop:abps-nogrid} applies the same reset corrector $\mathcal R_\sigma$ to the rejection count alone, then combines it with an average-curvature bound on true bounces.

\begin{proof}[Proof of Proposition~\ref{prop:abps-nogrid}]
The same thinning argument as in Proposition~\ref{prop:abps-inv}(a) applies: the additional intensity is bounded by $\rho qT$ on each flight.

Take $\sigma = \rho q$ and the reset corrector $\mathcal R_\sigma$ of~\eqref{eq:reset-corrector}; the proof of~\eqref{eq:reset-ineq} used only $0 \le \delta_\lambda \le \sigma u$ and $\gamma \ge 0$, so it applies verbatim. The correction returns to zero at every refresh, bounce, or rejected proposal, and only rejections increment $N_-$. Hence the drift of $N_- + \mathcal R_\sigma(u)$ along each flight is at most $c_\sigma = \sqrt{2\rho/\pi}\,\norm{v}$. Stopping at the $n$th event, integrating up to $T$, and letting $n \to \infty$ gives $\E N_-(T) \le \sqrt{2\rho/\pi}\int_0^T \E\norm{V_t}\dd t$ by nonnegativity and nonexplosion. At each deterministic time $t$, the speed $\norm{V_t}$ has the law of $\norm{\mathbf Z}$ \citep[proof of Lemma~6]{lu2026windowed}, also when $\gamma=0$ since reflections preserve speed. This yields~\eqref{eq:abps-nulls}. Counting the initial gradient call when $T > 0$ plus one call per refresh, true bounce, or rejected proposal gives~\eqref{eq:abps-nogrid}.

For~\eqref{eq:abps-trace}, write $H \deq \E_{\pi_\eta}\Delta U$ where $\Delta$ is the weak Laplacian. Integration by parts against $e^{-U}$ (justified as in Proposition~\ref{prop:abps-inv}(a)) gives $\E_\mu \lambda_+^2 = \frac{1}{2}\E_{\pi_\eta}\norm{\nabla U}^2 = H/2$. By $L^2(\mu)$-contraction of the density evolution $P_t^*$, $\norm{1 + \psi_t}_\mu^2 \le 1 + \chi^2(\rho_0 \mmid \pi_\eta) \le 1 + M_\eta$, so Cauchy--Schwarz gives $\E\lambda_t = \inner{1 + \psi_t}{\lambda_+}_\mu \le \sqrt{(1 + M_\eta)H/2}$. Integrating over $[0, T]$ establishes~\eqref{eq:abps-trace}.
\end{proof}

\paragraph{Transferring the true bounce count.}
Let $N_+(T)$ count the true bounces before $T$. Their intensity depends only on the continuous-time BPS trajectory, whose law is invariant across all valid upper rates in Proposition~\ref{prop:abps-nogrid}. True bounces and rejected proposals can therefore be charged separately: we may bound $\E N_+(T)$ via the affine upper rate~\eqref{eq:upper-main}, for which $N_+(T) \le N_{\rm ev}(T)$ pathwise. Under the conditions of~\eqref{eq:trial-general-scale}, the compensator identity gives
\begin{equation}\label{eq:thin-int}
  \int_0^T \E\lambda_t\dd t = \E N_+(T) \le \E N_{\rm ev}(T) \lesssim d\sqrt{\beta/a}\,\ell_\varepsilon\,,
\end{equation}
which transfers the true-bounce bound to alternative thinning schemes (such as Windowed BPS in Appendix~\ref{app:samplers}) without losing the logarithmic dependence on $1 + M_0$.

\section{Proof of Theorem~\ref{thm:orthant-lb}}\label{app:orthant}\label{sec:barrier}

Section~\ref{sec:smoother-proposal} computed the mass ratio for a quadratic penalty by multiplying the one-dimensional integrals. For a general potential the coordinates need not be independent. We bound the density outside the orthant by comparing points that differ in the signs of their coordinates.

\begin{proof}[Proof of Theorem~\ref{thm:orthant-lb}]
Write $U \deq V_{\mathrm{surr}}$. In~(a), decompose each $x \in \R^d$ into its coordinatewise positive and negative parts $x = x_+ - x_-$ ($x_+, x_- \in \scrC$). Because $(x_-)_i > 0$ implies $(x_+)_i = 0$, the boundary hypothesis gives $\inner{\nabla U(x_+)}{x_-} \ge 0$, so the $\beta$-smoothness descent inequality around $x_+ \in \scrC$ yields
\begin{align*}
  U(x) \le U(x_+) - \inner{\nabla U(x_+)}{x_-} + \frac{\beta}{2}\,\norm{x_-}^2
       \le \frac{\alpha}{2}\,\norm{x_+}^2 + \frac{\beta}{2}\,\norm{x_-}^2\,.
\end{align*}
The resulting lower bound on $e^{-U(x)}$ factors over the coordinates. Its integral is $(Z_1 + \sqrt{\pi/(2\beta)})^d = Z(1 + \kappa^{-1/2})^d$, and the piecewise quadratic potential stated in~(a) attains every inequality with equality while having $\beta$-Lipschitz gradient whenever $\beta \ge \alpha$.

In~(b), where $\partial_i U$ on $\partial\scrC$ can have arbitrary sign, we cancel the unknown boundary slope by averaging over symmetric sign flips across any chosen subset of coordinate walls (Figure~\ref{fig:proof-signs}). Fix $t \in (0, \infty)^d$ and $J \subseteq \{1, \dots, d\}$; set $y_i = 0$ for $i \in J$ and $y_i = t_i$ for $i \notin J$ (so $y \in \scrC$), and let $H$ have independent Rademacher entries $\pm t_i$ on $i \in J$ and $0$ off $J$.

\begin{proofdiagram}
\begin{tikzpicture}[proof picture]
\foreach \x/\head in {0/{Fix the second coordinate: $J=\{1\}$},8/{Vary both signs: $J=\{1,2\}$}}{
  \begin{scope}[xshift=\x cm]
    \node[panel] at (0,2.22) {\head};
    \fill[proofblue!9] (0,0) rectangle (2.99,1.78);
    \draw[axis line,->] (-2.89,0)--(3.1,0) node[right] {$x_1$};
    \draw[axis line,->] (0,-1.48)--(0,1.81) node[left] {$x_2$};
    \draw[guide] (-1.86,-1.04) rectangle (1.86,1.04);
    \node[proofblue] at (2.49,.48) {$\scrC$};
    \foreach \s in {-1,1}{
      \ifnum\x=0
        \draw[main line,->] (0,1.04)--(1.82*\s,1.04);
        \draw[axis line,fill=white] (1.86*\s,-1.04) circle (2pt);
        \fill[proofblue] (1.86*\s,1.04) circle (2pt);
      \else
        \foreach \t in {-1,1}{
          \draw[main line,->] (0,0)--(1.82*\s,1.02*\t);
          \fill[proofblue] (1.86*\s,1.04*\t) circle (2pt);
        }
      \fi
    }
    \node[above] at (1.86,1.04) {$(t_1,t_2)$};
    \node[above] at (-1.86,1.04) {$(-t_1,t_2)$};
  \end{scope}
}
\node[dot,fill=proofrust,label={[proofrust]below left:$y$}] at (0,1.04) {};
\node[dot,fill=proofrust] at (8,0) {};
\node[proofrust] at (8.28,.54) {$y$};
\end{tikzpicture}
\caption{\textbf{Cancel the unknown slope by pairing signs.} The filled corners are the points $y+H$ used in the average; open corners are omitted. Each arrow has an opposite partner. Thus $\E H=0$ and the linear term $\inner{\nabla U(y)}{H}$ averages to zero, regardless of the sign of the normal derivative.}\label{fig:proof-signs}
\end{proofdiagram}

Because $\E H = 0$, the linear term $\inner{\nabla U(y)}{H}$ averages to zero regardless of $\nabla U(y)$, and $\beta$-smoothness gives
\begin{align*}
  \E U(y + H) \le U(y) + \frac{\beta}{2}\,\E\norm{H}^2
              \le \frac{\alpha}{2}\sum_{i \notin J} t_i^2 + \frac{\beta}{2}\sum_{i \in J} t_i^2\,.
\end{align*}
Writing $\sigma \odot t$ for entrywise multiplication, the $2^{|J|}$ points $y + H$ form a subset of $\{\sigma \odot t : \sigma \in \{-1, 1\}^d\}$, so Jensen's inequality yields
\begin{align*}
  \sum_{\sigma \in \{-1, 1\}^d} e^{-U(\sigma \odot t)}
  \ge 2^{|J|}\,\E e^{-U(y + H)}
  \ge \prod_{i \notin J} e^{-\alpha t_i^2 / 2}
      \prod_{i \in J} 2 e^{-\beta t_i^2 / 2}\,.
\end{align*}
Because $J \subseteq \{1, \dots, d\}$ is arbitrary for each fixed $t$, putting $a_i \deq e^{-\alpha t_i^2/2}$ and $b_i \deq 2 e^{-\beta t_i^2/2}$ and choosing $J = \{i : b_i > a_i\}$ maximizes the right-hand side coordinate by coordinate:
\begin{align*}
  \max_{J \subseteq \{1, \dots, d\}}
  \left(\prod_{i \notin J} a_i \prod_{i \in J} b_i\right)
  = \prod_{i=1}^d \max\{a_i, b_i\}\,.
\end{align*}
Partitioning $\R^d$ into its $2^d$ orthants and integrating over $t \in (0, \infty)^d$ gives
\begin{align*}
  ZM \ge \left(\int_0^\infty \max\bigl\{e^{-\alpha t^2/2},\, 2e^{-\beta t^2/2}\bigr\} \dd t\right)^d\,.
\end{align*}
Bounding the maximum from below by $2e^{-\beta t^2/2}$ on $[0, b/\sqrt{\beta}]$ (where $2e^{-\beta t^2/2} \ge 1 \ge e^{-\alpha t^2/2}$) and by $e^{-\alpha t^2/2}$ elsewhere gives $\int_0^\infty \max\{e^{-\alpha t^2/2}, 2e^{-\beta t^2/2}\} \dd t \ge Z_1 + \int_0^{b/\sqrt{\beta}} (2e^{-\beta t^2/2} - 1) \dd t = Z_1(1 + c/\sqrt{\kappa})$, establishing~\eqref{eq:orthant-lb-b}.
\end{proof}

\clearpage
\appendixmodule{Module II}{External Comparisons and Experimental Protocols}{appmod:2}

\section{Proposal Sampler Comparisons and Experimental Protocols}\label{app:comparisons}

\subsection{TV Error Transfer and Other Proposal Samplers}\label{app:samplers}

Terminal rejection does not depend on how the proposal draw is generated, so any first-order sampler for $\pi_\eta$ can be plugged into each trial (Table~\ref{tab:sampler}). Because external samplers often state guarantees in total variation or R\'enyi divergence rather than $L^2(\pi_\eta)$, we first record the modular TV-transfer and R\'enyi warm-start proposition. For probability measures $\rho \ll \nu$ with density ratio $w = \D\rho/\D\nu$, recall the R\'enyi divergence $\Renyi_q(\rho \mmid \nu) \deq \frac{1}{q - 1}\log\int w^q\dd\nu$ for $q \in (1, \infty)$, with the conventions $\Renyi_1 = \KL$, $\Renyi_2 = \log(1 + \chi^2)$, and $\Renyi_\infty = \log\norm{w}_{L^\infty(\nu)}$.

\begin{proposition}[Independent rejection and warm starts]\label{prop:reject}
Let $0 \le p \le 1$ satisfy $p\,\D\pi_\eta = p_{\rm acc}\,\D\pi$ with $p_{\rm acc} = \int p\dd\pi_\eta \ge 1/C > 0$. In each trial, draw $X \sim \hat\pi_\eta$ and $w_{\rm out} \sim \Unif(0, 1)$ independently, accepting $X$ if $w_{\rm out} \le p(X)$ and restarting independently otherwise. Let $\hat\pi_{\rm out}$ denote the law of the first accepted draw. If $0 < \varepsilon < 1$ and
\[
  \delta = \norm{\hat\pi_\eta - \pi_\eta}_\TV \le \frac{\min\{\varepsilon, 1/2\}}{C}\,,
\]
then $\norm{\hat\pi_{\rm out} - \pi}_\TV \le C\delta \le \varepsilon$ and the expected number of trials is at most $C/(1 - C\delta) \le 2C$. Moreover, for every initial law $\rho_0 \ll \pi$ and every $1 \le q \le \infty$,
\begin{equation}\label{eq:warm-transfer}
  \Renyi_q(\rho_0 \mmid \pi_\eta) \le \Renyi_q(\rho_0 \mmid \pi) + \log C\,,
  \qquad
  1 + \chi^2(\rho_0 \mmid \pi_\eta) \le C\bigl(1 + \chi^2(\rho_0 \mmid \pi)\bigr)\,.
\end{equation}
\end{proposition}

\begin{proof}
Because $0 \le p \le 1$ and $\delta = \norm{\hat\pi_\eta - \pi_\eta}_\TV$, the actual per-trial acceptance rate satisfies $\hat p = \hat\pi_\eta(p) \ge p_{\rm acc} - \delta \ge 1/(2C)$, so independent restarts require $1/\hat p \le C/(1 - C\delta) \le 2C$ trials on average (and total cost factors via~\eqref{eq:cost-intro}). For any measurable set $A$, write $\hat\pi_{\rm out}(A) = \hat\pi_\eta(p\ind_A)/\hat p$ and set $\psi_A \deq (\ind_A - \hat\pi_{\rm out}(A))p$. Then $\hat\pi_\eta(\psi_A) = 0$ and $\psi_A$ takes values in $[-\hat\pi_{\rm out}(A),\, 1 - \hat\pi_{\rm out}(A)]$, an interval of length $1$, so $|\int \psi_A\,\D(\hat\pi_\eta - \pi_\eta)| \le \delta$. Meanwhile, $\int \psi_A\dd\pi_\eta = p_{\rm acc}(\pi(A) - \hat\pi_{\rm out}(A))$, and dividing by $p_{\rm acc} \ge 1/C$ gives
\[
  \bigl|\hat\pi_{\rm out}(A) - \pi(A)\bigr|
  = \frac{\bigl|\int \psi_A\,\D(\hat\pi_\eta - \pi_\eta)\bigr|}{p_{\rm acc}}
  \le C\delta\,.
\]
Finally, $p \le 1$ implies $\D\pi/\D\pi_\eta = p/p_{\rm acc} \le C$. For $1 < q < \infty$, integrating $(\D\rho_0/\D\pi_\eta)^{q-1} \le C^{q-1}(\D\rho_0/\D\pi)^{q-1}$ against $\rho_0$ and taking logarithms gives~\eqref{eq:warm-transfer}. For $q=1$, integrate $\log(\D\rho_0/\D\pi_\eta)\le\log(\D\rho_0/\D\pi)+\log C$ against $\rho_0$. For $q=\infty$, take the essential supremum of the density ratio, which vanishes $\pi_\eta$-almost everywhere on $\{p=0\}$.
\end{proof}

\paragraph{Derivation of Table~\ref{tab:sampler}.}
In Table~\ref{tab:sampler}, $\beta$ denotes the smoothness of the entire proposal $U = V_\eta$, and all rows assume $C = \cO(1)$. By~\eqref{eq:warm-transfer}, $1 + \chi^2(\rho_0 \mmid \pi_\eta) \le C(1 + M_0)$. Rows~1 and~2 keep the factor $\ell_\varepsilon = 1 + \log((1 + M_0)/\varepsilon)$ for any finite $M_0$, whereas rows~3--6 assume $M_0 = \cO(1)$. In every case, reaching $\TV$ error $\delta = \min\{\varepsilon/(2C), 1/8\}$ for $\pi_\eta$ suffices by Proposition~\ref{prop:reject}, multiplying the expected trial cost by at most $2C$ via~\eqref{eq:cost-intro} while each value, gradient, or terminal test costs $\cO(1)$ block queries.

\begin{itemize}[leftmargin=1.5em,itemsep=3pt]
  \item \emph{Windowed BPS.} For Algorithm~1 of \citet{lu2026windowed}, the window bound in their Proposition~9, Eq.~(26), gives an expected gradient count of at most
  \[
    T/h+1+\int_0^T\E\lambda_t\dd t+\beta d hT
  \]
  for window width $h$. Although their proposition assumes strong convexity and $C^2$ regularity, the proof of~(26) uses only Lipschitz continuity of the gradient, the path bound and the second speed moment $\E\norm{V_t}^2=d$ (their Lemma~6). Thus the same bound applies here. Taking $h=(\beta d)^{-1/2}$ and using~\eqref{eq:thin-int} at the horizon~\eqref{eq:horizon-main} gives $\cO(d\sqrt{\beta/a}\,\ell_\varepsilon)$ queries per trial. Proposition~\ref{prop:position} controls the terminal test because both clocks simulate the same BPS law.

  \item \emph{Proximal sampler with first-order rejection sampling.} Set $\kappa_a \deq \beta/a$, $L \deq \log(c d\kappa_a/\delta)$, and $h^{-1} \deq c\beta(\sqrt{dL} + L)$ for a sufficiently large universal constant $c$. For an exact proximal step, draw $Y = X + \sqrt{h}\,G$ with $G \sim \gamma_d$, then draw from $\exp(-U(x) - \norm{x - Y}^2/(2h))$. By \citet[Theorem~4]{chen2022improved}, $n = \lceil c'(ah)^{-1}\log(1/\delta)\rceil$ steps suffice for $\TV$ error $\delta/2$. For the conditional draw, \citet[Theorems~3.1 and~3.3]{chen2026fors} give $\TV$ error at most $\delta/(4n)$ in $\cO(1)$ expected gradient queries once $\norm{Y - h\nabla U(z) - z} \le \sqrt{dh}$. Starting at $z = X$ and iterating $z \gets Y - h\nabla U(z)$ contracts the residual by $h\beta \le 1/2$; along the exact chain, $\E[\norm{G} + \sqrt{h}\norm{\nabla U(X)}]/\sqrt{d} = \cO(1)$ via $\E_{\pi_\eta}\norm{\nabla U}^2 \le \beta d$ and the $\cO(1)$ warm-start bound. Cap the iteration at $k=\lceil c''\log(4n/\delta)\rceil$ and return $X$ if the residual test still fails. Along the exact chain, Markov's inequality bounds the probability of this failure at each step by $\cO(2^{-k})\le\delta/(4n)$. Summing the two errors per step adds at most $\delta/2$ in $\TV$, with $\cO(n(k+1))=\Otilde(\kappa_a\sqrt{d})$ expected queries.

  \item \emph{Other first-order samplers.} For underdamped Langevin dynamics, append an independent standard Gaussian momentum and apply \citet[Theorem~3.2(i)]{chen2026diffusions} with R\'enyi error of order $3/2$ at most $\delta^2$ and initial order-two divergence $\cO(1)$, yielding $\Otilde(d^{1/3}\kappa_a^{2/3})$ expected queries via monotonicity and Pinsker's inequality. Under $C^2$ strong convexity, each MALA step in \citet[Theorem~7.3.5]{chewi2026book} costs $\cO(1)$ queries, and \citet[Corollary~4.4]{chen2026proximalbps} count all gradient calls of proximal BPS directly.
\end{itemize}

\paragraph{A proposal with a gap but without strong convexity or $C^2$ regularity.}
Take $f = Q = 0$ and $g(x) = \norm{x}_1$. With $P = \sqrt{d}$, smoothing changes the potential by at most $1/8$. The product Laplace law has Poincar\'e gap at least $1/4$ (by one-dimensional integration by parts and tensorization), so bounded perturbation \citep{holley1987logarithmic} gives the proposal a gap of at least $e^{-1/8}/4$ despite its affine tails, while $\nabla^2 V_\eta$ jumps discontinuously wherever a coordinate leaves the quadratic core of the Huber envelope.

\paragraph{Comparison with composite proximal sampling.}
Table~\ref{tab:comparison} places Theorem~\ref{thm:headline} alongside composite proximal gradient samplers \citep{liu2026proximal} that assume stronger oracles ($\RGO_g$, drawing from $\exp(-g(x) - \norm{x - z}^2/(2t))$, or the coupled proximal map $\prox_{f\circ K + g}$). For $C^1$ $L_f$-Lipschitz $f$, $\alpha_0 = \alpha > 0$, and $L_K = L_f\norm{K}_\op$, our bound with $\alpha'=\alpha$ and $a=\alpha$ is no larger in order than that in row~2 up to logarithms whenever $d[1 + (L_K + P)/\sqrt{\alpha}] \lesssim L_K^2/\alpha$, while avoiding any calls to $\RGO_g$ or $\prox_{f\circ K + g}$.

\begin{table}[htbp]
\centering
\caption{Query bounds for $\beta_K = \beta_f\norm{K}_\op^2$, $L_K = L_f\norm{K}_\op$, $a > 0$ (proposal gap), and $\ell_\varepsilon = 1 + \log((1 + M_0)/\varepsilon)$.}
\label{tab:comparison}
\small
\begin{adjustbox}{max width=\linewidth}
\begin{tabular}{@{}p{0.27\linewidth}>{\raggedright\arraybackslash}p{0.35\linewidth}>{\raggedright\arraybackslash}p{0.31\linewidth}@{}}
\toprule
Method & Assumptions and inputs & Queries for $\varepsilon$-$\TV$\\
\midrule
\citet[Thm.~3.1]{liu2026proximal}
& Smooth block, $\beta_K \ge \alpha_g$, $\alpha > 0$, mode, first order, $\RGO_g$
& $\Otilde((\max\{1, \beta_K/\alpha\})\sqrt{d}\log^4(1/\varepsilon))$\\[3pt]
\citet[Thm.~3.3]{liu2026proximal}
& $C^1$ Lipschitz block, target gap $\alpha_0$, mode, $\prox_g$, $\prox_{f\circ K+g}$, $\RGO_g$
& $\Otilde((L_K^2/\alpha_0)\ell_\varepsilon^5)$\\[3pt]
\textbf{TR-BPS (ours)} (Alg.~\ref{alg:abps})
& Separate block oracles, proposal gap $a > 0$, independent starts, $\chi^2 \le M_0$
& $\cO(d\sqrt{\beta/a}\,\ell_\varepsilon)$\\
\bottomrule
\end{tabular}
\end{adjustbox}
\par\smallskip
{\footnotesize In rows two and three, $M_0$ bounds the respective initial $\chi^2$ divergence from $\pi$.}
\end{table}
\subsection{Gaussian Event Simulation (A)}\label{app:exp-A}

Figure~\ref{fig:all} compares thinning schemes (A) and the cost of restarts versus finer smoothing (B). In Figure~\ref{fig:ablations}, Experiment~C reuses the same paths with and without a terminal test, while Experiment~D uses radial quadrature at equilibrium. Figure~\ref{fig:logreg} compares posterior averages, costs at a target tolerance, and the two TR-BPS thinning upper rates on logistic regression (E).

In Figure~\ref{fig:all}, each replicate runs until the first accepted output; starting seeds are matched across methods, and replicates within a setting are independent. Throughout, BPS reflects against the full gradient and refreshes the entire standard Gaussian velocity. Query counts exclude the supplied initial draw, pilot tuning runs, scalar arithmetic, and random number generation.\footnote{All experiments and verification scripts were executed in Python~3.12.14 using NumPy~2.3.5, SciPy~1.16.3, Numba~0.63.1, pandas~2.3.3, and Matplotlib~3.10.8.} Pointwise $95\%$ confidence intervals for mean queries in~A and~B use the sample standard error and Student's $t$ quantile with $255$ degrees of freedom.

\paragraph{Constant-factor tuning for the strongly convex benchmarks (A and B).}
For Experiments~A and~B, $\nabla^2 U\succeq aI_d$ almost everywhere. Retaining the curvature term in~\eqref{eq:position-curvature} gives $\norm{\nabla^2u}_{\mathrm F,\pi_\eta}^2\le D_0^2-W^2$ in the notation of Appendix~\ref{app:abps-parity}. For $D_0>0$ put $x=W^2/D_0^2$ and $\mathcal D_d(x)=1+\sqrt{d(1-x)}$. In Step~2 the transport bound now uses $\mathcal D_d(x)$ in place of $D$, and the bounce bound uses $\mathcal D_d(x)\sqrt{x}$. Substituting these two bounds into the square completion in~\eqref{eq:abps-form} and keeping $W^2=xD_0^2$ gives the admissible rate
\[
  r_y^{-1}=\max_{0\le x\le 1}\left\{yx+m_3\mathcal D_d(x)\sqrt{x}+2\mathcal D_d(x)^2/y\right\},
  \qquad \gamma=\sqrt a\,(y+r_y).
\]
Evaluating at $x=0$ gives $2r_y\le y/D^2$, so the right-hand side of~\eqref{eq:abps-form} is also nonnegative when $D_0=0$. At $x=1$ we get $1/r_y\ge y+m_3+2/y$, hence $2r_y^2<1$. For $H_*\ge\E_{\pi_\eta}\Delta U$ and coefficient $\rho$ in the excess-rate bound of Proposition~\ref{prop:abps-nogrid}, we tune $y>0$ using the stationary cost estimate
\[
  F_{\rm cost}=a^{-1/2}\bigl(\sqrt{H_*/(2\pi)}+\sqrt{2\rho/\pi}\,\E\norm{\mathbf Z}\bigr)
\]
from Propositions~\ref{prop:abps-inv}(a) and~\ref{prop:abps-nogrid}. We minimize $(F_{\rm cost}+y)/r_y$ numerically and use~\eqref{eq:horizon-main} with $r=r_y$ for the finite-time guarantee in Table~\ref{tab:abdetails}.

\paragraph{Setup for Experiment~A.}
A standard Gaussian target $\pi = \mathcal N(0, I_d)$ isolates pure event-clock overhead at a common horizon, since TR-BPS accepts every endpoint ($p \equiv 1$). Starting positions are standard Gaussian draws, redrawn until $\norm{x}^2$ falls below the median of $\chi_d^2$, which gives $\chi^2(\rho_0 \mmid \pi) = 1$. We set $a = \beta = C = M_\eta = 1$, $\rho = 0$ for the anchored clock in Algorithm~\ref{alg:abps}, and $H_* = d$ in $F_{\rm cost}$ above. For the windowed thinning rate of Appendix~\ref{app:samplers}, the accumulated path length is carried across refreshes. The window width $c/\sqrt{d}$ was chosen by minimizing mean gradient counts over $32$ independent pilot outputs for $c \in \{0.5, 0.75, 1, \sqrt{2}, 2, 3, 4\}$; every dimension selected $c = \sqrt{2}$.

\subsection{Terminal Rejection (B)}\label{app:terminal-exp}

Here we compare the cost of independent restarts with the cost of shrinking the smoothing scale. With $\ell = 1/8$, set $V_{\rm one}(x) \deq x^2/2 + \ell|x|$, and let $U_{\rm one}$ smooth only the term $\ell|x|$ at scale $\eta$. Write $Z_{V,1}$ and $Z_{U,1}$ for their one-dimensional normalizing constants. For $\rho_0 = \mathcal N(0, I_{64})$, take $M_\eta \deq \chi^2(\rho_0 \mmid \pi_\eta)$. By coordinate independence, the first identity below holds for both methods, while the second follows from the weight~\eqref{eq:rejection-intro}:
\begin{align*}
  1 + M_\eta = \left[\frac{Z_{U,1}}{2\pi}\int_\R e^{-x^2 + U_{\rm one}(x)} \dd x\right]^{64}\,, \qquad
  C_0 = \bigl(Z_{U,1}/Z_{V,1}\bigr)^{64}\,.
\end{align*}
TR-BPS fixes $\eta = 1$, which gives $C_0 \simeq 1.6190$ and $M_\eta \simeq 0.4339$. Each gradient evaluation costs two block queries (one for the quadratic and one for the proximal map of the absolute value), and each terminal test costs three more (two evaluations of the absolute value block and one proximal map). Both methods use a numerical upper bound on $M_\eta$, and for TR-BPS $C$ rounds $C_0$ upward. Direct smoothing targets $\pi_\eta$ itself, with $p \equiv 1$ and $C = 1$, and omits the terminal test.

For direct smoothing, write $\nu_{\rm one}$ for the smoothed one-dimensional marginal, $v \deq \norm{\nu_{\rm one} - \pi_{\rm one}}_\TV$, and $L \deq \int \sqrt{\D\nu_{\rm one}\,\D\pi_{\rm one}}$ for the Hellinger affinity. Tensorization of density overlap and Hellinger affinity certifies the $d$-dimensional smoothing bias via
\[
  \norm{\pi_\eta - \pi}_\TV \le \min\bigl\{1 - (1 - v)^d,\, \sqrt{1 - L^{2d}}\bigr\}\,,
\]
which decays as $\Theta(\eta^2)$ as $\eta \downarrow 0$, since $V_{\rm one} - U_{\rm one}$ differs from its constant exterior offset only on $[-\eta\ell, \eta\ell]$. After subtracting this bias bound from the target tolerance $\varepsilon$, we set $\beta = 1 + 1/\eta$, $\rho = 1/\eta$, $a = 1$, and $H_* = 64\beta$ for each admissible $\eta$, and minimize the analytical cost estimate $1 + (\gamma + F_{\rm cost})T$ numerically over $81$ log-spaced scales in $[10^{-6}, 8]$, refined by bounded scalar minimization between the neighbors of the best grid point. The stationary cost estimate guides tuning. The finite-time guarantee concerns the sampling error, not the cost from this initial law.

\begin{table}[htbp]
\centering
\caption{\textbf{Simulation settings and measured cost in Figure~\ref{fig:all}.} The rightmost pair gives mean block queries per output over $256$ independent outputs (lower is cheaper). Boldface marks the lower mean in each row.}
\label{tab:abdetails}
\extable
\begin{tabular*}{\linewidth}{@{\extracolsep{\fill}}*{5}{w{c}{89pt}}@{}}
\toprule
\multicolumn{5}{@{}l}{\textit{A. Gaussian, $\TV$ tolerance $0.05$; both clocks use the same settings}}\\[3pt]
\multicolumn{3}{c}{\exgroup{Shared inputs}} & \multicolumn{2}{c}{\exgroup{Block queries per output}}\\
\cmidrule(r){1-3}\cmidrule(l){4-5}
Dimension $d$ & Refresh rate $\gamma$ & Horizon $T$ & TR-BPS (ours) & Windowed BPS\\
\midrule
4 & 2.131 & 23.35 & \textbf{68.7} & 75.9\\
16 & 3.825 & 35.07 & \textbf{189.6} & 229.2\\
64 & 7.226 & 59.47 & \textbf{621.9} & 778.4\\
256 & 14.049 & 108.79 & \textbf{2,222.4} & 2,847.3\\
\bottomrule
\end{tabular*}

\medskip
\begin{tabular*}{\linewidth}{@{\extracolsep{\fill}}w{c}{71pt}w{c}{59pt}w{c}{60pt}w{c}{60pt}*{2}{w{c}{94pt}}@{}}
\toprule
\multicolumn{6}{@{}l}{\textit{B. Nonsmooth target, $d=64$; TR-BPS fixes $\eta=1$, direct smoothing retunes $\eta$}}\\[3pt]
\multicolumn{2}{c}{\exgroup{Tolerance and scale}} & \multicolumn{2}{c}{\exgroup{BPS horizon $T$}} & \multicolumn{2}{c}{\exgroup{Block queries per output}}\\
\cmidrule(r){1-2}\cmidrule(lr){3-4}\cmidrule(l){5-6}
$\TV$ tolerance $\varepsilon$ & Direct $\eta$ & Direct & TR-BPS (ours) & Direct & TR-BPS (ours)\\
\midrule
$0.05$ & 1.85023 & 48.58 & 47.84 & \textbf{1,297} & 2,290\\
$0.01$ & 0.89164 & 88.90 & 83.92 & \textbf{2,685} & 4,239\\
$10^{-3}$ & 0.25156 & 144.53 & 135.59 & \textbf{5,936} & 6,261\\
$10^{-4}$ & 0.05922 & 193.37 & 187.26 & 13,068 & \textbf{9,389}\\
$10^{-5}$ & 0.01975 & 245.12 & 238.94 & 25,932 & \textbf{10,867}\\
$10^{-6}$ & 0.00646 & 296.40 & 290.61 & 51,502 & \textbf{13,464}\\
\bottomrule
\end{tabular*}
\exnote{$T$ is continuous process time per trajectory. The query counts include all trajectories needed for one output. In A each gradient costs one query; in B it costs two.}
\end{table}

In Table~\ref{tab:abdetails} (panel~A) the two clocks run for the same time, so the difference in query counts measures simulation overhead. In~B the horizons are close at $\varepsilon=10^{-4}$ ($193.37$ versus $187.26$), yet direct smoothing already costs $13{,}068$ queries versus $9{,}389$ for TR-BPS. The smaller direct scale increases the cost per unit of process time.

\paragraph{Parameter verification for A and B.}
Using full-precision parameter files, we decrease the computed dimensionless rate by $10^{-9}$, round each horizon up to a multiple of $10^{-6}$, and verify all error inequalities in outward-rounded fixed-point arithmetic with $72$ fractional decimal places. For the strong-convexity rate maximization over $x \in [0, 1]$, we evaluate a tangent at an approximate maximizer; by concavity, the maximum is at most the tangent value plus the absolute slope. The Gaussian warm start in~A is checked via the finite-sum formula for the even-dimensional chi-squared CDF at the implemented median. In~B, we split the one-dimensional integrals at $\eta\ell$ and bound both tails analytically; the one-coordinate $\TV$ distance is bounded by bracketing the density crossing point, and the Hellinger affinity by integrating the geometric mean of the densities. All $20$ parameter rows satisfied the analytical error inequalities. These checks certify the parameters of the ideal continuous-time dynamics, not floating-point roundoff accumulated along simulated trajectories.

\subsection{Matched Endpoints with and without Terminal Rejection (C)}\label{app:ablate-terminal}

In Experiment~B, omitting the terminal test also changed the smoothing scale and horizon. To isolate the action of the test on a fixed proposal, we freeze the TR-BPS parameters from Experiment~B at $\varepsilon = 0.05$ ($d = 64$, $\ell = 1/8$, $\eta = 1$, $\gamma \simeq 9.1634$ at full table precision, and $\rho_0 = \mathcal N(0, I_d)$) and vary only the observation horizon $T$. An initial exploratory run to the certified horizon $T \simeq 47.84$ showed that mixing was still incomplete on this observable, so we extended the horizon grid to $T = 160$ and collected all reported estimates from a fresh set of $786{,}432$ independent trajectories.

\paragraph{Choosing the event before simulation.}
Write $V_{\rm one}, U_{\rm one}, Z_{V,1}, Z_{U,1}$ as in Appendix~\ref{app:terminal-exp}. On $0 \le x \le \ell$, the potential difference is $\ell x - x^2/2$, and beyond $\ell$ it is constant; hence the normalized one-coordinate densities cross at $\pm b$, where
\begin{align*}
  b \deq \ell - \sqrt{\ell^2 - 2\log(Z_{U,1}/Z_{V,1})} \simeq 0.10115838\,, \qquad
  H_b(x) \deq d^{-1}\sum_{i=1}^d \ind_{\{|x_i| \le b\}}\,.
\end{align*}
The target density exceeds the proposal density inside $[-b, b]$. Numerical quadrature yields $\pi(H_b) = 0.08822125$ and $\pi_\eta(H_b) = 0.08796402$ to eight decimal places, and their difference is the one-coordinate $\TV$ distance at equilibrium. At finite $T$, we report the signed shortfall $\pi(H_b) - \nu(H_b)$ for each output law $\nu$; since $0 \le H_b \le 1$, its magnitude lower-bounds $\norm{\nu - \pi}_\TV$.

\paragraph{Pairing and cost.}
We record $X_T$ by linear interpolation along the active flight without resetting the clock, and draw independent uniform variables for the terminal decisions at each observation time. Across $n$ paths, let $I_j$ indicate acceptance on path $j$, $H_j \deq H_b(X_T^{(j)})$, and $Q_j \deq 2(1 + N_{{\rm ev},j}(T))$. The expectations and query costs are estimated by
\begin{align*}
\begin{array}{lcc}
 & \text{Mean statistic} & \text{Block queries per output}\\[2pt]
 \text{Test off} & \sum_j H_j / n & \sum_j Q_j / n \\
 \text{Test on} & \sum_j I_j H_j / \sum_j I_j & \sum_j (Q_j + 3) / \sum_j I_j\,.
\end{array}
\end{align*}
An accepted endpoint has the law of the first acceptance under independent restarts. The pooled ratio estimates~\eqref{eq:cost-intro}, charging every trial, including those whose endpoints fail the test, while excluding diagnostic evaluations. For uncertainty quantification, we partition the trajectories at each horizon into $192$ independent batches of $4{,}096$, compute leave-one-batch-out jackknife estimates of both ratios and their paired difference, and form pointwise $95\%$ intervals with the $t_{191}$ quantile (without treating coordinates or observation times from the same trajectory as independent).

At $T=160$, $485{,}336$ of the $786{,}432$ trials passed the test. Table~\ref{tab:ablate-terminal} shows why the horizon matters. With the test on, the interval for the gap excludes zero at $T=47.84$ but includes it at $T=83.92$. With the test off, the interval still excludes zero at $T=160$.

\begin{table}[htbp]
\centering
\caption{\textbf{Terminal test on the same trajectories (C, $d=64$, $\eta=1$).} Compare across each row at a fixed horizon. With the test off we keep all endpoints; with it on we charge for all trials but keep only accepted endpoints.}
\label{tab:ablate-terminal}
\extable
\begin{tabular*}{\linewidth}{@{\extracolsep{\fill}}w{c}{65pt}*{4}{w{c}{95pt}}@{}}
\toprule
 & \multicolumn{2}{c}{\exgroup{Mean block queries per output}} & \multicolumn{2}{c}{\exgroup{Signed probability gap ($10^{-4}$)}}\\
 & \multicolumn{2}{c}{Lower is cheaper} & \multicolumn{2}{c}{Closer to zero is better}\\
\cmidrule(lr){2-3}\cmidrule(l){4-5}
Horizon $T$ & Test off & Test on & Test off & Test on\\
\midrule
$16$     & $473$     & $771$     & $21.83 \pm 0.84$ & $19.71 \pm 1.09$\\
$47.84$  & $1{,}412$ & $2{,}294$ & $5.31 \pm 0.75$  & $3.19 \pm 0.98$\\
$83.92$  & $2{,}475$ & $4{,}011$ & $2.98 \pm 0.70$  & $0.26 \pm 0.87$\\
$160$    & $4{,}718$ & $7{,}650$ & $2.71 \pm 0.74$  & $-0.11 \pm 0.95$\\
\bottomrule
\end{tabular*}
\exnote{Gap = target minus observed probability that a random coordinate lies in $[-b,b]$ ($b\simeq0.10116$). Positive values mean underestimation. Multiply both numbers in each entry by $10^{-4}$; $\pm$ gives the half-width of a pointwise $95\%$ interval based on $192$ batches.}
\end{table}

\paragraph{A check on the joint law.}
A single-coordinate average can mask discrepancies in the joint law, so we also evaluate the joint event $A \deq \{\sum_{i=1}^d \ind_{\{|x_i| \le \ell\}} \ge 7\}$. Under either equilibrium law, the count is binomial with success probability given by a one-dimensional integral, yielding $\pi(A) \simeq 0.5526973$ and $\pi_\eta(A) \simeq 0.5501207$ (so direct output at $\eta = 1$ has limiting $\TV$ error at least $0.0025766$). At $T = 160$, the observed shortfalls were $0.00256$ without the test and $0.00015$ with it, a paired reduction of $0.00241$ (pointwise $95\%$ interval $[0.00152,\, 0.00329]$).

\subsection{Smoothing a Truncated Quadratic (D)}\label{app:ablate-peeling}

To separate interior mass inflation from boundary leakage, consider the isotropic Gaussian truncated to the ball $\Ball(0, R)$ of radius $R \deq \sqrt{2d}$ ($d \ge 2$, $\alpha = 1$), with $s \deq \norm{x}$ and $g(x) \deq s^2/2 + \iota_{\Ball(0, R)}(x)$. Under full Moreau smoothing $g^\eta$, the unconstrained proximal point $x/(1 + \eta)$ already lies in $\Ball(0, R)$ whenever $s \le (1 + \eta)R$, so the full and peeled proposal potentials are
\begin{align*}
  U_{\rm full}(s) =
  \begin{cases}
    s^2 / [2(1 + \eta)]\,, & s \le (1 + \eta)R\,,\\
    R^2/2 + (s - R)^2/(2\eta)\,, & s > (1 + \eta)R\,,
  \end{cases}
  \qquad
  U_{\rm peel}(s) = \frac{s^2}{2} + \frac{(s - R)_+^2}{2\eta}\,.
\end{align*}
Rescaling $x = \sqrt{1 + \eta}\,u$ on $\Ball(0, (1 + \eta)R)$ shows that full smoothing inflates the partition function exponentially in $d$: $Z_\eta^{\rm full} \ge (1 + \eta)^{d/2} Z$. Consequently, capping the mass ratio $Z_\eta^{\rm full}/Z \le M$ ($M > 1$) forces $\kappa_\eta^{\rm full} = 1 + 1/\eta \ge d/(2\log M)$ (using $\log(1 + \eta) \ge \eta/(1 + \eta)$). By contrast, peeling off $Q(x) = s^2/2$ leaves boundary perimeter $\Per_\pi(\Ball(0, R)) \le \sqrt{2/\pi}\,(2/e)^{d/2}$ (via Markov's inequality $\Prob(\chi_d^2 \le 2d) \ge 1/2$ and Stirling's bound on $\Gamma(d/2)$), which satisfies $4\Per_\pi(\Ball(0, R))^2 < 2$ for every $d \ge 2$. Our perimeter rule~\eqref{eq:scales-main} therefore permits the dimension-free scale $\eta = 1/2$, keeping $C_0 < 2$ and $\kappa = 3$ in every dimension.

For either radial potential $U$, the equilibrium acceptance probability is evaluated by one-dimensional quadrature:
\begin{align*}
  p_{\rm acc}(U) = \frac{\int_0^R s^{d-1} e^{-s^2/2} \dd s}{\int_0^\infty s^{d-1} e^{-U(s)} \dd s}\,.
\end{align*}
The Gaussian interior integral is evaluated via the incomplete gamma function and the exterior integral relative to its value at the join, cross-checked against an independent quadrature in the variable $s^2/2$. Both proposals share the same condition number $1 + 1/\eta$. The fixed-scale comparison uses $\eta = 1/2$; for the fixed-acceptance comparison, we select the largest $\eta \in (0, 1/2]$ achieving $p_{\rm acc} \ge 1/2$, solving $p_{\rm acc} = 1/2$ by monotonicity whenever $\eta = 1/2$ does not already suffice.

\subsection{Non-Strongly Convex Double-\texorpdfstring{$\ell_1$}{L1} Logistic Regression (E)}\label{app:logreg}

For the double-$\ell_1$ logistic target~\eqref{eq:double-l1-logreg} with $c_1 = 0.8$, $c_2 = 0.6$, and $\lambda_1 = \lambda_2 = 1$, the smooth logistic block $g_{\rm sm}$ has gradient Lipschitz bound $\beta_{\rm log} \deq \frac{1}{4}(|c_1| + |c_2|)^2 = 0.49$ and is left unsmoothed (Remark~\ref{rem:extensions}(1)). The two nonsmooth penalties $f(Dx) = \norm{Dx}_1$ and $g_{\rm ns}(x) = \norm{x}_1$ are globally Lipschitz with $\norm{D}_\op = 2\cos(\pi/(2d))$, $L_f = \sqrt{d - 1}$, and $L_g = \sqrt{d}$. Setting $A \deq L_f\norm{D}_\op$, $\theta \deq A/(A + L_g)$, $\eta_f \deq 2\theta/L_f^2$, and $\eta_g \deq 2(1 - \theta)/L_g^2$ balances the two uniform Moreau envelope gaps ($\eta_f L_f^2/2 = \theta$ and $\eta_g L_g^2/2 = 1 - \theta$) so that $0 \le V - V_\eta \le 1$ everywhere on $\R^d$. This immediately gives $C_0 = Z_{\eta,0}/Z_0 \le e$, smoothness $\beta_{\rm unif} = \beta_{\rm log} + \norm{D}_\op^2/\eta_f + 1/\eta_g = \beta_{\rm log} + (A + L_g)^2/2 = \Theta(d)$, and---by Holley--Stroock bounded perturbation \citep{holley1987logarithmic}---a transferred proposal Poincar\'e gap $a_\eta = \alpha_0/e$ for any target gap $\alpha_0$.

\paragraph{Reference values and query accounting.}
Because each logistic factor couples only $(x_i, x_{i+1})$, reference marginals, pairwise expectations, and log normalizing constants are computed by forward--backward transfer-matrix quadrature on $[-12, 12]$ using trapezoidal weights ($n = 2{,}001$ grid nodes at $d = 16$ and $n = 1{,}201$ for the scaling sweep). At $d = 16$, comparing $n = 1{,}001$ against $n = 2{,}001$ changed coordinate means by at most $6.0 \times 10^{-5}$ and the mean absolute adjacent difference $\E_\pi[\norm{Dx}_1/(d-1)]$ by $1.1 \times 10^{-4}$. The finer grid gives the equilibrium ratio $C_0 = 2.6228$ and equilibrium smoothing bias $1.38 \times 10^{-3}$ for this observable.

Every method initializes independently from $\rho_0 = \mathcal N(0, 0.75^2 I_d)$, which has strictly lighter tails than Laplace and therefore finite $\chi^2(\rho_0 \mmid \pi)$. One evaluation of $\nabla V_\eta$ (returning $V_\eta$ alongside the gradient) charges $5$ block queries (one smooth logistic gradient, $D$, $\prox_{\eta_f f}$, $D^\T$, and $\prox_{\eta_g g_{\rm ns}}$). Uncached terminal tests in TR-BPS charge $8$ queries ($5$ for $V_\eta$ plus a separate charge of $3$ for the exact target evaluation), cached terminal tests in TR-MALA charge $3$, MYULA and ULPDA (with dual step $\prox_{h_d f^*} = \mathrm{clip}_{[-1, 1]}$ on extrapolated $2x^{(k+1)} - x^{(k)}$) charge $5$ per step, and P-MALA charges $7$ per step ($5$ for the proposal gradient plus exact $f$ and $g_{\rm ns}$ evaluations). For $n$ MALA steps, including initialization, this gives $7(n+1)$ queries for P-MALA and $5(n+1)+3$ per trial for TR-MALA.

\paragraph{The crossing clock.}
Write $b(u)$ for the sum of the directional derivatives of the two Huber penalties along $x+uv$, and $\ell(u)=\inner{v}{\nabla g_{\rm sm}(x+uv)}$. Each coordinate or difference contributes slope $v_i^2/\eta_g$ or $(Dv)_i^2/\eta_f$ to $b$ inside its smoothing band and zero outside. Sorting at most $4d$ band crossings gives the affine pieces of $b$. Convexity and smoothness give $0\le\ell(u)-\ell(0)\le 0.49\norm{v}^2u$. Thus, with
\[
  \lambda(u)=[b(u)+\ell(u)]_+,\qquad
  \bar\lambda(u)=[b(u)+\ell(0)+0.49\norm{v}^2u]_+,
\]
monotonicity and the $1$-Lipschitz property of the positive part give $0\le\bar\lambda(u)-\lambda(u)\le 0.49\norm{v}^2u$, as required by Proposition~\ref{prop:abps-nogrid}.

\paragraph{Posterior averages (E1).}
Panel~E1 of Figure~\ref{fig:logreg} uses $100{,}000$ independent outputs per point. Both Crossing TR-BPS and Moreau BPS use the crossing clock at $\gamma=6$ and $T\in\{4,8,14,22,32,48\}$, with the terminal test disabled for the latter. We use $h=0.04$ for TR-MALA ($30$--$480$ steps), $h=0.02$ ($80$--$1{,}280$ steps) and $h=0.005$ ($200$--$3{,}200$ steps) for MYULA, and $100$--$1{,}600$ steps for ULPDA ($h_p=h_d=0.01$). Table~\ref{tab:logreg-acc} also includes ULPDA with $h_d=0.1$, $h_p=0.01$ ($1{,}200$ steps), P-MALA at $h=0.04$ ($850$ steps), and Uniform TR-BPS at $T=32$. At $h=0.005$ the MYULA estimate crosses the reference near $2{,}000$ queries, so the error dips before rising to $0.0080$.

\paragraph{Cost at a common TV tolerance (E2).}
We use $d=16$ and multiply both base scales by $0<s\le1$. Write $U=V_{\eta(s)}$, $\nu_s=\pi_{\eta(s)}$, and $B=26{,}000{,}000$. The following bounds hold for every scale in the search:
\[
  C_0(s)\le e^s,\qquad 1+\chi^2(\rho_0\mmid\nu_s)\le e^s B,\qquad
  \nu_s\text{ satisfies }\PI(1200).
\]
These conservative bounds let us compare costs at a common guaranteed tolerance. They do not estimate the actual errors of the four samplers.

\emph{Initial law.}
The first bound follows from $0\le V-U\le s$. By~\eqref{eq:warm-transfer}, the second follows once $1+\chi^2(\rho_0\mmid\pi)\le B$. For the Gaussian density $r_0$ above, this quantity is the product of $\int e^{-F}$ and $\int r_0^2 e^F$. We upper-bound the two integrals separately by $0.0001873$ and $1.376\times10^{11}$. On $[-32,32]^{16}$, partition each axis into intervals of width $0.1$, bound each site and edge factor from above on its cell, and sum the products by forward recursion. The script \texttt{warm.py} rounds the exponential factors outward and accumulates integer upper sums. Outside the cube, $F\ge\norm{x}_1$ bounds the first tail by $16\cdot2^{16}e^{-32}$. For the second use $F\le4.4\norm{x}_1+15\log 2$ and $4.4|t|-16t^2/9\le5.445-8t^2/9$. Extracting $e^{-4\cdot32^2/9}$ from the Gaussian tail leaves a bound of $2^{15}e^{16\cdot5.445-4\cdot32^2/9}3^{16}<10^{-100}$.

\emph{A common gap.}
Write $r_x=\norm{x}$ and $L=\Delta-\inner{\nabla U}{\nabla}$. We have $\norm{x}_1+\norm{Dx}_1\ge2r_x$: for a nonempty set of $k$ coordinates the sum of its size and the number of edges leaving it is at least $2\sqrt k$ (use $k+1$ if $k<16$). Integrate this inequality over the superlevel sets of $|x|$ and apply the triangle inequality in $\ell_2$. Since $\norm{D|x|}_1\le\norm{Dx}_1$, this gives the claim. Each Huber term loses at most $\eta/4$ in the radial derivative $x^\T\nabla U$ relative to its absolute value. Each logistic term contributes at least $-0.28$, since $t/(1+e^t)\le0.28$. Thus $x^\T\nabla U\ge2r_x-4.7$.

For $w=(64^2+r_x^2)^{1/2}$, $z=r_x/w$ and $W=e^{w/4}$,
\[
   -LW/W\ge (2r_x-20.7)/(4w)-z^2/16.
\]
This is at least $-0.081$ everywhere. Outside the ball $A=\Ball(0,16)$ it is at least $0.7z/4-z^2/16\ge0.038$ since $0.24\le z\le1$. Integration by parts and completing the square give $\int f^2(-LW/W)\dd\nu_s\le\int\norm{\nabla f}^2\dd\nu_s$ (first for compactly supported smooth $f$, then by approximation). On $A$, adding $r_x^2/256$ to $U$ gives curvature at least $1/128$ and changes the potential by at most one. By Bakry--\'Emery on the convex ball (or by convex penalization of its complement) and bounded perturbation, the conditional Poincar\'e constant is at most $128e$. Centering $f$ on $A$ and combining the bounds yields a global constant at most $(1+0.119\cdot128e)/0.038<1200$.

\emph{Bias without the test.}
Set $R=s-(V-U)$. Each coordinate or difference $t$ contributes $(\eta-|t|)_+^2/(2\eta)$ to $R$. Since $\D\nu_s/\D\pi=e^{-R}/\pi(e^{-R})\ge e^{-R}$, the smoothing error is at most $\E_\pi R$. Conditional on all other coordinates, each coordinate has a $4.4$-Lipschitz log density, so its density is at most $2.2$ by integrating the exponential lower envelope about any point. Conditioning on one endpoint of each edge and all other coordinates except the opposite endpoint gives the same bound for the difference. Thus
\[
 \norm{\nu_s-\pi}_\TV\le b(s)\deq(2.2/3)(15\eta_f^2+16\eta_g^2).
\]

\emph{Tuning and simulation.}
For each clock take $(C,\delta)=(e^s,\varepsilon)$ with the terminal test and $(1,\varepsilon-b(s))$ without it. In the latter case use Proposition~\ref{prop:position} with $p\equiv1$ and target $\nu_s$, then add $b(s)$. Use~\eqref{eq:horizon-main} with $\xi=\delta$, $a=1/1200$, $M_\eta=e^s B-1$ and round $T$ up to an integer. By~\eqref{eq:abps-form} we may take
\[
 r=(y+5\sqrt{8/\pi}+50/y)^{-1},\qquad \gamma=(y+r)\sqrt a.
\]
We minimize the stationary cost proxy
\[
 C\left[5\left(1+T\left\{\gamma+4.4\sqrt{16/(2\pi)}
   +\sqrt{2\rho/\pi}\,\E\norm{\mathbf Z}\right\}\right)+8\ind_{\{\text{test on}\}}\right]
\]
using $\norm{\nabla U}\le4.4\sqrt{16}$, $\rho=\beta_{\rm unif}(s)$ for Uniform and $\rho=0.49$ for Crossing. Each search uses $33$ log-spaced $y$ values in $[3,10]$ and $65$ log-spaced scales from $2^{-12}$ to $1$, lowering the upper endpoint if necessary to enforce $b(s)\le0.99\varepsilon$ without the test. Only the selected parameters are simulated. Interval arithmetic verifies all $24$ error bounds for the ideal dynamics, independently of floating-point trajectory error.

\emph{MYULA projection.}
Table~\ref{tab:logreg-hiacc} separately reports a model cost, minimized over the same scale grid rule with $b(s)\le\varepsilon/3$. We charge $5\lceil T_{\rm Lang}/h\rceil$ with
\[
  h=\min\{1/\beta_{\rm unif}(s),\,\varepsilon/(3c_{\rm disc})\},\qquad
  T_{\rm Lang}=1200\log(1.5\sqrt{e^sB-1}/\varepsilon).
\]
We estimate $c_{\rm disc}\simeq1.34809$ by subtracting the smoothing bias from the last E1 adjacent-difference error, dividing by $h$, and averaging over $h=0.02,0.005$. This single-observable calibration gives no $\TV$ guarantee for MYULA.

\begin{table}[htbp]
\centering
\caption{\textbf{Costs per output at $d=16$ (E2).} Top: mean block queries, including restarts, over $128$ independent outputs per BPS setting. Bottom: mean rejected bounce proposals and trials per output. Compare test off and on within each clock.}
\label{tab:logreg-hiacc}
\extable
\begin{tabular*}{\linewidth}{@{\extracolsep{\fill}}crrrrrr@{}}
\toprule
 & & \multicolumn{2}{c}{\exgroup{Uniform clock}} & \multicolumn{2}{c}{\exgroup{Crossing clock}} & \exgroup{Projection}\\
\cmidrule(lr){3-4}\cmidrule(lr){5-6}\cmidrule(l){7-7}
\exhead{TV target}{$\varepsilon$} & \exhead{Uniform off}{scale $s$} & \exhead{Moreau BPS}{test off} & \exhead{TR-BPS}{test on} & \exhead{Moreau BPS}{test off} & \exhead{TR-BPS}{test on} & MYULA\\
\midrule
$0.05$ & 0.60321 & 1,614,070 & 2,603,382 & 169,488 & 169,277 & 12,632,890\\
$10^{-2}$ & 0.27318 & 2,699,737 & 3,098,906 & 194,299 & 194,808 & 33,088,600\\
$10^{-3}$ & 0.08795 & 5,554,167 & 3,452,698 & 230,701 & 230,689 & 384,816,620\\
$10^{-4}$ & 0.02832 & 11,246,053 & 3,954,334 & 266,574 & 266,741 & 4,405,037,550\\
$10^{-5}$ & 0.00861 & 22,476,144 & 4,499,426 & 302,715 & 305,171 & 49,635,957,600\\
$10^{-6}$ & 0.00282 & 44,182,976 & 4,888,399 & 338,761 & 338,670 & 552,233,078,505\\
\bottomrule
\end{tabular*}

\medskip
\begin{tabular*}{\linewidth}{@{\extracolsep{\fill}}crrrrrr@{}}
\toprule
 & \multicolumn{2}{c}{\exgroup{Uniform rejections}} & \multicolumn{2}{c}{\exgroup{Crossing rejections}} & \multicolumn{2}{c}{\exgroup{TR-BPS trials}}\\
\cmidrule(lr){2-3}\cmidrule(lr){4-5}\cmidrule(l){6-7}
$\varepsilon$ & Test off & Test on & Test off & Test on & Uniform & Crossing\\
\midrule
$0.05$ & 288,597 & 475,498 & 4,189 & 4,195 & 1.477 & 1.000\\
$10^{-2}$ & 501,328 & 565,990 & 4,802 & 4,824 & 1.539 & 1.000\\
$10^{-3}$ & 1,065,605 & 630,672 & 5,699 & 5,695 & 1.453 & 1.000\\
$10^{-4}$ & 2,197,180 & 722,291 & 6,586 & 6,596 & 1.445 & 1.000\\
$10^{-5}$ & 4,437,849 & 821,762 & 7,475 & 7,551 & 1.453 & 1.008\\
$10^{-6}$ & 8,771,911 & 892,857 & 8,374 & 8,372 & 1.414 & 1.000\\
\bottomrule
\end{tabular*}
\exnote{Column 2 gives the scale multiplier for Moreau BPS with the uniform clock. Uniform TR-BPS uses $s=0.40262$ throughout. Both crossing variants use $s=2^{-12}$. The $\TV$ bounds apply to the four BPS columns only.}
\end{table}

At $\varepsilon=10^{-6}$ the uniform clock generates about $7.88$ million fewer rejected proposals per output with the test on. At five queries per proposal, this accounts for the entire saving, even after paying for restarts. With the crossing clock both methods average about $8{,}370$ rejections. The test causes just one restart across the $768$ outputs from Crossing TR-BPS, consistent with its small smoothing scale.

\Needspace{34\baselineskip}
\paragraph{Cost at matched horizons (E3).}
For each dimension in Table~\ref{tab:logreg-scaling}, both TR-BPS clocks use the same dimension-dependent scales defined above, horizon $T=6\sqrt d$, and refresh rate $\gamma=1.5\sqrt d$. Panel~A shows that the query ratio grows from $2.43$ to $8.15$. Panel~B separates the effect of the choice of scales from that of the clock. The equilibrium acceptance probability stays above $0.373$ with the prescribed scales but falls to $5.02\times10^{-13}$ at $d=128$ if both scales are held at $0.25$.

\begin{table}[htbp]
\centering
\caption{\textbf{Two clocks for TR-BPS (ours) at matched horizons (E3).} Each clock produces $512$ independent outputs per dimension. Compare the two clocks within a row. In panel~A the smaller query count is cheaper. A ratio above one favors Crossing.}
\label{tab:logreg-scaling}
\extable
\begin{tabular*}{\linewidth}{@{\extracolsep{\fill}}w{c}{68pt}*{4}{w{c}{69pt}}w{c}{94pt}@{}}
\toprule
\multicolumn{6}{@{}l}{\textit{A. Measured cost and rejected bounce proposals per output, including all trials}}\\[3pt]
 & \multicolumn{2}{c}{\exgroup{Mean block queries}} & \multicolumn{2}{c}{\exgroup{Mean rejected proposals}} & \exgroup{Query ratio}\\
\cmidrule(lr){2-3}\cmidrule(lr){4-5}\cmidrule(l){6-6}
Dimension $d$ & Uniform & Crossing & Uniform & Crossing & Uniform / Crossing\\
\midrule
8   & 3,365   & 1,386  & 382    & 8   & $2.43\times$\\
16  & 9,399   & 2,940  & 1,292  & 16  & $3.20\times$\\
32  & 24,707  & 5,783  & 3,831  & 31  & $4.27\times$\\
64  & 77,684  & 12,353 & 13,020 & 67  & $6.29\times$\\
128 & 202,134 & 24,799 & 35,737 & 134 & $8.15\times$\\
\bottomrule
\end{tabular*}

\medskip
\begin{tabular*}{\linewidth}{@{\extracolsep{\fill}}ccccccc@{}}
\toprule
\multicolumn{7}{@{}l}{\textit{B. Observed trials per output and equilibrium benchmarks from quadrature}}\\[3pt]
\multicolumn{2}{c}{\exgroup{Proposal}} & \multicolumn{2}{c}{\exgroup{Observed trials}} & \exgroup{Mean trials} & \multicolumn{2}{c}{\exgroup{Equilibrium acceptance}}\\
\cmidrule(r){1-2}\cmidrule(lr){3-4}\cmidrule(lr){5-5}\cmidrule(l){6-7}
\exhead{Dimension}{$d$} & \exhead{Smoothness}{$\beta_{\rm unif}$} & Uniform & Crossing & \exhead{Equilibrium}{$C_0$} & \exhead{Prescribed}{$1/C_0$} & \exhead{Fixed scales}{$\eta_f=\eta_g=0.25$}\\
\midrule
8   & 32.6  & 2.637 & 2.432 & 2.531 & 0.3950 & $1.90\times10^{-1}$\\
16  & 69.0  & 2.641 & 2.580 & 2.620 & 0.3816 & $3.21\times10^{-2}$\\
32  & 141.3 & 2.504 & 2.535 & 2.663 & 0.3755 & $9.19\times10^{-4}$\\
64  & 285.4 & 2.828 & 2.703 & 2.678 & 0.3734 & $7.51\times10^{-7}$\\
128 & 573.4 & 2.639 & 2.717 & 2.678 & 0.3734 & $5.02\times10^{-13}$\\
\bottomrule
\end{tabular*}
\exnote{Rejected proposals count events within a trajectory, not queries or failed endpoint tests. Only a failed test starts another trial. $\beta_{\rm unif}$ bounds the gradient Lipschitz constant. All columns except the last use the prescribed scales. Higher acceptance means fewer trials at equilibrium.}
\end{table}

\clearpage
\section*{AI Disclosure Statement}
I formulated the research problem, specified the assumptions, and developed the main ideas behind TR-BPS and its analysis. I used OpenAI Codex to help work out and check the details of the proofs. AI tools generated most of the proof scripts for the Lean~4 formalization.

I used Codex to help design the experimental comparisons, write and run the simulation and analysis code, and prepare the figures. Codex also helped me draft and revise the manuscript and check the references. I used Claude Code to edit the exposition, particularly the tables, captions, and discussion of the experimental results.

I reviewed the proofs and the code. The title page specifies which results Lean verified. For Experiments~A and~B, separate scripts checked the parameter bounds using interval arithmetic and recomputed query counts from the recorded runs. I take full responsibility for the paper and the accompanying code.

\vspace{1\baselineskip}
\small
\phantomsection
\pdfbookmark[0]{References}{reading-references}
\bibliographystyle{plainnat}
\bibliography{references}
\end{document}